\documentclass[letterpaper]{article} 
\usepackage[preprint]{aaai2027}  
\usepackage[hyphens]{url}  
\usepackage{graphicx} 
\usepackage{natbib}  
\usepackage{caption} 
\usepackage{algorithm}
\usepackage{algorithmic}

\usepackage{newfloat}
\usepackage{listings}
\DeclareCaptionStyle{ruled}{labelfont=normalfont,labelsep=colon,strut=off} 
\floatstyle{ruled}
\newfloat{listing}{tb}{lst}{}
\floatname{listing}{Listing}

\usepackage{booktabs}

		\usepackage{amssymb}
		\usepackage{bm}
		\usepackage{graphicx}
		\usepackage{multirow} 
		
		\usepackage{subfigure}
		\usepackage{amsmath}
		\usepackage{amsthm}
		\usepackage{dsfont} 
		\usepackage{booktabs}
		\newtheorem{assumption}{Assumption}
		
		\newtheorem{lemma}{Lemma}
		\newtheorem{restatedlemma}{Lemma}
		\newtheorem{proposition}{Proposition}
		\newtheorem{definition}{Definition}

		\title{SEGPrompt: Structural Entropy Guided Graph Prompt Learning for Multi-Domain Pre-Training}
		
		\author{
			Xiang Chen\textsuperscript{\rm 1,2},
			Kun Yue\textsuperscript{\rm 1,2},
			Shu Gui\textsuperscript{\rm 3},
			Liang Duan\textsuperscript{\rm 1,2}\corresponding
		}
		\affiliations{
			\textsuperscript{\rm 1}School of Information Science and Engineering, Yunnan University, Kunming, China\\
			\textsuperscript{\rm 2}Yunnan Key Laboratory of Intelligent Systems and Computing, Yunnan University, Kunming, China\\
			\textsuperscript{\rm 3}School of Earth Sciences, Yunnan University, Kunming, China\\
			chenx@stu.ynu.edu.cn, \{kyue, guishu, duanl\}@ynu.edu.cn
		}

\begin{document}
			
			\maketitle
			
			\begin{abstract}
				
				Graph prompt learning has emerged as a parameter-efficient paradigm for knowledge transfer across diverse graph domains. While existing studies focus on designing prompt strategies to align data from source and target graphs in the representation space, they often overlook the negative transfer induced by structural redundancy and noise. To address this issue, we propose SEGPrompt, a Structural Entropy-guided Graph Prompt learning framework designed for effective and robust knowledge transfer to unseen target graphs. During the pre-training phase, SEGPrompt constructs compact hierarchical encoding trees by minimizing structural entropy. These trees serve as the backbone for generating domain-specific and level-specific prompts that align multi-domain knowledge across varying structural granularities. In the downstream adaptation phase, SEGPrompt propagates structural contexts along the target encoding tree from coarse-grained communities to fine-grained nodes, progressively deriving node-specific prompts to facilitate fine-grained transfer of hierarchical knowledge. Theoretical analysis demonstrates that this hierarchical refinement process tightens the target-domain risk bound by controlling the propagation of structural perturbations. Extensive experiments across diverse transfer settings validate the effectiveness and robustness of SEGPrompt.
				
			\end{abstract}
			
			\begin{links}
				\link{Code}{https://github.com/chenx-hi/SEGPrompt}
			\end{links}

			\section{Introduction}
			
			Graph neural networks (GNNs) achieve remarkable success across various graph analysis tasks by learning effective representations through structural message passing~\cite{gnn-survey}. However, most existing methods are typically trained and adapted for specific domains or tasks, making the learned structural knowledge difficult to transfer to previously unseen graphs. Inspired by the success of foundation models in natural language processing and computer vision~\cite{foundation-model}, recent research explores graph foundation models (GFMs) that aim to pre-train graph encoders on large-scale graph data and transfer the acquired knowledge to diverse downstream tasks, thereby advancing toward a more universal graph learning framework~\cite{gfm}.
			
			A pivotal challenge in developing GFMs lies in effectively adapting the knowledge within pre-trained graph encoders to diverse downstream tasks~\cite{graphglue,mdgmix}. Conventional fine-tuning paradigms typically update the entire pre-trained encoder with labeled data from downstream tasks. Although effective, such fine-tuning often incurs high adaptation costs and may erode the general knowledge learned during pre-training~\cite{gpl-survey}. To address this issue, recent studies introduce graph prompt learning (GPL) as a parameter-efficient adaptation mechanism. The core philosophy of GPL is to keep the pre-trained encoder frozen while introducing lightweight learnable prompt vectors to modulate input graphs or node representations, thereby mitigating the distribution gaps between the pre-trained model and downstream tasks~\cite{bridge,uniprompt,sa2gfm}. This flexible framework can seamlessly adapt to various target graphs and tasks, offering a compelling pathway toward versatile GFMs.
			
			Existing GPL methods can be categorized into single-step and multi-step prompt tuning based on their integration with the pre-trained model. The former follows a direct modulation paradigm, where prompt modules are inserted before or after the encoder to modify input graphs or node representations~\cite{single-step-edge,pronog}. The latter embeds prompt modules into layers of the pre-trained encoder to capture layer-specific distributional characteristics and propagation patterns~\cite{graphprompt+,gcot}. These efforts focus on designing prompting strategies to align feature distributions between pre-training and downstream tasks within the latent space. However, real-world graphs often contain structural redundancy, including connections that contribute little to transferable task semantics~\cite{segsl}. When GPL relies on the raw graph topology as the prompt carrier, these redundant structures may be preserved and transferred to target graphs, increasing the risk of negative transfer~\cite{mdgfm}. This limitation motivates us to develop a GPL framework that suppresses structural redundancy while preserving transferable patterns to build robust GFMs.

			Intuitively, the primary challenge in developing robust GFMs lies in \textit{how to quantify and suppress structural redundancy across graph domains.} In this work, we follow the assumption of invariant graph learning that there exists a domain-invariant subgraph whose structural association with labels remains stable under varying domain distributions~\cite{igl,se-igl}. This assumption has been used to build GFMs~\cite{mdgfm,bridge}. From this perspective, we observe that an optimal domain-invariant subgraph should exhibit minimal structural uncertainty, motivating us to seek a metric for quantifying the information contained in a graph. Recently, structural entropy, which is defined based on a hierarchical encoding tree and measures the residual uncertainty after graph encoding, has been proposed for this purpose~\cite{ais}. The encoding tree obtained by minimizing structural entropy naturally aligns with the desired properties of a domain-invariant subgraph, as it preserves the intrinsic information of the essential graph structure while effectively suppressing structural redundancy~\cite{sega}. Therefore, we can leverage the encoding tree as a prompt carrier to facilitate robust knowledge transfer.

			Building on the above ideas, the next challenge is \textit{how to refine multi-domain graph pre-training using encoding trees}. Graphs from different domains typically exhibit distinct attributes and hierarchical characteristics~\cite{samgpt,scimkg}. Consequently, merging multi-domain graph data without semantic alignment often leads to interference rather than synergy. To address this issue, we introduce domain-specific and hierarchical prompts. Specifically, each domain and hierarchy level is assigned a unique learnable prompt vector. These prompts are integrated with the hierarchical features from the encoding trees, functioning as adaptive filters to dynamically align the distributions of domain-specific and level-wise representations during pre-training, thereby organizing multi-domain structural knowledge in a unified prompt-aware representation space.

			After pre-training, the remaining challenge is \textit{how to adapt the learned multi-domain hierarchical knowledge to unseen target graphs.} A natural strategy is to perform progressive prompt refinement along the top-down hierarchy of the target encoding tree. This design differs from single-step and multi-step prompting strategies, which generate prompts from a single granularity and thus limit the diversity of structural cues used for adaptation. In contrast, we construct level-wise structural contexts from compressed graphs and node-specific prompts derived at different levels of the encoding tree. These contexts are fed into a conditional network to generate node-specific prompts for the next finer level, resulting in a top-down multi-scale prompt refinement process for unseen target graphs. In this way, the target graph is adapted under global structural guidance and local node-level refinement, improving the transfer of pre-trained knowledge.

			In summary, our main contributions are as follows:
			\begin{itemize}
				\item We propose SEGPrompt, a novel framework that leverages information-theoretic principles to suppress redundant topology and enhance robust cross-domain knowledge transfer.
				
				\item We introduce domain prompts and hierarchical prompts tailored to encoding trees, which dynamically align the distributions of domain-specific and level-wise features.
				
				\item We provide theoretical analysis demonstrating that the structural entropy guided progressive fine-grained prompt tuning can yield a tighter target risk bound.
				
				\item We conduct extensive experiments across various challenging scenarios that validate the effectiveness, robustness, and versatility of SEGPrompt. 
			\end{itemize}

			\section{Related Work}
			
			\subsubsection{Graph Prompt Learning.}~
			Existing Graph Prompt Learning (GPL) methods primarily focus on aligning pre-trained knowledge with downstream tasks via input modulation or layer-wise interaction~\cite{gppt,gpf,graphprompt+,gcot}. While effective for single-domain adaptation, extending GPL to multi-domain pre-training remains challenging. Current multi-domain approaches mitigate distribution shifts by aligning heterogeneous features and topologies in a shared space~\cite{all-in,mdgpt,samgpt}, or by leveraging semantic augmentation and flexible integration strategies~\cite{sa2gfm,graver,graphglue,zhu-gfm1}. Despite these advances, existing methods largely overlook the negative transfer induced by structural redundancy in source graphs, which can degrade generalization to unseen target domains.
			
			\subsubsection{Structural Entropy Based Graph Analysis.}~
			Structural entropy quantifies graph complexity and uncertainty through hierarchical encoding trees~\cite{se-survey}. It has been successfully applied to various graph learning tasks, including classification~\cite{sega,se-fsnc}, out-of-distribution generalization~\cite{se-igl}, and community detection~\cite{se-cd1,se-cluster}. Unlike prior works that use structural entropy solely for analysis or single-task optimization, we repurpose encoding trees as compact structural carriers within the prompt learning framework. This allows us to explicitly filter out redundant information during multi-domain pre-training, thereby facilitating robust knowledge transfer.

			\begin{figure*}[ht!]
				\centering
				\includegraphics[width=0.99\textwidth]{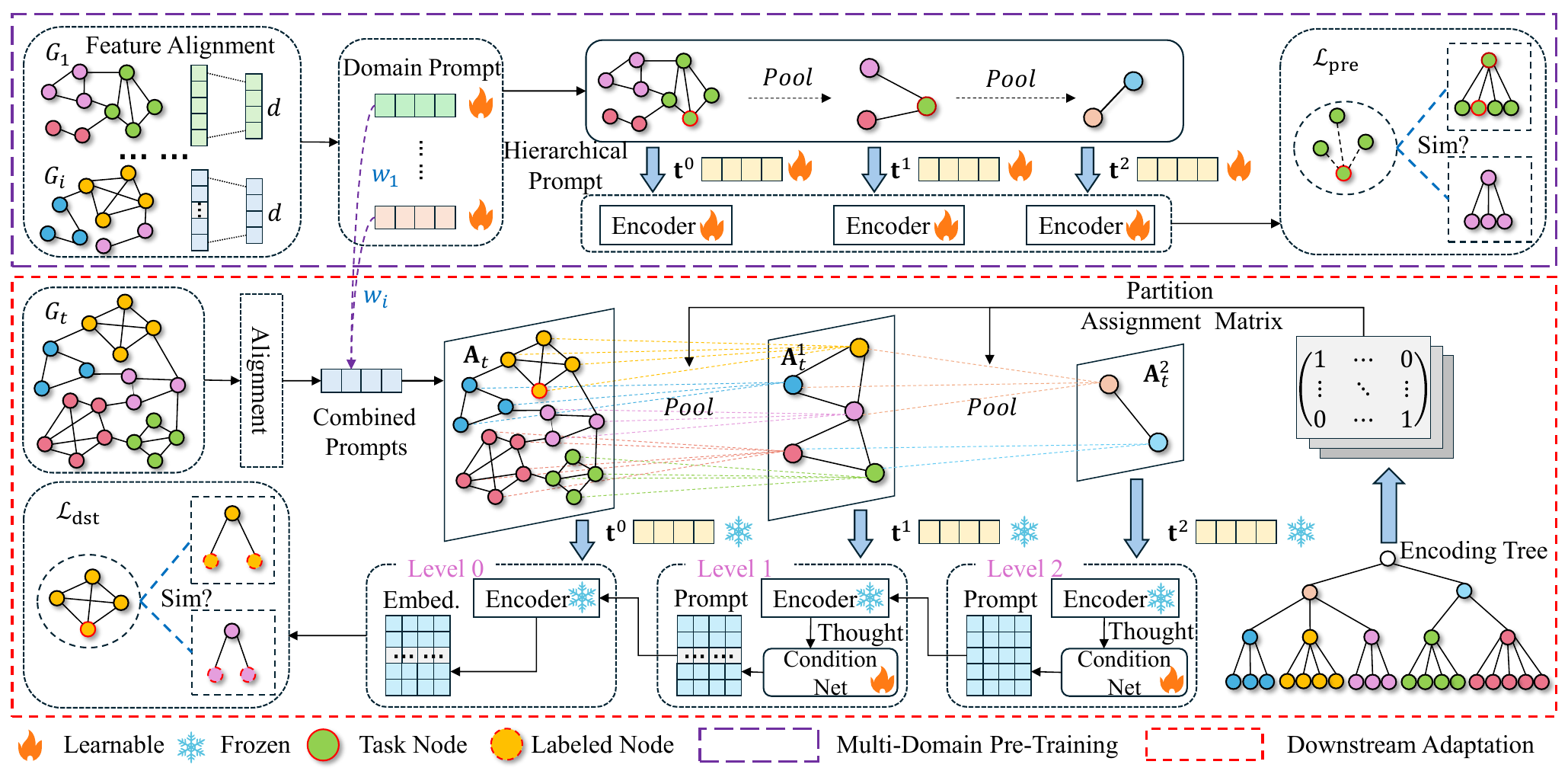}
				\caption{The overview of our proposed framework SEGPrompt.}
				\label{fig:framework}
			\end{figure*}
			
			
			\section{Preliminaries}
			
			\subsubsection{Problem Formulation.}~
			Let $G = (\mathcal{V}, \mathbf{A}, \mathbf{X})$ denote an undirected graph with adjacency matrix $\mathbf{A} \in \mathbb{R}^{|\mathcal{V}| \times |\mathcal{V}|}$ and feature matrix $\mathbf{X} \in \mathbb{R}^{|\mathcal{V}| \times h}$. In this work, we focus on the scenarios of multi-domain pre-training and prompt-based cross-domain adaptation. Consider a collection of unlabeled source graphs $\mathcal{G}_S = \{G_{i}\}_{i=1}^N$ from diverse domains $\mathcal{D}_S$. During pre-training, we jointly optimize a prompt function $g(\cdot)$ and a GNN encoder $f(\cdot)$. The prompt function recalibrates each input graph as $G'_i = g(G_i)$ to align multi-domain knowledge, while the encoder maps the recalibrated graph to node representations $f(G'_i) \in \mathbb{R}^{|\mathcal{V}_{i}| \times d_h}$. In the downstream phase, $f(\cdot)$ is frozen and only $g(\cdot)$ is fine-tuned to adapt to an unseen target graph $G_t \in \mathcal{D}_T$. 
			
			
			\subsubsection{Structural Entropy and Encoding Tree.}~
			Structural entropy extends Shannon entropy to quantify the structural complexity of a graph $G$ under hierarchical partitioning. Minimizing structural entropy yields an optimal encoding tree $\mathcal{T} = \{P_1, \dots, P_K\}$, where $P_i = \{p^i_1, \dots, p^i_{n_i}\}$ denotes the partition at the $i$-th level. The encoding tree $\mathcal{T}$ satisfies three properties: (i) \textit{Non-emptiness}: every part $p \in P_i$ contains at least one graph node; (ii) \textit{Leaf-node correspondence}: each leaf node in $\mathcal{T}$ corresponds to exactly one vertex in $\mathcal{V}$; (iii) \textit{Optimality}: $\mathcal{T}$ is obtained by minimizing the structural entropy of $G$, thereby providing a compact hierarchical representation that suppresses structural redundancy.




			\section{Methodology}
			In this section, we first motivate using encoding trees as compact prompt carriers from the perspective of invariant graph learning. We then present hierarchical prompt pre-training across source domains, and a multi-scale prompt refinement for downstream adaptation, as illustrated in Figure~\ref{fig:framework}.
			
			\subsection{Domain Invariant Learning via Structural Entropy}
			
			To facilitate effective and robust knowledge transfer, we formulate the following assumptions based on the properties of invariant graph learning~\cite{igl,mdgfm}:
			
			\begin{assumption} \label{ass:dil}
				For each graph $G_i$ drawn from a domain $D_i \in \mathcal{D}_S \cup \mathcal{D}_T$ with label $\mathcal{Y}_i$, there exists a domain-invariant subgraph $G^I_i$ and a variant subgraph $G^V_i$ such that $G_i = G^I_i \cup G^V_i$. This decomposition enables the graph representation to generalize to unseen domains, and satisfies,
				\begin{itemize}
					\item \textit{\textbf{Invariant Property:}} for any domain $D_j \in \mathcal{D}_S \cup \mathcal{D}_T$, the probability equality $\mathbb{P}(\mathcal{Y}_i \mid D_j, G^I_i) = \mathbb{P}(\mathcal{Y}_i \mid G^I_i)$ holds.
					\item \textit{\textbf{Sufficient Property:}} given an optimal encoder $f^*(\cdot)$, an optimal classifier $\hat{y}^*(\cdot)$, and any noise independent of $G_i$, \textit{i.e.}, $\epsilon \perp G_i$, the equation $Y_i = \hat{y}^*\bigl(f^*(G^I_i)\bigr) + \epsilon$ holds.
				\end{itemize}

			\end{assumption}
			
			Assumption~\ref{ass:dil}  indicates that a transferable structural representation should preserve the label-relevant information in $G^I_i$ while suppressing the domain-dependent information in $G^V_i$. Accordingly, we design a structure learner $\Phi(\cdot)$ that extracts a compact representation of $G_i$ by retaining invariant information and discarding variant information. This desideratum can be formulated as:
			
			
			\begin{equation} \label{equ:phi}
				\min I(\Phi(G_i);G^V_i) -I(\Phi(G_i);G^I_i),
			\end{equation}
			where $I(\cdot)$ denotes the mutual information.
			
			Since $G^I_i$ and $G^V_i$ are typically latent and unobservable, the objective in Eq.~\ref{equ:phi} is intractable to optimize directly. Therefore, we provide an entropy-based upper bound that motivates a tractable structural surrogate.
			
			\begin{lemma}~\label{pro:min-g}
				Given the invariant subgraph $G^I_i$ and variant subgraph $G^V_i$ of $G_i$, and the subgraph learner $\Phi(\cdot)$, we have:
				\begin{equation} \label{equ:upper}
					I(\Phi(G_i);G^V_i) -I(\Phi(G_i);G^I_i) \leq \mathcal{H}(\Phi(G_i)),
				\end{equation}
				where $\mathcal{H}(\Phi(G_i))$ denotes the entropy of $\Phi(G_i)$.
			\end{lemma}
			
			Lemma~\ref{pro:min-g} shows that an ideal domain-invariant subgraph should have the minimal uncertainty, which motivates us to adopt the optimal encoding tree $\mathcal{T}^*_i$ as $\Phi(G_i)$. Since $\mathcal{T}^*_i$ satisfies the subgraph constraint~\cite{sega} and is generated by minimizing the structural entropy~\cite{ais}: 
			\begin{equation} \label{eq:tree}
				\mathcal{T}^*_i = \mathop{\arg\min}_{\forall{\mathcal{T}_i}:height(\mathcal{T}_i) \leq L } \mathcal{H}^{\mathcal{T}_i}(G_i),
			\end{equation}
			where $height(\mathcal{T}_i)$ is the height of the encoding tree $\mathcal{T}_i$. Note that building $\mathcal{T}^*_i$ in Eq.~\ref{eq:tree} is computationally intractable. To address this, we provide an efficient method for the parallel construction of $\mathcal{T}^*_i$ via subgraph partitioning in Appendix C. 
			
			
			\subsection{Pre-Training via Hierarchical Awareness} 
			\subsubsection{Hierarchical Semantic Alignment.} Graphs from different domains often exhibit diverse feature dimensions. Consequently, to integrate the encoding tree into pre-training, we first project the raw features into a unified dimension and use them as the initial features for the leaf nodes in $\mathcal{T}^*_i$:
			\begin{equation}
				\mathbf{H}^0_{i} = FA(\mathbf{X}_{i}) \in \mathbb{R}^{|\mathcal{V}_{i}|\times d}, \quad \text{for all $G_i \in \mathcal{G}_S$ },
			\end{equation}
			where $d$ represents the unified dimension and $FA(\cdot)$ denotes a feature aligner. In practice, we implement $FA(\cdot)$ using the Principal Component Analysis~\cite{pca}.  
			
			Then, the features of non-leaf nodes $\mathbf{H}^l_{i}$ in the $l$-th level of $\mathcal{T}^*_i$ are obtained by recursively aggregating the features of their corresponding children nodes at level $l-1$ in a bottom-up manner, \textit{i.e.}, $\mathbf{H}^l_i = \mathbf{S}^l_i \mathbf{H}^{l-1}_i$, where $\mathbf{S}^l_i \in \mathbb{R}^{n^{l}_{i} \times n^{l-1}_{i}}$ denotes the partition assignment matrix of $\mathcal{T}$ between two different levels, and $n^{l}_{i}$ denotes the number of nodes at level $l$. The entry $\mathbf{S}^l_i (j,k)$ for the $k$-th child of the $j$-th node $\alpha_j$ is determined by the distribution of structural entropy:
			\begin{equation} \label{eq:s}
				\mathbf{S}^l_i (j,k) = \frac{ \exp(-\mathcal{H}^{\mathcal{T}^*_i}(G_i;\alpha^{<k>}_j))}{\sum_{r=1}^{m^l_j}\exp(-\mathcal{H}^{\mathcal{T}^*_i}(G_i;\alpha^{<r>}_j))}, 
			\end{equation}
			where $\exp(\cdot)$ represents the natural exponential function and $m^l_j$ denotes the number of child nodes of $\alpha_j$.
			
			Although initializing leaf nodes with aligned features $\mathbf{H}^0_i$ ensures dimensional consistency across different encoding trees $\mathcal{T}^*_i$, it does not inherently reconcile the semantic discrepancies arising from heterogeneous domains and hierarchical community structures. To address this, we introduce the concepts of domain prompts $\mathbf{t}_{D_{i}} \in \mathbb{R}^d$ and hierarchical prompts $\mathbf{t}^l \in \mathbb{R}^d$. These prompt vectors are integrated with the original features via the Hadamard product, functioning as adaptive filters to dynamically modulate feature distributions across diverse domains and hierarchical levels. 
			
			Specifically, $\mathbf{t}_{D_i}$ captures unique contextual cues in each source domain to encode domain-specific characteristics. Conversely, $\mathbf{t}^l$ focuses on domain-agnostic generic semantics, serving as a semantic calibrator across different levels to bridge the semantic discrepancies across diverse domains within a unified hierarchical structure. The overall unification process is formulated as follows:
			\begin{equation} \label{eq:ali-pre}
				\tilde{\mathbf{H}}^{l}_i = (\mathbf{t}^l \odot \sigma(\mathbf{t}_{D_i} \odot \mathbf{H}^{l}_i))\mathbf{W}^l, \quad l \in [0, L-1],
			\end{equation}
			where $\sigma(\cdot)$ is a non-linear activation function and $\mathbf{W}^l \in \mathbb{R}^{d \times h}$ is the encoder corresponding to the $l$-th layer in $\mathcal{T}^*_i$.
			
			\subsubsection{Pre-Training Objective.} We design an optimization objective tailored to the hierarchical architecture of the encoding tree $\mathcal{T}^*_i$. As illustrated in Figure~\ref{fig:framework}, this objective adopts a universal task template that performs cross-scale alignment by contrasting leaf node with their corresponding community representations $\tilde{\mathbf{H}}^{l}_i$ across all hierarchical levels. Formally, the pre-training objective can be formulated as an InfoNCE-inspired contrastive loss~\cite{infonce}:
			\begin{equation}\label{equ:loss_pre}
				\mathcal{L}_{\mathrm{pre}} = -\sum_{l=1}^{L-1}  \sum_{v\in\mathcal{G}_S}\ln\frac{\exp(sim(\tilde{\mathbf{H}}^0_v, \tilde{\mathbf{H}}^{l+}_v)/\tau)}{\sum_{l^-}\exp(sim(\tilde{\mathbf{H}}^0_v, \tilde{\mathbf{H}}^{l-}_v)/\tau)},
			\end{equation}
			where $\tau$ is the temperature, $\tilde{\mathbf{H}}^l = \mathrm{stack}^N_{i=1}[\mathbf{H}^l_i]$ represents the concatenation of source domain features. Furthermore $l^+$ and $l^-$ denote the communities that a vertex $v$ belongs to and does not belong to at the $l$-th level, respectively.
			
			
			\subsection{Adaptation via Hierarchical Prompting}
			\subsubsection{Coarse-to-Fine Structural Prompt Refinement.} Downstream adaptation aims to transfer the hierarchical structural knowledge learned during pre-training to target graphs for mitigating domain misalignment. To achieve this, we maintain consistency with the pre-training phase by employing the same feature aligner $FA(\cdot)$ to unify the dimensions of the target graph $G_t$, and obtain the initial features of the encoding tree via bottom-up feature aggregation, \textit{i.e.}, $\mathbf{H}^l_t = \mathbf{S}^l_t \mathbf{H}^{l-1}_t$. Then, we selectively assemble source domain prompts $\textbf{t}_{D_i}$ to facilitate feature adaptation on $D_t$:
			\begin{equation} \label{eq:ali_dst}
				\hat{\mathbf{H}}^{l}_t = \mathbf{t}^l \odot \sigma(\sum\nolimits^{N}_{i=1} w_i \mathbf{t}_{D_i} \odot \mathbf{H}^{l}_t), \quad l \in [0, L-1],
			\end{equation}
			where $w_i$ is the trainable coefficient and $\sum^N_{i=1} w_i=1$.
			
			To enable structure-aware adaptation at multiple granularities, we use the encoding tree of $G_t$ to construct a hierarchy
			of progressively coarsened target graphs. At each level, a graph encoder transforms the corresponding compressed graph into a level-specific structural context $\widetilde{\mathbf{H}}_t^l$, which captures structural patterns at the current resolution. For each $l>0$, this context is propagated along the encoding tree to generate node-specific prompts for the
			next finer level, allowing coarse-grained structural information to progressively guide fine-grained adaptation. Repeating this process yields a top-down multi-scale prompt refinement mechanism that integrates global structural organization with local node-level patterns.
			\begin{equation} \label{eq:thought}
				\tilde{\mathbf{H}}^l_t = \mathcal{S}(\mathbf{A}^l_t)(\hat{\mathbf{H}}^{l}_t + \lambda \mathbf{P}^l) \mathbf{W}^l;~~~\mathbf{A}^{l}_t = \mathbf{S}^l_t\mathbf{A}^{l-1}_t(\mathbf{S}^l_t)^{\mathrm{T}},
			\end{equation}
			where $\lambda$ is a hyper-parameter, $\mathbf{A}^{l}_t$ denotes the compressed graph at the $l$-th level with $\mathbf{A}^{0}_t = \mathbf{A}_t$, and $\mathcal{S}(\cdot)$ represents a polynomial function that $\mathcal{S}(\mathbf{A}^{l}_t)=\frac{1}{K}\sum_{k=1}^{K}(\mathbf{A}^{l}_t)^k$. Furthermore, $\mathbf{P}^l$ denotes the level-specific node prompt with $\mathbf{P}^{L-1}$ being the zero vector, which is conditionally generated from the structural context extracted at the preceding coarser level:
			\begin{equation} \label{eq:cond}
				\mathbf{P}^{l} = \mathrm{CondNet}\big( (\mathbf{S}^{l+1}_t)^{\mathrm{T}} \tilde{\mathbf{H}}^{l+1}_t \big) \in \mathbb{R}^{n^{l}_t \times d},
			\end{equation}
			where $\mathrm{CondNet}(\cdot)$ is a conditional network implemented as a Multi-Layer Perceptron (MLP)~\cite{gcot}, which generates node-specific prompts for each node based on the context inherited from the preceding level. These prompts encapsulate both the multi-domain knowledge inherited from pre-training and the structural inference constraints of $G_t$, thereby facilitating decision-making for downstream tasks.
			
			\textbf{Down-Prompting Objective.} Consistent with the pre-training phase, we employ a universal task template based on subgraph-community similarity to formulate the down-prompting objective, which can simultaneously accommodates both node and graph classification tasks. Specifically, given a labeled training set $\Omega = \{ (x_1,y_1), (x_2, y_2), \cdots, (x_m, y_m)\}$, where $x_i$ is either a node or a graph instance, $y_i \in \mathcal{Y}$ is the class label of $x_i$, and $\mathcal{Y}$ is the set of all possible class labels. The downstream classification objective is reformulated as determining the highest similarity between the query sample and the class prototype derived from labeled nodes:
			\begin{equation} \label{eq:dst}
				\mathcal{L}_{\mathrm{dst}} = - \sum_{(x_i, y_i) \in \Omega}\ln \frac{\exp(sim(\tilde{\mathbf{H}}_{x_i}, \bar{\mathbf{H}}_{y_i})/\tau)}{ \sum_{y \in \mathcal{Y}} \exp(sim(\tilde{\mathbf{H}}_{x_i}, \bar{\mathbf{H}}_{y})/\tau) }
			\end{equation}
			where $\tilde{\mathbf{H}}_{x_i}$ denotes the node or ego-graph embeddings, and $\bar{\mathbf{H}}_{y_i}$ represents the class prototype formed by the average embedding of labeled samples in the $y_i$-th class.
			
			
			\section{Theoretical Analysis}
			In this section, we provide theoretical evidence to support the robustness and generalization capabilities of our method. Detailed proofs are provided in Appendix B.
			
			\subsection{Robustness of Multi-Domain Generalization} \label{section-robust}
			According to Assumption~\ref{ass:dil}, the robustness of multi-domain knowledge transfer depends on the information content of domain-specific invariant subgraph $G^I_i$ and variant subgraph $G^V_i$ contained in the pre-trained encoder $f(\cdot)$. From an information-theoretic perspective,  minimizing the pre-training loss $\mathcal{L}_\mathrm{pre}$ in Eq.~\ref{equ:loss_pre} is equivalent to maximizing the mutual information $I(f(\mathcal{T}^*_i);f(G^0_i))$ between the feature-only source graph $G^0_i=(\mathbf{I}_i,\mathbf{X}_i)$ and the corresponding hierarchical representations of $\mathcal{T}^*_i$. This equivalence allows us to establish a formal bridge between the optimization of $\mathcal{L}_\mathrm{pre}$ and the principles of domain invariant learning.
			\begin{lemma}\label{pro:mi_invar}
				Minimizing $\mathcal{L}_\mathrm{pre}$ is equivalent to maximizing the mutual information between $f(\mathcal{T}^*_i)$ and $G^I_i$:
				\begin{equation}
					I(f(\mathcal{T}^*_i);G^I_i) \geq I(f(\mathcal{T}^*_i);f(G^0_i)) -  I(\mathcal{T}^*_i;G^V_i|G^I_i).
				\end{equation}
			\end{lemma}
			
			Lemma~\ref{pro:mi_invar} demonstrates that when $\mathcal{T}^*_i$ serves as the carrier of GPL, $\mathcal{L}_\mathrm{pre}$ can capture structural information of $G^I_i$. It is beneficial for enhancing the robustness of the pre-trained encoder $f(\cdot)$, as it effectively reduces redundant and noisy information in source domains. Note that $I(\mathcal{T}^*_i;G^V_i|G^I_i)$ represents the conditional information of $G^V_i$ in $\mathcal{T}^*_i$ given $G^I_i$, which is a constant given $\mathcal{T}^*_i$~\cite{se-ood}.
			
			\textbf{Remark.} The pre-training loss $\mathcal{L}_\mathrm{pre}$ constructed with community information is equivalent to applying a masking mechanism over the GNN message-passing matrix~\cite{structcomp}, which can be regarded as introducing an additional regularization term in $\mathcal{L}_\mathrm{pre}$, rendering the pre-trained encoder $f(\cdot)$ more robust to minor perturbations.
			
			\subsection{Effectiveness of Multi-Domain Generalization} \label{section-effective}
			Let $\mathcal{G}_S=\{G_i\}_{i=1}^{N}$ denote the source graphs, with $\mathbb{P}_i$ the graph-instance distribution induced by $G_i$, and let $\mathbb{P}_t$ denote that of the unseen target graph. Under the covariate-shift assumption $\mathbb{P}_i(Y\mid G)=\mathbb{P}_t(Y\mid G)$~\cite{mdgfm}, suppose that $\mathbb{P}_t$ can be approximated by $\sum_{i=1}^{N}\pi_i\mathbb{P}_i$, where $\boldsymbol{\pi}\in\Delta_N:=\{\boldsymbol{\pi}\in\mathbb{R}_+^N:\sum_{i=1}^{N}\pi_i=1\}$. If the encoder $f(\cdot)$ and classifier $c(\cdot)$ are $K_f$- and $K_c$-Lipschitz, respectively, then $q=c\circ f$ is $K_fK_c$-Lipschitz. Aggregating the single-source domain generalization bound~\cite{you-domain} over $\mathcal{G}_S$ gives the following proposition.
			
			\begin{proposition}\label{pro:error}
				Let $\mathcal{Q}=\{q:\mathcal{G}\rightarrow\mathbb{R}\mid q=c\circ f\}$ be a hypothesis class of bounded real-valued functions with $\operatorname{Pdim}(\mathcal{Q})=d$. With probability at least $1-\delta$ over the samples from $\mathcal{G}_S$, the target-domain risk $\epsilon_t(q_t)$ satisfies:
				\begin{equation*}\label{eq:target_risk}
					\begin{aligned}
						\epsilon_t(q_t)
						\leq {}&
						\sum\nolimits_{i=1}^{N}\pi_i
						\left[
						\widehat{\epsilon}_i(q_i)
						+2K_fK_c d_W(\mathbb{P}_i,\mathbb{P}_t)
						\right]
						\\
						&+\sum_{i=1}^{N}\pi_i
						\sqrt{
							\frac{4d}{n_i}\log\left(\frac{en_i}{d}\right)
							+\frac{1}{n_i}\log\left(\frac{N}{\delta}\right)}
						+\Delta_{\boldsymbol{\pi}},
					\end{aligned}
				\end{equation*}
				where $\widehat{\epsilon}_i(q_i)$ denotes the empirical risk on $G_i$, $n_i$ is its number of graph instances, and $d_W(\cdot,\cdot)$ is the 1-Wasserstein distance between graph-instance distributions. The residual term is
				\begin{equation*}\label{eq:delta_pi}
					\Delta_{\boldsymbol{\pi}}
					=\sum\nolimits_{i=1}^{N}\pi_i
					\min\left\{
					\left|\epsilon_i(q_i)-\epsilon_i(q_t)\right|,
					\left|\epsilon_t(q_i)-\epsilon_t(q_t)\right|
					\right\}.
				\end{equation*}
			\end{proposition}
			
			Proposition~\ref{pro:error} indicates that tightening the target risk bound depends on minimizing the empirical source risk $\hat{\epsilon}_{i}(q_{i})$ and the domain divergence term $2K_fK_cd_W(\mathbb{P}(G_i), \mathbb{P}(G_t))$. While the former can be controlled by the pre-training strategy in Lemma~\ref{pro:mi_invar}, and the later requires us to regularize the Lipschitz constant $K_f$~\cite{graphda}.

			\begin{proposition}\label{pro:kf}
				Consider the $L$-level prompt-aware graph encoder $f(\cdot)$ operating on the hierarchical compressed graphs, where level $L-1$ is the coarsest level and level $0$ is the finest level. For each source domain $i$, suppose that, at level $l$, the prompt-aware transformation is $K_l$-Lipschitz, and the corresponding graph filter has Lipschitz constant $K_{\mathcal M,i}^l$ and maximum response magnitude $\rho_i^l$. Then, the Lipschitz constant of $f(\cdot)$ is upper-bounded by
				\begin{equation}\label{eq:kf}
					K_f
					\leq
					\max_i
					\Biggl\{
					T_{1,i}^{0}
					+
					\sum_{j=1}^{L-1}
					\left(
					\prod_{r=0}^{j-1}T_{2,i}^{r}
					\right)
					T_{1,i}^{j},
					\;
					\prod_{j=0}^{L-1}T_{2,i}^{j}
					\Biggr\}.
				\end{equation}
				where $T_{1,i}^l=K_lK_{\mathcal M,i}^l$ measures the sensitivity of the level-$l$ encoder to structural variations, while $T_{2,i}^l=K_l\rho_i^l$ bounds how much a representation difference can be amplified after passing through level $l$.
			\end{proposition}
			
			Proposition~\ref{pro:kf} reveals that the upper bound on the Lipschitz constant $K_f$ depends on the cross-level representation amplification factor $T_{2,i}^l$. Reducing $T_{2,i}^l$ limits the amplification of representation differences across hierarchical levels and consequently decreases the Lipschitz-dependent domain-divergence term in the target-domain risk bound. Building on this result, we next establish a formal guarantee showing how the proposed method controls $T_{2,i}^l$.
			
			\begin{proposition}\label{pro:tighter}
				At level $l$, let
				$\mathcal S_k(\mathbf A_i^l)
				=\frac{1}{k}\sum_{s=1}^{k}(\mathbf A_i^l)^s$
				be the $k$-step graph filter for $k\geq1$, and let
				$\mathcal S_0(\mathbf A_i^l)=\mathbf I$
				be the zero-step filter. Suppose that the compressed adjacency matrix is spectrally normalized such that
				$\|\mathbf A_i^l\|_{\mathrm{op}}\leq1$.
				Let
				$\rho_i^l(k)=\|\mathcal S_k(\mathbf A_i^l)\|_{\mathrm{op}}$
				and $\rho_i^l(0)=1$
				denote their maximum response magnitudes, respectively.
				Then,
				$T_{2,i}^l(k)
				\leq K_l\rho_i^l(0)=T_{2,i}^l(0)$.
				Consequently, for any
				$j\in\{0,\ldots,L-1\}$,
				\begin{equation}
					\prod\nolimits_{l=0}^{j}T_{2,i}^l(k)
					\leq
					\prod\nolimits_{l=0}^{j}T_{2,i}^l(0).
				\end{equation}
			\end{proposition}
			
			Proposition~\ref{pro:tighter} shows that the $k$-step graph filter yields no-larger cross-level amplification factors than the zero-step filter. Since both terms on the right-hand side of Eq.~\ref{eq:kf} are non-decreasing in these factors, the $k$-step graph filter produces a no-larger upper bound on $K_f$. Therefore, incorporating hierarchical structural contexts through the encoding-tree-induced compressed graphs yields a no-looser, and potentially tighter, certified target-domain risk bound.
			
			\newcommand{\std}[1]{{\scriptsize$\pm$#1}}
			\begin{table*}[t]
				\centering
				\resizebox{\textwidth}{!}{
					\begin{tabular}{l|ccccc|ccccc}
						\toprule
						Methods & \multicolumn{5}{c}{Node Classification}
						& \multicolumn{5}{c}{Graph Classification} \\
						\cmidrule[0.5pt](lr){2-11}
						& Cora & CiteSeer & PubMed & Photo & Computers
						& Cora & CiteSeer & PubMed & Photo & Computers \\
						\midrule
						GCN
						&29.4\std{4.2} &31.0\std{4.9} &40.9\std{7.1} &40.1\std{7.3} &34.6\std{9.0}
						&38.6\std{6.3} &29.9\std{7.2} &47.3\std{7.1} &56.0\std{5.3} &39.3\std{6.3} \\
						GAT
						&29.0\std{5.3} &29.5\std{3.3} &40.1\std{5.2} &35.6\std{6.5} &33.2\std{6.6}
						&35.6\std{5.1} &26.8\std{6.9} &41.7\std{7.0} &50.2\std{5.0} &37.3\std{6.7} \\
						SEP-N/SEP-G
						&32.7\std{6.1} &31.5\std{4.4} &40.3\std{8.2} &41.7\std{7.9} &34.2\std{6.4}
						&37.4\std{7.0} &32.3\std{8.1} &48.5\std{7.9} &56.3\std{5.4} &38.6\std{6.3} \\
						\midrule
						DGI/InfoGraph
						&30.8\std{4.4} &31.9\std{4.4} &40.1\std{6.2} &47.2\std{6.0} &37.1\std{6.4}
						&41.8\std{4.9} &31.0\std{5.1} &47.9\std{6.8} &59.9\std{5.1} &41.3\std{6.7} \\
						gCooL
						&38.4\std{9.1} &34.8\std{8.6} &45.0\std{7.9} &46.5\std{8.7} &41.5\std{7.6}
						&45.3\std{7.7} &38.3\std{8.4} &51.9\std{10.7} &57.3\std{8.5} &44.1\std{9.1}\\
						StructComp
						&36.4\std{7.9} &32.2\std{7.5} &39.7\std{8.1} &48.1\std{8.0} &41.1\std{6.6}
						&44.2\std{8.2} &36.3\std{8.6} &50.8\std{10.5} &62.1\std{9.9} &45.2\std{10.3} \\
						DKGCCL
						&36.8\std{7.7} &36.2\std{7.3} &38.1\std{9.2} &46.9\std{8.2} &38.2\std{9.4}
						&46.6\std{9.8} &38.2\std{8.2} &50.3\std{10.2} &49.5\std{9.8} &43.7\std{11.6} \\
						\midrule
						GPF
						&37.9\std{8.5} &39.9\std{6.1} &44.5\std{8.9} &49.8\std{7.5} &39.8\std{7.2}
						&42.8\std{8.5} &36.9\std{7.7} &46.6\std{10.4} &57.6\std{10.2} &45.8\std{9.2} \\
						GraphPrompt+
						&33.7\std{8.7} &32.7\std{8.8} &44.6\std{9.8} &54.5\std{8.5} &43.1\std{10.1}
						&42.9\std{7.6} &36.7\std{9.5} &50.9\std{10.3} &58.4\std{8.7} &42.5\std{11.4} \\
						ProNoG
						&43.3\std{9.4} &39.6\std{10.6} &48.6\std{10.8} &62.8\std{7.0} &51.5\std{8.4}
						&48.9\std{10.7} &\underline{45.2\std{9.6}} &\underline{54.2\std{11.4}} &63.1\std{8.7} &49.6\std{10.5} \\
						GCoT
						&\underline{49.6\std{7.7}} &42.8\std{9.6} &51.8\std{9.9}
						&\underline{66.6\std{8.0}} &\underline{53.5\std{8.6}}
						&52.3\std{8.1} &44.6\std{9.3} &53.9\std{8.4} &62.8\std{8.1} &50.9\std{7.7} \\
						MSGCoT
						&\textbf{50.4\std{11.5}} &\underline{43.5\std{11.0}} &51.7\std{11.9} &52.4\std{10.6} &46.5\std{14.0}
						&53.5\std{11.7} &44.2\std{10.5} &\underline{54.2\std{10.7}} &60.9\std{9.4} &49.3\std{12.6} \\
						\midrule
						GCOPE
						&35.6\std{11.9} &40.7\std{9.4} &45.4\std{8.7} &52.5\std{9.4} &44.7\std{10.7}
						&44.3\std{7.2} &39.1\std{8.4} &50.8\std{8.1} &61.8\std{6.5} &\underline{51.1\std{7.1}} \\
						MDGPT
						&42.3\std{7.8} &37.3\std{7.0} &50.9\std{7.7} &63.6\std{7.2} &49.8\std{8.8}
						&49.1\std{7.6} &43.6\std{8.3} &53.9\std{9.8} &62.4\std{6.7} &49.6\std{7.6} \\
						SAMGPT
						&45.7\std{11.6} &34.9\std{7.6} &45.3\std{10.9} &56.3\std{10.1} &45.4\std{9.4}
						&\underline{54.1\std{8.0}} &39.0\std{10.1} &52.3\std{7.3}
						&57.6\std{10.2} &44.7\std{8.6} \\
						MDGFM
						&46.9\std{8.4} &40.0\std{8.4} &48.2\std{8.8} &64.5\std{9.3} &44.1\std{8.0}
						&53.5\std{9.5} &42.9\std{8.9} &51.7\std{7.7}
						&\underline{63.3\std{9.7}} &47.7\std{8.2} \\
						BRIDGE
						&42.2\std{7.3} &35.3\std{8.6} &49.2\std{8.5}
						&62.7\std{11.4} &50.0\std{10.1}
						&50.6\std{8.7} &42.1\std{8.2}
						&53.7\std{9.4} &60.2\std{8.8}
						&47.7\std{8.9} \\
						MDGMIX
						&41.6\std{8.1} &37.5\std{8.5} &\underline{51.9\std{8.5}} &59.7\std{10.0} &44.2\std{13.2}
						&49.7\std{7.4} &41.6\std{10.0} &\underline{54.2\std{10.2}} &57.1\std{10.0} &44.2\std{9.3} \\
						\midrule
						\textbf{SEGPrompt}
						&48.1\std{9.2} &\textbf{44.3\std{10.5}}
						&\textbf{57.4\std{11.1}} &\textbf{69.4\std{10.2}}
						&\textbf{57.6\std{11.5}}
						&\textbf{54.4\std{9.1}} &\textbf{46.8\std{10.1}}
						&\textbf{56.5\std{12.5}} &\textbf{66.2\std{10.3}}
						&\textbf{54.8\std{11.4}} \\
						\bottomrule
				\end{tabular}}
				\caption{Cross-dataset transfer learning performance (mean accuracy $\pm$ std) of one-shot classification. The best and runner-up results are shown in \textbf{bold} and \underline{underline}, respectively. `N/A' is task inapplicability and `OOM' denotes an out-of-memory issue.}
				\label{exp:cross-dataset}
			\end{table*}

			\section{Experiments}
			
			\subsection{Experimental Setups}
			
			\subsubsection{Datasets.} To comprehensively evaluate our method, we select eight benchmark datasets spanning three domains: 
			({\romannumeral 1}) \textit{Academic Domain:} Cora, CiteSeer, PubMed, and Ogbn-Arxiv~\cite{cora-data,ogbn-data}. ({\romannumeral 2}) \textit{E-Commerce Domain:} Photo, Computers, and Ogbn-Products~\cite{amazon-co-data,ogbn-data}. ({\romannumeral 3}) \textit{Social Network Domain:} Reddit~\cite{reddit}. Detailed statistics of these datasets are provided in Appendix E.1.
			
			\subsubsection{Comparison Methods.} We compare SEGPrompt with the following methods, which are described in Appendix E.2. 
			\begin{itemize}
				\item \textit{Single-Domain Supervised:}
				GCN~\cite{gcn}, GAT~\cite{gat}, and SEP-N/SEP-G~\cite{sep-n}.
				
				\item \textit{Single-Domain Self-Supervised:}
				DGI~\cite{dgi}, InfoGraph~\cite{infograph}, gCooL~\cite{gcool}, StructComp~\cite{structcomp}, and DKGCCL~\cite{dkgccl}.
				
				\item \textit{Single-Domain Pre-training and Prompt Fine-tuning:}
				GraphPrompt+~\cite{graphprompt+}, GPF~\cite{gpf},
				ProNoG~\cite{pronog}, GCoT~\cite{gcot} and MSGCoT~\cite{msgcot}.
				
				\item \textit{Multi-Domain Pre-training:}
				GCOPE~\cite{gcope}, MDGPT~\cite{mdgpt}, SAMGPT~\cite{samgpt},
				MDGFM~\cite{mdgfm}, BRIDGE~\cite{bridge} and MDGMIX~\cite{mdgmix}. 
			\end{itemize}
			
			
			
			\begin{table}[h!]
				\centering
				\resizebox{0.9\columnwidth}{!}{
					\begin{tabular}{lccc}
						\toprule
						Method & Reddit & Ogbn-Arxiv & Ogbn-Products \\
						\midrule
						GPF & 63.5\std{6.4} & 16.9\std{8.2} & - \\
						GraphPrompt+ & 64.1\std{6.3} & 17.1\std{4.5} & - \\
						\midrule
						StructComp & 68.6\std{5.2} & 22.4\std{4.7} & 19.9\std{3.7} \\
						DKGCCL & 57.0\std{4.2} & 23.7\std{5.3} & 21.7\std{4.8} \\
						\midrule
						\textbf{SEGPrompt} & \textbf{76.1\std{4.8}} & \textbf{24.9\std{5.3}} & \textbf{22.1\std{3.6}} \\
						\bottomrule
				\end{tabular}}
				\caption{One-shot node classification on large-scale graphs.}
				\label{exp:large-scale}
			\end{table}

			\subsubsection{Evaluation and Implementation Details.}
			We evaluate both node and graph classification under the $m$-shot setting, with $m$ labeled instances randomly sampled per class in the target graph. Following~\cite{samgpt,mdgmix}, we use ego-graphs for graph classification and report the mean and standard deviation over 100 random splits. All experiments are conducted on an NVIDIA RTX 6000 Ada GPU with 48 GB memory. Further evaluation and implementation details are provided in Appendix~E.3.

			\begin{table*}[t]
				\centering
				\resizebox{\textwidth}{!}{
					\begin{tabular}{l|cc|cc|cc|cc|cc|cc|cc|cc}
						\toprule
						Target
						& \multicolumn{4}{c|}{PubMed}
						& \multicolumn{4}{c|}{Photo}
						& \multicolumn{4}{c|}{Computers}
						& \multicolumn{4}{c}{Reddit} \\
						\midrule
						Shot
						& \multicolumn{2}{c|}{$m=1$} & \multicolumn{2}{c|}{$m=5$}
						& \multicolumn{2}{c|}{$m=1$} & \multicolumn{2}{c|}{$m=5$}
						& \multicolumn{2}{c|}{$m=1$} & \multicolumn{2}{c|}{$m=5$}
						& \multicolumn{2}{c|}{$m=1$} & \multicolumn{2}{c}{$m=5$} \\
						\midrule
						\textbf{SEGPrompt}
						& 57.4\std{11.1} & $\Delta$ & 66.4\std{6.9} & $\Delta$
						& 69.4\std{10.2} & $\Delta$ & 83.9\std{4.5} & $\Delta$
						& 57.6\std{11.5} & $\Delta$ & 69.9\std{6.6} & $\Delta$
						& 74.5\std{4.9} & $\Delta$ & 86.4\std{1.0} & $\Delta$ \\
						- (w/o $\mathbf{t}_{D}$)
						& 54.7\std{12.7} & \underline{4.8} & 63.5\std{6.3} & 4.5
						& 68.0\std{11.9} & 2.1 & 82.2\std{4.5} & 2.0
						& 53.3\std{10.1} & \underline{7.4} & 68.7\std{5.8} & 1.8
						& 73.7\std{4.3} & 1.1 & 84.8\std{0.8} & 1.8 \\
						- (w/o $\mathbf{t}^{l}$)
						& 54.1\std{12.7} & \textbf{5.9} & 63.0\std{6.9} & \underline{5.2}
						& 66.3\std{10.0} & \underline{4.5} & 74.1\std{6.3} & \underline{11.7}
						& 53.8\std{10.3} & 6.6 & 67.3\std{6.7} & \underline{3.8}
						& 71.6\std{5.6} & \textbf{4.0} & 84.9\std{1.5} & 1.7 \\
						- (w/o $\mathbf{P}^{l}$)
						& 54.7\std{11.9} & \underline{4.8} & 61.8\std{5.6} & \textbf{7.0}
						& 57.3\std{9.1} & \textbf{17.5} & 60.8\std{6.4} & \textbf{27.5}
						& 46.4\std{8.8} & \textbf{19.4} & 55.9\std{7.3} & \textbf{20.1}
						& 71.8\std{4.8} & \underline{3.7} & 83.4\std{1.0} & \textbf{3.4} \\
						\bottomrule
				\end{tabular}}
				\caption{Accuracy (\%) with relative decrease ($\Delta\%$) of ablation on few-shot node classification.}
				\label{exp:ablation-node}
			\end{table*}
			
			\subsection{Experimental Results}
			
			\subsubsection{Exp-1: Generalization Evaluation.}
			We evaluate the generalization ability of SEGPrompt under cross-dataset and cross-domain transfer settings. Table~\ref{exp:cross-dataset} reports the results on one-shot node classification and graph classification tasks. The right panel of Figure~\ref{fig:reddit-efficiency-accuracy} further illustrates the cross-domain transfer performance on Reddit dataset.
			
			
			The results demonstrate that:
			({\romannumeral 1})~SEGPrompt achieves the best performance on most target graphs in Table~\ref{exp:cross-dataset}, showing its strong generalization ability across different datasets and tasks.
			({\romannumeral 2})~As shown in the right panel of Figure~\ref{fig:reddit-efficiency-accuracy}, SEGPrompt also performs best on Reddit from the unseen social network domain, indicating that the learned hierarchical structural knowledge can transfer beyond the source domains.
			({\romannumeral 3})~Some multi-domain baselines are surpassed by single-domain methods, revealing the risk of negative transfer when redundant source structures are directly aligned. In contrast, SEGPrompt mitigates this issue by using entropy-minimized encoding trees as compact prompt carriers.
			Overall, these findings substantiate our theoretical analysis regarding generalization capability.
			
			\subsubsection{Exp-2: Robustness Evaluation.}
			
\begin{figure}[t]
				\centering
				\includegraphics[width=\linewidth]{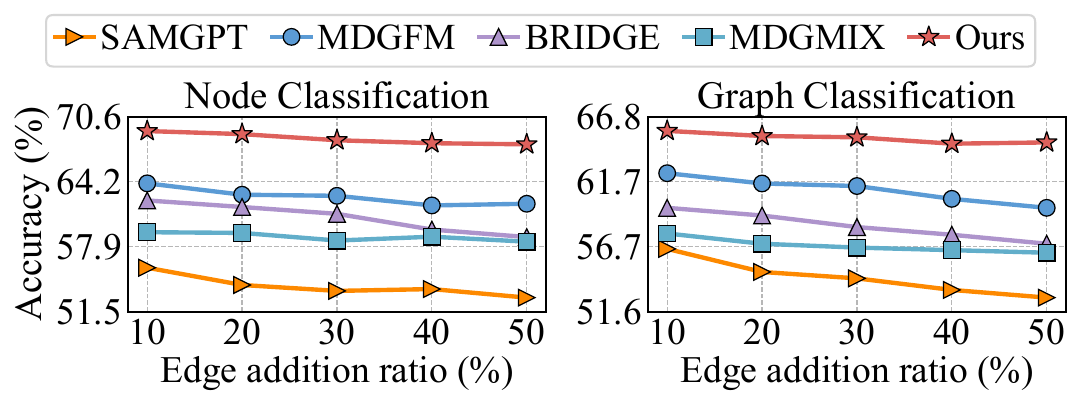}
				\caption{Robustness evaluation on the Photo dataset.}
				\label{fig:robustness}
			\end{figure}

			We evaluate robustness by randomly injecting false edges into the source graph, varying the addition ratio from 10\% to 50\% of the original edge count, as shown in Fig.~\ref{fig:robustness}.
			
			The results demonstrate that:
			({\romannumeral 1})~SEGPrompt consistently achieves the best performance across different perturbation ratios, showing reliable transfer under noisy source graphs.
			({\romannumeral 2})~Although all methods degrade as the perturbation ratio increases, SEGPrompt exhibits a noticeably milder drop. This resilience is attributed to the entropy-minimizing coding tree, which effectively reduces redundant links within the source graph.
			({\romannumeral 3})~The baselines are more sensitive to source-side perturbations, suggesting that raw-topology or representation-level alignment may propagate false edges as noisy transferable patterns. Overall, these findings substantiate our theoretical analysis regarding robustness.

			\subsubsection{Exp-3: Scalability Evaluation.}
\begin{figure}[t]
				\centering
				\includegraphics[width=\columnwidth]{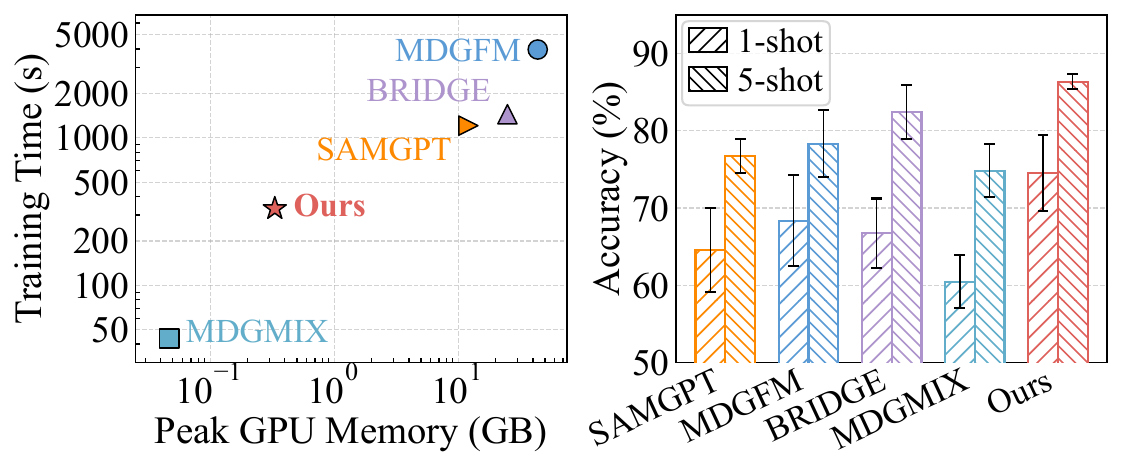}
				\caption{Efficiency and accuracy comparison on Reddit.}
				\label{fig:reddit-efficiency-accuracy}
			\end{figure}

			We conduct scalability experiments to investigate efficiency and large-graph applicability of SEGPrompt. The efficiency comparison on Reddit, including pre-training time, peak GPU memory, and few-shot accuracy, is shown in Fig.~\ref{fig:reddit-efficiency-accuracy}. For SEGPrompt, the construction time of source encoding trees is included in the training time. We report one-shot node classification results on large-scale graphs in Table~\ref{exp:large-scale}. 
			
			The results demonstrate that:
			({\romannumeral 1})~As shown in Figure~\ref{fig:reddit-efficiency-accuracy}, SEGPrompt achieves an efficiency-resource trade-off, requiring lower training time and GPU memory than most multi-domain baselines while maintaining higher accuracy.
			({\romannumeral 2})~Table~\ref{exp:large-scale} shows that SEGPrompt performs best on Reddit, Ogbn-Arxiv, and Ogbn-Products, indicating that encoding-tree compression does not sacrifice large-graph effectiveness.

			\subsubsection{Exp-4: Prompt Component Evaluation.}
			We conduct ablation studies to investigate the contribution of each prompting component in SEGPrompt, including domain prompts $\mathbf{t}_{D}$, hierarchical prompts $\mathbf{t}^{l}$, and coarse-to-fine node-specific prompts $\mathbf{P}^{l}$. The results are reported in Table~\ref{exp:ablation-node}.
			
			The results demonstrate that:
			({\romannumeral 1})~Removing any prompting component consistently degrades the performance of SEGPrompt, which verifies the necessity of prompt-aware adaptation across domains and hierarchical levels.
			({\romannumeral 2})~The variant without $\mathbf{P}^{l}$ suffers the largest performance drop on most datasets, especially on Photo and Computers. This indicates that coarse-to-fine node-specific prompt refinement plays a critical role in transferring hierarchical structural knowledge to target graphs.
			({\romannumeral 3})~Removing $\mathbf{t}_{D}$ or $\mathbf{t}^{l}$ also leads to clear performance degradation, demonstrating that domain-specific prompts and hierarchical prompts are both important for mitigating domain discrepancies and aligning multi-scale semantics during pre-training.
			
			\textbf{Note:} Additional experimental results are deferred to Appendix~E.4.
			\section{Conclusion}
			In this work, we propose SEGPrompt, a structural entropy-elicited GPL framework for robust knowledge transfer to unseen target graphs. By employing compact encoding trees obtained through structural entropy minimization as prompt carriers, SEGPrompt organizes multi-scale structural knowledge while reducing redundancy. Furthermore, SEGPrompt combines domain-specific and level-specific prompts during pre-training with coarse-to-fine node-specific prompt refinement during adaptation. Both theoretical analysis and empirical evaluation demonstrate the effectiveness of our method. Future work will explore privacy-preserving multi-domain pre-training and extensions to more complex structures, including temporal graphs and hypergraphs.

			\section*{Acknowledgments}
			This work was supported by the Key Program of the National Natural Science Joint Foundation of China (U23A20298), the National Natural Science Foundation of China (62662073), the Yunnan Fundamental Research Project (202501AS070102), the Program of Yunnan Key Laboratory of Intelligent Systems and Computing (202549CE340006), the Future Industry Science and Technology Special Project of Yunnan University (\mbox{YDWLCY202505}), and the Interdisciplinary Team Program of Yunnan University (CZ30301022604).

			\bibliography{aaai2027}

@article{gnn-survey,
	author={Wu, Zonghan and Pan, Shirui and Chen, Fengwen and Long, Guodong and Zhang, Chengqi and Yu, Philip S.},
	journal={IEEE Transactions on Neural Networks and Learning Systems}, 
	title={A Comprehensive Survey on Graph Neural Networks}, 
	year={2021},
	volume={32},
	number={1},
	pages={4--24},
	publisher={IEEE}
}

@book{ais,
	author       = {Angsheng Li},
	title        = {Science of Artificial Intelligence: The Mathematical Principles of Intelligence},
	publisher    = {Science Press},
	year         = {2024}        
}

@inproceedings{sega,
	title={SEGA: Structural Entropy Guided Anchor View for Graph Contrastive Learning},
	author={Wu, Junran and Chen, Xueyuan and Shi, Bowen and Li, Shangzhe and Xu, Ke},
	booktitle = {Proceedings of the 40th International Conference on Machine Learning \normalfont{(ICML)}},
	pages={37293--37312},
	year={2023}
}

@inproceedings{bridge,
	title={How Much Can Transfer? BRIDGE: Bounded Multi-Domain Graph Foundation Model with Generalization Guarantees},
	author={Yuan, Haonan and Sun, Qingyun and Shi, Junhua and Fu, Xingcheng and Hooi, Bryan and Li, Jianxin and Yu, Philip S},
	booktitle={Proceedings of the 42nd International Conference on Machine Learning \normalfont{(ICML)}},
	pages={73604--73644}, 
	year={2025}
}

@inproceedings{mdgfm,
	title={Multi-Domain Graph Foundation Models: Robust Knowledge Transfer via Topology Alignment},
	author={Wang, Shuo and Wang, Bokui and Shen, Zhixiang and Deng, Boyan and others},
	booktitle={Proceedings of the 42nd International Conference on Machine Learning \normalfont{(ICML)}},
	pages={64806--64821}, 
	year={2025}
}

@inproceedings{mdgmix,
	title={MDGMIX: Boundary-Aware Subgraph Mixing for Multi-Domain Graph Pre-Training},
	author={Zheng, Ziyu and Yang, Yaming and Guan, Ziyu and Zhao, Wei and Huang, Xinyan},
	booktitle={Proceedings of the 43rd International Conference on Machine Learning \normalfont{(ICML)}},
	year={2026}
}

@article{pca,
	title={Principal Component Analysis},
	author={Abdi, Herv{\'e} and Williams, Lynne J},
	journal={Wiley Interdisciplinary Reviews: Computational Statistics},
	volume={2},
	number={4},
	pages={433--459},
	year={2010}
}

@misc{infonce,
	title={Representation Learning with Contrastive Predictive Coding},
	author={van den Oord, Aaron and Li, Yazhe and Vinyals, Oriol},
	eprint={1807.03748},
	archivePrefix={arXiv},
	year={2018}
}

@inproceedings{gcot,
	title={GCoT: Chain-of-Thought Prompt Learning for Graphs},
	author={Yu, Xingtong and Zhou, Chang and Kuai, Zhongwei and Zhang, Xinming and Fang, Yuan},
	booktitle={Proceedings of the 31st ACM Conference on Knowledge Discovery and Data Mining \normalfont{(SIGKDD)}},
	pages={3669--3679},
	year={2025}
}

@inproceedings{you-domain,
	title        = {Graph Domain Adaptation via Theory-Grounded Spectral Regularization},
	author={You, Yuning and Chen, Tianlong and Wang, Zhangyang and Shen, Yang},
	booktitle={Proceedings of the 11th International Conference on Learning Representations \normalfont{(ICLR)}},
	pages={6761--6785},
	year={2023}
}

@inproceedings{structcomp,
	title={StructComp: Substituting Propagation with Structural Compression in Training Graph Contrastive Learning},
	author={Zhang, Shengzhong and Yang, Wenjie and Cao, Xinyuan and Zhang, Hongwei and Huang, Zengfeng},
	booktitle={Proceedings of the 12th International Conference on Learning Representations \normalfont{(ICLR)}},
	pages={36245--36264},
	year={2024}
}

@inproceedings{graphglue,
	title={Multi-Domain Transferable Graph Gluing for Building Graph Foundation Models},
	author={Sun, Li and Huang, Zhenhao and Chen, Silei and Yang, Lanxu and Ye, Junda and Su, Sen and Yu, Philip S},
	booktitle={Proceedings of the 14th International Conference on Learning Representations \normalfont{(ICLR)}},
	year={2026}
}

@inproceedings{graphda,
	title={Rethinking Propagation for Unsupervised Graph Domain Adaptation},
	author={Liu, Meihan and Fang, Zeyu and Zhang, Zhen and Gu, Ming and Zhou, Sheng and Wang, Xin and Bu, Jiajun},
	booktitle = {Proceedings of the 38th AAAI Conference on Artificial Intelligence \normalfont{(AAAI)}},
	pages={13963--13971},
	year={2024}
}

@inproceedings{sa2gfm,
	title={SA$^2$GFM: Enhancing Robust Graph Foundation Models with Structure-Aware Semantic Augmentation},
	author={Shi, Junhua and Sun, Qingyun and Yuan, Haonan and Fu, Xingcheng},
	booktitle = {Proceedings of the 40th AAAI Conference on Artificial Intelligence \normalfont{(AAAI)}},
	pages={15716--15724},
	year={2026}
}

@article{cora-data,
	title={Collective Classification in Network Data},
	author={Sen, Prithviraj and Namata, Galileo and Bilgic, Mustafa and Getoor, Lise and Gallagher, Brian and Eliassi-Rad, Tina},
	journal={AI Magazine},
	volume={29},
	number={3},
	pages={93--106},
	year={2008}
}

@misc{amazon-co-data,
	title={Pitfalls of Graph Neural Network Evaluation},
	author={Shchur, Oleksandr and Mumme, Maximilian and Bojchevski, Aleksandar and G{\"u}nnemann, Stephan},
	eprint={1811.05868},
	archivePrefix={arXiv},
	year={2018}
}

@inproceedings{ogbn-data,
	author = {Hu, Weihua and Fey, Matthias and Zitnik, Marinka and Dong, Yuxiao and Ren, Hongyu and Liu, Bowen and Catasta, Michele and Leskovec, Jure},
	booktitle={Proceedings of the 34th Annual Conference on Neural Information Processing Systems \normalfont{(NeurIPS)}},
	pages = {22118--22133},
	title = {Open Graph Benchmark: Datasets for Machine Learning on Graphs},
	year = {2020}
}

@inproceedings{reddit,
	author = {Hamilton, Will and Ying, Zhitao and Leskovec, Jure},
	booktitle={Proceedings of the 31st Annual Conference on Neural Information Processing Systems \normalfont{(NeurIPS)}},
	pages = {1024--1034},
	title = {Inductive Representation Learning on Large Graphs},
	year = {2017}
}

@inproceedings{ dgi,
	author={Veli{\v{c}}kovi{\'c}, Petar and Fedus, William and Hamilton, William L and Li{\`o}, Pietro and Bengio, Yoshua and Hjelm, R Devon},
	title = {Deep Graph Infomax},
	booktitle={Proceedings of the 7th International Conference on Learning Representations \normalfont{(ICLR)}},
	pages={6633--6649},
	year = {2019}
}

@inproceedings{infograph,
	title={InfoGraph: Unsupervised and Semi-supervised Graph-Level Representation Learning via Mutual Information Maximization},
	author={Sun, Fan-Yun and Hoffman, Jordon and Verma, Vikas and Tang, Jian},
	booktitle={Proceedings of the 8th International Conference on Learning Representations \normalfont{(ICLR)}},
	pages={12313--12328},
	year={2020}
}

@inproceedings{ gcool,
	author={Li, Bolian and Jing, Baoyu and Tong, Hanghang},
	title={Graph Communal Contrastive Learning},
	booktitle = {Proceedings of the ACM Web Conference \normalfont{(WWW)}},
	pages={1203--1213},
	year = {2022}
}

@inproceedings{dkgccl,
	title={Dual-Kernel Graph Community Contrastive Learning},
	author={Chen, Xiang and Yue, Kun and Liu, Wenjie and Zhang, Zhenyu and Duan, Liang},
	booktitle = {Proceedings of the 40th AAAI Conference on Artificial Intelligence \normalfont{(AAAI)}},
	pages={14583--14591},
	year={2026}
}

@inproceedings{ gcn,
	author = {Thomas N. Kipf and Max Welling},
	title = {Semi-supervised Classification with Graph Convolutional Networks},
	booktitle = {Proceedings of the 5th International Conference on Learning Representations \normalfont{(ICLR)}},
	pages = {2713--2726},
	year = {2017}
}

@inproceedings{ gat,
	author={Petar Veli{\v{c}}kovi{\'c} and Guillem Cucurull and Arantxa Casanova and Adriana Romero and Pietro Li{\`o} and Yoshua Bengio},
	title = {Graph Attention Networks},
	booktitle = {Proceedings of the 6th International Conference on Learning Representations \normalfont{(ICLR)}},
	pages={2920--2931},
	year = {2018}
}

@inproceedings{sep-n,
	title={Structural Entropy Guided Graph Hierarchical Pooling},
	author={Wu, Junran and Chen, Xueyuan and Xu, Ke and Li, Shangzhe},
	booktitle={Proceedings of the 39th International Conference on Machine Learning \normalfont{(ICML)}},
	pages={24017--24030},
	year={2022}
}

@inproceedings{gppt,
	title={{GPPT}: Graph Pre-training and Prompt Tuning to Generalize Graph Neural Networks},
	author={Sun, Mingchen and Zhou, Kaixiong and He, Xin and Wang, Ying and Wang, Xin},
	booktitle={Proceedings of the 28th ACM Conference on Knowledge Discovery and Data Mining \normalfont{(SIGKDD)}},
	pages={1717--1727},
	year={2022}
}

@article{graphprompt+,
	title={Generalized Graph Prompt: Toward a Unification of Pre-training and Downstream Tasks on Graphs},
	author={Yu, Xingtong and Liu, Zhenghao and Fang, Yuan and Liu, Zemin and Chen, Sihong and Zhang, Xinming},
	journal={IEEE Transactions on Knowledge and Data Engineering},
	volume={36},
	number={11},
	pages={6237--6250},
	year={2024}
}

@inproceedings{gpf,
	title={Universal Prompt Tuning for Graph Neural Networks},
	author={Fang, Taoran and Zhang, Yunchao and Yang, Yang and Wang, Chunping and Chen, Lei},
	booktitle={Proceedings of the 37th Annual Conference on Neural Information Processing Systems \normalfont{(NeurIPS)}},
	pages={52464--52489},
	year={2023}
}

@inproceedings{pronog,
	title={Non-homophilic Graph Pre-training and Prompt Learning},
	author={Yu, Xingtong and Zhang, Jie and Fang, Yuan and Jiang, Renhe},
	booktitle={Proceedings of the 31st ACM Conference on Knowledge Discovery and Data Mining \normalfont{(SIGKDD)}},
	pages={1844--1854},
	year={2025}
}

@inproceedings{gcope,
	title={All in One and One for All: A Simple yet Effective Method Towards Cross-domain Graph Pretraining},
	author={Zhao, Haihong and Chen, Aochuan and Sun, Xiangguo and Cheng, Hong and Li, Jia},
	booktitle={Proceedings of the 30th ACM Conference on Knowledge Discovery and Data Mining \normalfont{(SIGKDD)}},
	pages={4443--4454},
	year={2024}
}

@misc{mdgpt,
	title={Text-free Multi-domain Graph Pre-training: Toward Graph Foundation Models},
	author={Yu, Xingtong and Zhou, Chang and Fang, Yuan and Zhang, Xinming},
	eprint={2405.13934},
	archivePrefix={arXiv},
	year={2024}
}

@inproceedings{samgpt,
	title={{SAMGPT}: Text-free Graph Foundation Model for Multi-domain Pre-training and Cross-domain Adaptation},
	author={Yu, Xingtong and Gong, Zechuan and Zhou, Chang and Fang, Yuan and Zhang, Hui},
	booktitle = {Proceedings of the ACM Web Conference \normalfont{(WWW)}},
	pages={1142--1153},
	year={2025}
}

@inproceedings{uniprompt,
	title={One Prompt Fits All: Universal Graph Adaptation for Pretrained Models},
	author={Huang, Yongqi and Zhao, Jitao and He, Dongxiao and Wang, Xiaobao and Li, Yawen and Huang, Yuxiao and Jin, Di and Feng, Zhiyong},
	booktitle={Proceedings of the 39th Annual Conference on Neural Information Processing Systems \normalfont{(NeurIPS)}},
	year={2025}
}

@article{foundation-model,
	title={Foundation Models Defining a New Era in Vision: A Survey and Outlook},
	author={Awais, Muhammad and Naseer, Muzammal and Khan, Salman and Anwer, Rao Muhammad and Cholakkal, Hisham and Shah, Mubarak and Yang, Ming-Hsuan and Khan, Fahad Shahbaz},
	journal={IEEE Transactions on Pattern Analysis and Machine Intelligence},
	volume={47},
	number={4},
	pages={2245--2267},
	year={2025}
}

@article{gfm,
	title={Graph Foundation Models: Concepts, Opportunities and Challenges},
	author={Liu, Jiawei and Yang, Cheng and Lu, Zhiyuan and Chen, Junze and Li, Yibo and Zhang, Mengmei and Bai, Ting and Fang, Yuan and Sun, Lichao and Yu, Philip S and Shi, Chuan},
	journal={IEEE Transactions on Pattern Analysis and Machine Intelligence},
	volume={47},
	number={6},
	pages={5023--5044},
	year={2025}
}

@misc{gpl-survey,
	title={Graph Prompt Learning: A Comprehensive Survey and Beyond},
	author={Sun, Xiangguo and Zhang, Jiawen and Wu, Xixi and Cheng, Hong and Xiong, Yun and Li, Jia},
	eprint={2311.16534},
	archivePrefix={arXiv},
	year={2023}
}

@inproceedings{single-step-edge,
	title={Edge Prompt Tuning for Graph Neural Networks},
	author={Fu, Xingbo and He, Yinhan and Li, Jundong},
	booktitle = {Proceedings of the 13th International Conference on Learning Representations \normalfont{(ICLR)}},
	year={2025}
}

@inproceedings{igl,
	title={Learning Invariant Graph Representations for Out-of-Distribution Generalization},
	author={Li, Haoyang and Zhang, Ziwei and Wang, Xin and Zhu, Wenwu},
	booktitle={Proceedings of the 36th Annual Conference on Neural Information Processing Systems \normalfont{(NeurIPS)}},
	pages={11828--11841},
	year={2022}
}

@article{se-igl,
	title={Graph Out-of-Distribution Generalization Based on Structural-Entropy-Guided Information Bottleneck},
	author={Di, Zijun and Zheng, Peng and Lu, Bin and Guan, Kai and Fu, Luoyi and Jin, Ningdi and Chen, Ye and Gan, Xiaoying and Zhou, Lei and Wang, Xinbing and others},
	journal={ACM Transactions on Knowledge Discovery from Data},
	volume={20},
	number={1},
	pages={1--34},
	year={2025}
}

@inproceedings{se-survey,
	title={A Survey of Structural Entropy: Theory, Methods, and Applications},
	author={Su, Dingli and Peng, Hao and Pan, Yicheng and Li, Angsheng},
	booktitle={Proceedings of the 34th International Joint Conference on Artificial Intelligence \normalfont{(IJCAI)}},
	pages={10660--10668},
	year={2025}
}

@article{se-fsnc,
	title={Structural Entropy Guided Meta-Learning for Few-Shot Node Classification},
	author={Chen, Xiang and Yue, Kun and Liu, Daliang and Liu, Wenjie and Duan, Liang and Li, Angsheng},
	journal={IEEE Transactions on Knowledge and Data Engineering},
	volume={38},
	number={5},
	pages={3154--3167},
	year={2026}
}

@inproceedings{se-cluster,
	title={Unsupervised Graph Clustering with Deep Structural Entropy},
	author={Zhang, Jingyun and Peng, Hao and Sun, Li and Wu, Guanlin and Liu, Chunyang and Yu, Zhengtao},
	booktitle={Proceedings of the 31st ACM Conference on Knowledge Discovery and Data Mining \normalfont{(SIGKDD)}},
	pages={3752--3763},
	year={2025}
}

@inproceedings{segsl,
	title={{SE-GSL}: A General and Effective Graph Structure Learning Framework Through Structural Entropy Optimization},
	author={Zou, Dongcheng and Peng, Hao and Huang, Xiang and Yang, Renyu and Li, Jianxin and Wu, Jia and Liu, Chunyang and Yu, Philip S},
	booktitle = {Proceedings of the ACM Web Conference \normalfont{(WWW)}},
	pages={499--510},
	year={2023}
}

@inproceedings{msgcot,
	author = {Zheng, Ziyu and Yang, Yaming and Guan, Ziyu and Zhao, Wei and Huang, Xinyan and Lu, Weigang},
	title = {Beyond Single-Granularity Prompts: A Multi-Scale Chain-of-Thought Prompt Learning for Graph},
	year = {2026},
	booktitle = {Proceedings of the ACM Web Conference \normalfont{(WWW)}},
	pages = {547--558}
}

@inproceedings{graver,
	title={GRAVER: Generative Graph Vocabularies for Robust Graph Foundation Models Fine-tuning},
	author={Yuan, Haonan and Sun, Qingyun and Shi, Junhua and Fu, Xingcheng and Hooi, Bryan and Li, Jianxin and Yu, Philip S},
	booktitle={Proceedings of the 39th Annual Conference on Neural Information Processing Systems \normalfont{(NeurIPS)}},
	pages={16639--16684},
	year={2025}
}

@inproceedings{all-in,
	title={Bridging Input Feature Spaces Towards Graph Foundation Models},
	author={Eliasof, Moshe and Mantri, Krishna Sri Ipsit and Bevilacqua, Beatrice and Ribeiro, Bruno and Sch{\"o}nlieb, Carola-Bibiane},
	booktitle={Proceedings of the 14th International Conference on Learning Representations \normalfont{(ICLR)}},
	year={2026}
}

@inproceedings{se-ood,
	title={Structural Entropy Guided Unsupervised Graph Out-Of-Distribution Detection},
	author={Hou, Yue and Zhu, He and Liu, Ruomei and Su, Yingke and Xia, Jinxiang and Wu, Junran and Xu, Ke},
	booktitle = {Proceedings of the 39th AAAI Conference on Artificial Intelligence \normalfont{(AAAI)}},
	pages={17258--17266},
	year={2025}
}

@inproceedings{se-cd1,
	title={Community Detection in Large-scale Complex Networks via Structural Entropy Game},
	author={Xian, Yantuan and Li, Pu and Peng, Hao and Yu, Zhengtao and Xiang, Yan and Yu, Philip S},
	booktitle = {Proceedings of the ACM Web Conference \normalfont{(WWW)}},
	pages={3930--3941},
	year={2025}
}

@inproceedings{zhu-gfm1,
	title={Towards Effective Federated Graph Foundation Model via Mitigating Knowledge Entanglement},
	author={Zhu, Yinlin and Li, Xunkai and Jia, Jishuo and Hu, Miao and Wu, Di and Qiu, Meikang},
	booktitle={Proceedings of the 39th Annual Conference on Neural Information Processing Systems \normalfont{(NeurIPS)}},
	year={2025}
}

@inproceedings{scimkg,
	title={{SciMKG}: A Multimodal Knowledge Graph for Science Education with Text, Image, Video and Audio},
	author={Lu, Tong and Wang, Zhichun and Zhou, Yaoyu and Guan, Yiming and Bai, Zhiyong and Du, Junsheng},
	booktitle={Proceedings of the 40th AAAI Conference on Artificial Intelligence \normalfont{(AAAI)}},
	pages={15466--15474},
	year={2026}
}

\FloatBarrier
	\twocolumn[
	\vbox to 0.28in{
		\hsize\textwidth
		\linewidth\hsize
		\vskip 0.04in
		\centering
		{\LARGE\bf Technical Appendix \par}
		\vfil
	}
	\appendix
	\setcounter{secnumdepth}{2}
	
	\begin{minipage}{\columnwidth}
		\section{Preliminaries}
		\subsection{Notations}
		\label{app:notations}
	\end{minipage}
	\par\vspace{0.1em}
	\vspace{0.25em}
	
	{\centering
		\footnotesize
		\setlength{\tabcolsep}{2pt}
		\renewcommand{\arraystretch}{0.92}
		\begin{tabular}{@{}p{0.23\textwidth}p{0.75\textwidth}@{}}
			\toprule
			\textbf{Notations} & \textbf{Descriptions} \\
			\midrule
			$G=(\mathcal{V},\mathbf{A},\mathbf{X})$ & Undirected graph with node set $\mathcal{V}$, adjacency matrix $\mathbf{A}$, and node feature matrix $\mathbf{X}$. \\
			$\mathcal{V}$ & Node set of a graph. \\
			$\mathbf{A}\in\mathbb{R}^{|\mathcal{V}|\times|\mathcal{V}|}$ & Adjacency matrix of a graph. \\
			$\mathbf{X}\in\mathbb{R}^{|\mathcal{V}|\times h}$ & Node feature matrix, where $h$ is the original feature dimension. \\
			$\mathcal{G}_S=\{G_i\}_{i=1}^{N}$ & Collection of unlabeled source graphs used for multi-domain pre-training. \\
			$\mathcal{D}_S,\mathcal{D}_T$ & Source domains and target domains. \\
			$G_t,D_t$ & Unseen target graph and its target domain. \\
			$G'_i=g(G_i)$ & Recalibrated graph obtained by applying the prompt function to $G_i$. \\
			$f(\cdot)$ & GNN encoder that maps a graph to node or graph representations. \\
			$g(\cdot)$ & Prompt function used to recalibrate input graphs or representations. \\
			$G^I_i,G^V_i$ & Domain-invariant subgraph and domain-variant subgraph of $G_i$. \\
			$\mathcal{Y}_i,Y_i,y_i$ & Label information of graph $G_i$, random label variable, and observed class label. \\
			$\Phi(\cdot)$ & Structure learner used to extract compact graph structure. \\
			$I(\cdot;\cdot)$ & Mutual information between two variables. \\
			$\mathcal{H}(\cdot)$ & Entropy of a variable or learned structure. \\
			$\mathcal{H}^{\mathcal{T}}(G),\mathcal{H}^{\mathcal{T}}(G;\alpha)$ & Structural entropy of $G$ under $\mathcal{T}$ and the contribution assigned to tree node $\alpha$. \\
			$\mathcal{T},\mathcal{T}_i,\mathcal{T}^*_i$ & Generic encoding tree, encoding tree of $G_i$, and its entropy-minimized optimal encoding tree. \\
			$\lambda_{\mathcal{T}},\alpha,\alpha^{-}$ & Root node, an arbitrary non-root node, and its parent in $\mathcal{T}$. \\
			$\mathcal{T}_{\langle\alpha\rangle}$ & Vertex subset represented by tree node $\alpha$. \\
			$g_\alpha,\operatorname{vol}(\alpha)$ & Boundary-edge weight and volume of the vertex subset represented by $\alpha$. \\
			$P_l,p_j^l$ & Partition at the $l$-th level of an encoding tree and the $j$-th part in that partition. \\
			$L,l$ & Height of the encoding tree and the level index. \\
			$n_i^l,m_j^l$ & Number of nodes at level $l$ of $\mathcal{T}_i$ and number of child nodes of $\alpha_j$. \\
			$FA(\cdot)$ & Feature aligner that projects heterogeneous raw features into a unified dimension. \\
			$d$ & Unified feature dimension after feature alignment. \\
			$\mathbf{H}_i^l$ & Node or community features of $G_i$ at level $l$ of the encoding tree. \\
			$\mathbf{S}_i^l$ & Partition assignment matrix between levels $l-1$ and $l$ in the encoding tree. \\
			$\mathbf{t}_{D_i}$ & Domain prompt for source domain $D_i$. \\
			$\mathbf{t}^{l}$ & Hierarchical prompt shared by all graphs at level $l$. \\
			$\sigma(\cdot),\odot$ & Non-linear activation function and Hadamard product. \\
			$\mathbf{W}^{l}$ & Level-specific encoder weight matrix. \\
			$\tilde{\mathbf{H}}_i^l$ & Prompt-aware representation of source graph $G_i$ at level $l$. \\
			$\mathcal{L}_{\mathrm{pre}}$ & InfoNCE-inspired pre-training loss for cross-scale semantic alignment. \\
			$sim(\cdot,\cdot),\tau$ & Similarity function and temperature parameter. \\
			$l^+,l^-$ & Positive and negative communities for a vertex at level $l$. \\
			$w_i$ & Trainable coefficient for assembling the source-domain prompts during adaptation. \\
			$\hat{\mathbf{H}}_t^l$ & Prompt-adapted target representation at level $l$. \\
			$\mathbf{A}_t^l$ & Compressed adjacency matrix of target graph $G_t$ at level $l$. \\
			$\mathcal{S}(\cdot)$ & Polynomial graph filter, defined as $\mathcal{S}(\mathbf{A})=K^{-1}(\mathbf{A}+\cdots+\mathbf{A}^{K})$. \\
			$K$ & Polynomial order of the graph filter. \\
			$\lambda,\mathbf{P}^{l}$ & Prompt coefficient and level-specific node prompt. \\
			$\mathrm{CondNet}(\cdot)$ & Conditional network that generates node-specific prompts from coarser structural context. \\
			$\Omega=\{(x_i,y_i)\}_{i=1}^{m}$ & Labeled training set in the few-shot downstream phase. \\
			$\bar{\mathbf{H}}_{y_i}$ & Class prototype of class $y_i$, computed from labeled samples. \\
			$\mathcal{L}_{\mathrm{dst}}$ & Down-prompting loss for downstream classification. \\
			$\mathbb{P}_i,\mathbb{P}_t$ & Graph-instance distributions of source graph $G_i$ and target graph $G_t$. \\
			$\boldsymbol{\pi}\in\Delta_N$ & Mixture weights over source domains in the probability simplex. \\
			$q=c\circ f$ & Prediction function composed of classifier $c(\cdot)$ and encoder $f(\cdot)$. \\
			$\mathcal{Q}$ & Hypothesis class of bounded real-valued prediction functions. \\
			$\epsilon_t(q_t),\widehat{\epsilon}_i(q_i)$ & Target-domain risk and empirical source-domain risk. \\
			$d_W(\cdot,\cdot)$ & 1-Wasserstein distance between graph-instance distributions. \\
			$K_f,K_c,K_l$ & Lipschitz constants of the encoder, classifier, and level-$l$ prompt-aware transformation, respectively. \\
			$K_{\mathcal{M},i}^l,\rho_i^l$ & Lipschitz constant and maximum response magnitude of the level-$l$ graph filter. \\
			$T_{1,i}^l,T_{2,i}^l$ & Sensitivity term and cross-level representation amplification term in the generalization bound. \\
			$\Delta_{\boldsymbol{\pi}},\delta$ & Residual approximation term and confidence parameter in the target-risk bound. \\
			\bottomrule
		\end{tabular}
		\captionof{table}{Summary of main notations used in this paper.}
		\label{tab:notations}
		\par}
	]
	
	\subsection{Structural Information Theory}
	\label{app:structural_information}
	
	Structural entropy measures the uncertainty of $G$ by using an encoding tree as a hierarchical partition~\cite{ais}, and the encoding tree with the minimum structural entropy can represent the essential structure of $G$~\cite{sega}.
	
	\textbf{Encoding Tree.} The encoding tree $\mathcal{T}$ is a hierarchical abstraction of $G$ with the following properties: ({\romannumeral 1}) The root node $\lambda_{\mathcal{T}}$ contains all vertices in $G$, \textit{i.e.}, $\mathcal{T}_{\langle\lambda_{\mathcal{T}}\rangle}=\mathcal{V}$. ({\romannumeral 2}) For each leaf node $\alpha$ in $\mathcal{T}$, $\mathcal{T}_{\langle\alpha\rangle}$ contains a single vertex $v\in\mathcal{V}$. ({\romannumeral 3}) For each non-leaf node $\alpha$ in $\mathcal{T}$, its disjoint immediate successors satisfy $\mathcal{T}_{\langle\alpha\rangle}=\bigcup_{i=1}^{j}\mathcal{T}_{\langle\alpha^{i}\rangle}$, where $\alpha^{i}$ is the $i$-th child of $\alpha$. Consequently, each tree node $\alpha$ represents a vertex partition $\mathcal{T}_{\langle\alpha\rangle}\subseteq\mathcal{V}$, and a greater height corresponds to a coarser partition granularity.
	
	\textbf{High-Dimensional Structural Entropy.} Given an encoding tree $\mathcal{T}$ with height no greater than $L$, the $L$-dimensional structural entropy of $G$ is defined as
	\begin{equation}
		\mathcal{H}^{\mathcal{T}}(G)
		=
		\sum_{\alpha\in\mathcal{T},\,\alpha\neq\lambda_{\mathcal{T}}}
		\mathcal{H}^{\mathcal{T}}(G;\alpha),
		\label{eq:structural_entropy_total}
	\end{equation}
	where $\mathcal{H}^{\mathcal{T}}(G;\alpha)$ is the structural entropy assigned to $\alpha$:
	\begin{equation}
		\mathcal{H}^{\mathcal{T}}(G;\alpha)
		=
		-\frac{g_\alpha}{\operatorname{vol}(\lambda_{\mathcal{T}})}
		\log_{2}
		\frac{\operatorname{vol}(\alpha)}
		{\operatorname{vol}(\alpha^{-})}.
		\label{eq:structural_entropy_node}
	\end{equation}
	Here, $g_\alpha$ is the total weight of edges connecting vertices in $\mathcal{T}_{\langle\alpha\rangle}$ to vertices outside it, and $\alpha^{-}$ is the parent of $\alpha$. The volumes $\operatorname{vol}(\lambda_{\mathcal{T}})$, $\operatorname{vol}(\alpha)$, and $\operatorname{vol}(\alpha^{-})$ are the sums of vertex degrees in the subsets represented by $\lambda_{\mathcal{T}}$, $\alpha$, and $\alpha^{-}$, respectively.
	
	\setcounter{restatedlemma}{0}
	\setcounter{proposition}{0}
	\section{Detailed Proofs}
	\subsection{Proof of Lemma~\ref{pro:min-g}}
	Before proving Lemma~\ref{pro:min-g}, we first establish a basic conditional-entropy property of the extracted subgraph $\Phi(G_i)$ with respect to its input graph $G_i$.~\cite{sega}
	
	\begin{lemma}
		\label{lem:deterministic-subgraph}
		Let $\Phi$ be a fixed subgraph extractor such that each input graph
		$G_i$ uniquely determines the extracted subgraph
		$\Phi(G_i)\subseteq G_i$, and suppose that the
		information contained in $\Phi(G_i)$ is a subset of the information
		contained in $G_i$. Then,
		\begin{equation}
			\mathcal{H}(\Phi(G_i)\mid G_i)=0.
		\end{equation}
	\end{lemma}
	
	\begin{proof}
		According to Shannon entropy, let $\mathcal{V}_i$ denote the node set
		drawn from the empirical probability distribution of $G_i$. Its
		entropy is
		$\mathcal{H}(\mathcal{V}_i)
		=-\sum_{v\in\mathcal{V}_i}\mathbb{P}(v)\log\mathbb{P}(v)$,
		where $\mathbb{P}(v)$ is the empirical probability of node $v$ in
		$G_i$. Let $\mathcal{V}_i^{\Phi}\subseteq\mathcal{V}_i$ be the node
		set of $\Phi(G_i)$. Then, the conditional
		entropy $\mathcal{H}(\Phi(G_i)\mid G_i)$ can be expressed as
		\begin{equation}
			\begin{aligned}
				\mathcal{H}(\Phi(G_i)\mid& G_i)
				=\mathcal{H}(\mathcal{V}_i^{\Phi}\mid\mathcal{V}_i)\\
				&=\sum_{v\in\mathcal{V}_i}\mathbb{P}(v)
				  \mathcal{H}(\mathcal{V}_i^{\Phi}\mid\mathcal{V}_i=v)\\
				&=-\sum_{v\in\mathcal{V}_i}\mathbb{P}(v)
				  \sum_{v^{\Phi}\in\mathcal{V}_i^{\Phi}}
				  \mathbb{P}(v^{\Phi}\mid v)
				  \log\mathbb{P}(v^{\Phi}\mid v)\\
				&=-\sum_{v\in\mathcal{V}_i}
				  \sum_{v^{\Phi}\in\mathcal{V}_i^{\Phi}}
				  \mathbb{P}(v^{\Phi},v)
				  \log\mathbb{P}(v^{\Phi}\mid v)\\
				&=-\sum_{v^{\Phi},v}
				  \mathbb{P}(v^{\Phi},v)
				  \log\mathbb{P}(v^{\Phi}\mid v).
			\end{aligned}
		\end{equation}
		Since the information contained in $\Phi(G_i)$ is a subset of the
		information contained in $G_i$, no additional uncertainty remains in
		$\Phi(G_i)$ once $G_i$ is given. Therefore, when
		$v\in\mathcal{V}_i$ but
		$v\notin\mathcal{V}_i^{\Phi}$, we have
		$\mathbb{P}(v^{\Phi},v)=0$. Therefore, the preceding expression can
		be transformed into
		\begin{equation}
			\begin{aligned}
				\mathcal{H}&(\mathcal{V}_i^{\Phi}\mid\mathcal{V}_i)
				=-\sum_{v^{\Phi},v}
				  \mathbb{P}(v^{\Phi},v)
				  \log\mathbb{P}(v^{\Phi}\mid v)\\
				&=-\sum_{u^{\Phi}\in\mathcal{V}_i^{\Phi}}
				  \sum_{v^{\Phi}\in\mathcal{V}_i^{\Phi}}
				  \mathbb{P}(v^{\Phi},u^{\Phi})
				  \log\mathbb{P}(v^{\Phi}\mid u^{\Phi})\\
				&\quad-\sum_{\substack{v^{\Phi}\in\mathcal{V}_i^{\Phi}\\
				                        v\notin\mathcal{V}_i^{\Phi}}}
				  \mathbb{P}(v^{\Phi},v)
				  \log\mathbb{P}(v^{\Phi}\mid v)\\
				&=-\sum_{u^{\Phi}\in\mathcal{V}_i^{\Phi}}
				  \mathbb{P}(u^{\Phi})
				  \sum_{v^{\Phi}\in\mathcal{V}_i^{\Phi}}
				  \mathbb{P}(v^{\Phi}\mid u^{\Phi})
				  \log\mathbb{P}(v^{\Phi}\mid u^{\Phi})\\
				&=\sum_{u^{\Phi}\in\mathcal{V}_i^{\Phi}}
				  \mathbb{P}(u^{\Phi})
				  \mathcal{H}(\mathcal{V}_i^{\Phi}
				  \mid\mathcal{V}_i^{\Phi}=u^{\Phi})\\
				&=\mathcal{H}(\mathcal{V}_i^{\Phi}\mid
				  \mathcal{V}_i^{\Phi})\\
				&=0.
			\end{aligned}
		\end{equation}
		Thus, $\mathcal{H}(\Phi(G_i)\mid G_i)=0$.
	\end{proof}
	
	Building upon Lemma~\ref{lem:deterministic-subgraph}, we now present the detailed proof of Lemma~\ref{pro:min-g}.
	\begin{restatedlemma}
		Given the invariant subgraph $G^I_i$ and variant subgraph $G^V_i$ of $G_i$, and the subgraph learner $\Phi(\cdot)$, we have:
		\begin{equation}
			I(\Phi(G_i);G^V_i) -I(\Phi(G_i);G^I_i) \leq \mathcal{H}(\Phi(G_i)),
		\end{equation}
		where $\mathcal{H}(\Phi(G_i))$ denotes the entropy of $\Phi(G_i)$.
	\end{restatedlemma}

	\begin{proof}
		Based on the non-negativity of mutual information, we have $I(\Phi(G_i);G^I_i) \geq 0$. Then, we can obtain:
		\begin{equation}
			\begin{split}
				I(\Phi(G_i);G^V_i) - & I(\Phi(G_i);G^I_i) \leq  I(\Phi(G_i);G^V_i) \\
				&\leq I(\Phi(G_i);G_i)\\ 
				& = \mathcal{H}(\Phi(G_i)) - \mathcal{H}(\Phi(G_i)|G_i)
			\end{split}
		\end{equation}
		Since $\Phi(G_i)$ satisfies the information-containment condition in
		Lemma~\ref{lem:deterministic-subgraph}, the lemma gives
		$\mathcal{H}(\Phi(G_i)\mid G_i)=0$. Thus, we have:
		\begin{equation}
			I(\Phi(G_i);G^V_i) -I(\Phi(G_i);G^I_i) \leq \mathcal{H}(\Phi(G_i))
		\end{equation}
		To this end, we can deduce Lemma~\ref{pro:min-g}.
	\end{proof}
	\noindent\textbf{Remark (Minimality under Sufficiency).}
	Lemma~\ref{pro:min-g} establishes an entropy-based upper bound for the
	intractable mutual-information objective. Under the Assumption 1,
	the ideal $\Phi(G_i)$ is considered within the family of subgraphs that
	preserve the task-relevant invariant information carried by $G_i^I$, such that
	$I(\Phi(G_i);Y_i)=I(G_i^I;Y_i)$. Within this sufficient candidate family,
	minimizing $\mathcal{H}(\Phi(G_i))$ provides a tractable upper-bound surrogate
	and favors the candidate with minimum uncertainty. Following prior work~\cite{sega}, we interpret the uncertainty of an informative graph substructure from a topological perspective and instantiate it using high-dimensional structural entropy.

	\subsection{Proof of Lemma~\ref{pro:mi_invar}}
	\begin{restatedlemma}
		Minimizing $\mathcal{L}_\mathrm{pre}$ is equivalent to maximizing the mutual information between $f(\mathcal{T}^*_i)$ and $G^I_i$:
		\begin{equation}
			I(f(\mathcal{T}^*_i);G^I_i) \geq I(f(\mathcal{T}^*_i);f(G^0_i)) -  I(\mathcal{T}^*_i;G^V_i|G^I_i).
		\end{equation}
	\end{restatedlemma}

	\begin{proof}
		Based on the chain rule for mutual information, we have:
		\begin{equation}
			I(f(\mathcal{T}^*_i);G_i,G^I_i) = I(f(\mathcal{T}^*_i);G_i) + I(f(\mathcal{T}^*_i);G^I_i|G_i)  
		\end{equation}
		and
		\begin{equation}
			I(f(\mathcal{T}^*_i);G_i,G^I_i) = I(f(\mathcal{T}^*_i);G^I_i) + I(f(\mathcal{T}^*_i);G_i|G^I_i) 
		\end{equation}
		Since $G^I_i$ is the subgraph of $G_i$, we have $I(f(\mathcal{T}^*_i);G^I_i|G_i) = 0$. Then, combining the two equations above, we can obtain:
		\begin{equation} \label{eq:i(t;g)}
			\begin{split}
				I(f(\mathcal{T}^*_i);G^I_i) &= I(f(\mathcal{T}^*_i);G_i) - I(f(\mathcal{T}^*_i);G_i|G^I_i)\\
				&= I(f(\mathcal{T}^*_i);G_i) - I(f(\mathcal{T}^*_i);G^V_i|G^I_i) \\
				&\geq I(f(\mathcal{T}^*_i);G^0_i) - I(f(\mathcal{T}^*_i);G^V_i|G^I_i)
			\end{split}
		\end{equation}
		Then, according to the Data Processing Inequality, we have 
		\begin{equation}
			I(f(\mathcal{T}^*_i);G^0_i)\geq I(f(\mathcal{T}^*_i);f(G^0_i))
		\end{equation}
		and 
		\begin{equation}
			I(f(\mathcal{T}^*_i);G^V_i|G^I_i) \leq  I(\mathcal{T}^*_i;G^V_i|G^I_i)
		\end{equation}
		By substituting the above two equations into Eq.~\ref{eq:i(t;g)}, we have:
		\begin{equation}
			\begin{split}
				I(f(\mathcal{T}^*_i);G^I_i) &\geq I(f(\mathcal{T}^*_i);G^0_i) - I(f(\mathcal{T}^*_i);G^V_i|G^I_i)\\
				& \geq I(f(\mathcal{T}^*_i);f(G^0_i)) - I(\mathcal{T}^*_i;G^V_i|G^I_i)\\
			\end{split}
		\end{equation}
		Since $\mathcal{T}^*_i$ is constructed before pre-training and kept
		fixed, $I(\mathcal{T}^*_i;G^V_i \mid G^I_i)$ is a fixed
		data-dependent leakage term with respect to optimizing
		$\mathcal{L}_{\mathrm{pre}}$. Thus, maximizing
		$I(f(\mathcal{T}^*_i);f(G^0_i))$ increases the lower bound of
		$I(f(\mathcal{T}^*_i);G^I_i)$ up to this fixed term.
		Then, we can complete the proof of Lemma~\ref{pro:mi_invar}.
	\end{proof}

	\noindent\textbf{Remark.}
	Since $\mathcal{T}_i^*$ is constructed before pre-training and remains fixed, $I(\mathcal{T}_i^*;G_i^V\mid G_i^I)$ is a fixed data-dependent quantity with respect to the trainable parameters. Therefore, maximizing the parameter-dependent mutual-information term $I(f(\mathcal{T}_i^*);f(G_i^0))$ maximizes the right-hand side of the derived lower bound. Accordingly, the term ``equivalent'' in Lemma~\ref{pro:mi_invar} should be understood in the surrogate optimization sense: minimizing $\mathcal{L}_{\mathrm{pre}}$ promotes the mutual-information term that determines a lower bound on $I(f(\mathcal{T}_i^*);G_i^I)$.

	\subsection{Proof of Proposition~\ref{pro:error}}

	Before proving Proposition~\ref{pro:error}, we clarify the risk
	notation and the Wasserstein risk-comparison result used below. Let
	$\ell:\mathbb R\times\mathcal Y\rightarrow[0,1]$ be a bounded
	prediction loss. For a domain $r\in\{i,t\}$, $\epsilon_r(q)$ denotes
	the expected value of $\ell(q(G),Y)$ over labeled graph instances
	drawn from that domain. Consequently,
	$|\epsilon_t(q)-\epsilon_i(q)|$ measures how much the expected loss of
	the same hypothesis $q$ changes when the evaluation distribution
	shifts from source domain $i$ to the target domain. Under the
	covariate-shift assumption
	$\mathbb P_i(Y\mid G)=\mathbb P_t(Y\mid G)$, let
	$R_q(G)=\mathbb E[\ell(q(G),Y)\mid G]$ denote the conditional risk
	induced by $q=c\circ f$. Following the standard Wasserstein-based risk
	comparison in domain adaptation~\cite{you-domain}, we assume that
	$R_q$ is $2K_fK_c$-Lipschitz with respect to the graph matching
	distance $\eta$. Therefore, this cross-domain risk discrepancy is
	bounded by
	\begin{equation}\label{eq:wasserstein_risk_comparison}
		|\epsilon_t(q)-\epsilon_i(q)|
		\leq 2K_fK_c d_W(\mathbb P_i,\mathbb P_t).
	\end{equation}
	
	Building upon this Wasserstein risk comparison result, we next derive an upper bound on the single-source target risk that explicitly accounts for the discrepancy between the source and target hypotheses.
	\begin{lemma}\label{lem:single_source_bound}
		Let $q_i$ and $q_t$ be the source-domain and target-domain
		hypotheses, respectively. Suppose that
		Eq.~\ref{eq:wasserstein_risk_comparison} holds for both hypotheses.
		Then,
		\begin{equation}
			\begin{aligned}
				\epsilon_t(q_t)
				&\leq{}
				\epsilon_i(q_i)
				+2K_fK_c d_W(\mathbb P_i,\mathbb P_t)\\
				&+
				\min\left\{
				|\epsilon_i(q_i)-\epsilon_i(q_t)|,
				|\epsilon_t(q_i)-\epsilon_t(q_t)|
				\right\}.
			\end{aligned}
		\end{equation}
	\end{lemma}
	
	\begin{proof}
		We first compare the target risk of $q_t$ with the source risk of
		$q_i$. Adding and subtracting $\epsilon_i(q_t)$ gives
		\begin{equation}\label{eq:single_source_first}
			\begin{aligned}
				\epsilon_t(q_t)
				&= \epsilon_i(q_i)
				+\bigl(\epsilon_t(q_t)-\epsilon_i(q_i)\bigr)\\
				&\leq \epsilon_i(q_i)
				+|\epsilon_t(q_t)-\epsilon_i(q_i)|\\
				&\leq \epsilon_i(q_i)
				+|\epsilon_t(q_t)-\epsilon_i(q_t)|
				+|\epsilon_i(q_t)-\epsilon_i(q_i)|\\
				&\leq \epsilon_i(q_i)
				+2K_fK_c d_W(\mathbb P_i,\mathbb P_t)
				+|\epsilon_i(q_i)-\epsilon_i(q_t)|.
			\end{aligned}
		\end{equation}
		
		Alternatively, adding and subtracting $\epsilon_t(q_i)$ yields
		\begin{equation} \label{eq:single_source_second}
			\begin{aligned}
				\epsilon_t(q_t)
				&= \epsilon_i(q_i)
				+\bigl(\epsilon_t(q_i)-\epsilon_i(q_i)\bigr)
				+\bigl(\epsilon_t(q_t)-\epsilon_t(q_i)\bigr)\\
				&\leq \epsilon_i(q_i)
				+|\epsilon_t(q_i)-\epsilon_i(q_i)|
				+|\epsilon_t(q_t)-\epsilon_t(q_i)|\\
				&\leq \epsilon_i(q_i)
				+2K_fK_c d_W(\mathbb P_i,\mathbb P_t)
				+|\epsilon_t(q_i)-\epsilon_t(q_t)|.
			\end{aligned}
		\end{equation}
		
		Combining Eqs.~\ref{eq:single_source_first} and \ref{eq:single_source_second}, and taking the tighter upper bound, we have:
		\begin{equation}
			\begin{aligned}
				\epsilon_t(q_t)
				\leq{}&
				\epsilon_i(q_i)
				+2K_fK_c d_W(\mathbb P_i,\mathbb P_t)\\
				&+
				\min\left\{
				|\epsilon_i(q_i)-\epsilon_i(q_t)|,
				|\epsilon_t(q_i)-\epsilon_t(q_t)|
				\right\}.
			\end{aligned}
		\end{equation}
		This completes the proof.
	\end{proof}
	
	The preceding lemma depends on the source population risk
	$\epsilon_i(q_i)$, which is unavailable from finite observations. The
	following lemma converts it into an empirical single-source bound~\cite{you-domain}.
	Here, $d$ is understood as the pseudo-dimension of the induced
	real-valued loss class
	$\{(G,Y)\mapsto\ell(q(G),Y):q\in\mathcal Q\}$.
	
	\begin{lemma}\label{lem:single_source_empirical}
		Let $\mathcal Q$ be a class of bounded real-valued functions with
		$\operatorname{Pdim}(\mathcal Q)=d$, and let
		$q_i,q_t\in\mathcal Q$. For any source domain $i$ and any
		$\eta\in(0,1)$, with probability at least $1-\eta$ over its $n_i$
		samples,
		\begin{equation}
			\begin{aligned}
				\epsilon_t(q_t)
				\leq{}&
				\widehat{\epsilon}_i(q_i)
				+2K_fK_c d_W(\mathbb P_i,\mathbb P_t)\\
				&+
				\sqrt{
					\frac{4d}{n_i}\log\left(\frac{en_i}{d}\right)
					+\frac{1}{n_i}\log\left(\frac{1}{\eta}\right)}
				+\Delta_i,
			\end{aligned}
		\end{equation}
		where
		\begin{equation}
			\Delta_i
			=
			\min\left\{
			|\epsilon_i(q_i)-\epsilon_i(q_t)|,
			|\epsilon_t(q_i)-\epsilon_t(q_t)|
			\right\}.
		\end{equation}
	\end{lemma}
	
	\begin{proof}
		By the standard pseudo-dimension uniform convergence bound, with
		probability at least $1-\eta$,
		\begin{equation}\label{eq:single_source_uniform}
			\epsilon_i(q)
			\leq
			\widehat{\epsilon}_i(q)
			+
			\sqrt{
				\frac{4d}{n_i}\log\left(\frac{en_i}{d}\right)
				+\frac{1}{n_i}\log\left(\frac{1}{\eta}\right)},
			\quad \forall q\in\mathcal Q.
		\end{equation}
		Since this inequality holds for every $q\in\mathcal Q$, we may
		set $q=q_i$ and obtain
		\begin{equation}\label{eq:single_source_empirical_risk}
			\epsilon_i(q_i)
			\leq
			\widehat{\epsilon}_i(q_i)
			+
			\sqrt{
				\frac{4d}{n_i}\log\left(\frac{en_i}{d}\right)
				+\frac{1}{n_i}\log\left(\frac{1}{\eta}\right)}.
		\end{equation}
		Substituting Eq.~\ref{eq:single_source_empirical_risk} for the source
		population risk in Lemma~\ref{lem:single_source_bound} gives the
		claimed empirical single-source bound.
	\end{proof}
	
	To generalize the preceding results to multiple source domains, we adopt the standard mixture assumption~\cite{mdgfm}. Specifically, all domains satisfy $\mathbb P_i(Y\mid G)=\mathbb P_t(Y\mid G)$, and the target distribution is approximated as $\mathbb P_t\approx\sum_{i=1}^{N}\pi_i\mathbb P_i$, where $\boldsymbol{\pi}\in\Delta_N :=\{\boldsymbol{\pi}\in\mathbb R_+^N: \sum_{i=1}^{N}\pi_i=1\}$. Here, $\pi_i$ characterizes the contribution of source domain $i$ to the target distribution, naturally serving as the weight for combining the individual single-source bounds.
	
	\begin{proposition}
		Let $\mathcal{Q}=\{q:\mathcal{G}\rightarrow\mathbb{R}\mid q=c\circ f\}$ be a hypothesis class of bounded real-valued functions with $\operatorname{Pdim}(\mathcal{Q})=d$. With probability at least $1-\delta$ over the samples from $\mathcal{G}_S$, the target-domain risk $\epsilon_t(q_t)$ satisfies:
		\begin{equation*}
			\begin{aligned}
				\epsilon_t(q_t)
				\leq {}&
				\sum\nolimits_{i=1}^{N}\pi_i
				\left[
				\widehat{\epsilon}_i(q_i)
				+2K_fK_c d_W(\mathbb{P}_i,\mathbb{P}_t)
				\right]
				\\
				&+\sum_{i=1}^{N}\pi_i
				\sqrt{
					\frac{4d}{n_i}\log\left(\frac{en_i}{d}\right)
					+\frac{1}{n_i}\log\left(\frac{N}{\delta}\right)}
				+\Delta_{\boldsymbol{\pi}},
			\end{aligned}
		\end{equation*}
		where $\widehat{\epsilon}_i(q_i)$ denotes the empirical risk on $G_i$, $n_i$ is its number of graph instances, and $d_W(\cdot,\cdot)$ is the 1-Wasserstein distance between graph-instance distributions. The residual term is
		\begin{equation*}
			\Delta_{\boldsymbol{\pi}}
			=\sum\nolimits_{i=1}^{N}\pi_i
			\min\left\{
			\left|\epsilon_i(q_i)-\epsilon_i(q_t)\right|,
			\left|\epsilon_t(q_i)-\epsilon_t(q_t)\right|
			\right\}.
		\end{equation*}
	\end{proposition}
	
	\begin{proof}
		Apply Lemma~\ref{lem:single_source_empirical} to each source domain
		with $\eta=\delta/N$. Each single-source bound then holds with
		probability at least $1-\delta/N$, or equivalently, fails with
		probability at most $\delta/N$. By the union bound, the probability
		that at least one of the $N$ bounds fails is at most
		$\sum_{i=1}^{N}\delta/N=\delta$. Hence, with probability at least
		$1-\delta$, all single-source bounds hold simultaneously. Because
		$\pi_i\geq0$, multiplying the
		$i$-th bound by $\pi_i$ preserves the inequality. Summing these
		inequalities and using $\sum_{i=1}^{N}\pi_i=1$, we obtain
		\begin{equation}
			\begin{aligned}
				\epsilon_t(q_t)
				\leq{}&
				\sum\nolimits_{i=1}^{N}\pi_i
				\left[
				\widehat{\epsilon}_i(q_i)
				+2K_fK_c d_W(\mathbb P_i,\mathbb P_t)
				\right]\\
				&+\sum\nolimits_{i=1}^{N}\pi_i
				\sqrt{
					\frac{4d}{n_i}\log\left(\frac{en_i}{d}\right)
					+\frac{1}{n_i}\log\left(\frac{N}{\delta}\right)}
				\\
				&+\sum\nolimits_{i=1}^{N}\pi_i\Delta_i.
			\end{aligned}
		\end{equation}
		Finally,
		$\sum_{i=1}^{N}\pi_i\Delta_i=\Delta_{\boldsymbol{\pi}}$, which
		completes the proof.
	\end{proof}
	
	\subsection{Proof of Proposition~\ref{pro:kf}}

	\begin{proposition}
		Consider the $L$-level prompt-aware graph encoder $f(\cdot)$ operating on the hierarchical compressed graphs, where level $L-1$ is the coarsest level and level $0$ is the finest level. For each source domain $i$, suppose that, at level $l$, the prompt-aware transformation is $K_l$-Lipschitz, and the corresponding graph filter has Lipschitz constant $K_{\mathcal M,i}^l$ and maximum response magnitude $\rho_i^l$. Then, the Lipschitz constant of $f(\cdot)$ is upper-bounded by
		\begin{equation}
			K_f
			\leq
			\max_i
			\Biggl\{
			T_{1,i}^{0}
			+
			\sum_{j=1}^{L-1}
			\left(
			\prod_{r=0}^{j-1}T_{2,i}^{r}
			\right)
			T_{1,i}^{j},
			\;
			\prod_{j=0}^{L-1}T_{2,i}^{j}
			\Biggr\},
		\end{equation}
		where $T_{1,i}^l=K_lK_{\mathcal M,i}^l$ measures the sensitivity of the level-$l$ encoder to structural variations, while $T_{2,i}^l=K_l\rho_i^l$ bounds how much a representation difference can be amplified after passing through level $l$.
	\end{proposition}
	
	\begin{proof}
		
		Let the $K_l$-Lipschitz prompt-aware transformation denote the
		complete level-$l$ prompt mapping that produces
		$\tilde{\mathbf H}_r^l$, including prompt modulation, context
		injection through $\operatorname{CondNet}$, and assignment-based
		propagation. We assume that these prompt-related operations are
		Lipschitz continuous and uniformly bounded after node alignment,
		with their associated constants absorbed into $K_l$. The graph
		filter is separately controlled by $K_{\mathcal M,i}^l$ and
		$\rho_i^l$.
		
		\noindent\textbf{Step 1: Bounding the layer-wise feature difference.}
		Suppose that the initial features $\mathbf X_i$, the prompt-aware
		representations $\tilde{\mathbf H}_r^l$ for $r\in\{i,t\}$, and the
		encoder weights $\mathbf W^l$ satisfy $\|\mathbf X_i\|_F\leq1$,
		$\|\tilde{\mathbf H}_r^l\|_F\leq1$, and
		$\|\mathbf W^l\|_{\mathrm{op}}\leq1$, respectively. Let
		$\mathbf M_i^l$ denote the level-specific node-alignment matrix mapping
		$G_t$ to the node order of $G_i$, so that
		$\overline{\mathbf A}_t^l
		=\mathbf M_i^l\mathbf A_t^l(\mathbf M_i^l)^{\mathrm T}$ is the aligned
		target adjacency. We define
		$\Delta\mathbf A_i
		=\max_{0\leq r\leq L-1}
		\|\overline{\mathbf A}_t^r-\mathbf A_i^r\|_F$ as the maximum
		level-wise structural perturbation. With $\mathcal M^l(\cdot)$ denoting the
		message-passing operator at layer $l$, the $K_l$-Lipschitz continuity
		of the prompt-aware transformation gives the following bound on the
		layer-$l$ feature difference between $G_i$ and $G_t$:
		
		\begin{equation}
			\begin{aligned}
				\Gamma_i^l
				:=&
				\|f^l(G_t)-f^l(G_i)\|_F\\
				&\leq
				K_l\bigl\|
				\mathcal M^l(\overline{\mathbf A}_t^l)
				\tilde{\mathbf H}_t^{l+1}\mathbf W^l
				-
				\mathcal M^l(\mathbf A_i^l)
				\tilde{\mathbf H}_i^{l+1}\mathbf W^l
				\bigr\|_F\\
				&=
				K_l\bigl\|
				\mathcal M^l(\overline{\mathbf A}_t^l)
				\tilde{\mathbf H}_t^{l+1}\mathbf W^l
				-
				\mathcal M^l(\overline{\mathbf A}_t^l)
				\tilde{\mathbf H}_i^{l+1}\mathbf W^l\\
				&\qquad+
				\mathcal M^l(\overline{\mathbf A}_t^l)
				\tilde{\mathbf H}_i^{l+1}\mathbf W^l
				-
				\mathcal M^l(\mathbf A_i^l)
				\tilde{\mathbf H}_i^{l+1}\mathbf W^l
				\bigr\|_F\\
				&\leq
				K_l\bigl\|
				\mathcal M^l(\overline{\mathbf A}_t^l)
				(\tilde{\mathbf H}_t^{l+1}
				-\tilde{\mathbf H}_i^{l+1})\mathbf W^l
				\bigr\|_F\\
				&\quad+
				K_l\bigl\|
				\bigl[
				\mathcal M^l(\overline{\mathbf A}_t^l)
				-\mathcal M^l(\mathbf A_i^l)
				\bigr]
				\tilde{\mathbf H}_i^{l+1}\mathbf W^l
				\bigr\|_F\\
				&\leq
				K_l
				\bigl\|
				\mathcal M^l(\overline{\mathbf A}_t^l)
				\bigr\|_{\mathrm{op}}
				\bigl\|
				\tilde{\mathbf H}_t^{l+1}
				-\tilde{\mathbf H}_i^{l+1}
				\bigr\|_F
				\|\mathbf W^l\|_{\mathrm{op}}\\
				&\quad+
				K_l
				\bigl\|
				\mathcal M^l(\overline{\mathbf A}_t^l)
				-\mathcal M^l(\mathbf A_i^l)
				\bigr\|_{\mathrm{op}}
				\cdot
				\|\tilde{\mathbf H}_i^{l+1}\|_F
				\|\mathbf W^l\|_{\mathrm{op}}\\
				&\leq
				K_l
				\bigl\|
				\mathcal M^l(\overline{\mathbf A}_t^l)
				\bigr\|_{\mathrm{op}}
				\bigl\|
				\tilde{\mathbf H}_t^{l+1}
				-\tilde{\mathbf H}_i^{l+1}
				\bigr\|_F\\
				&\quad+
				K_l
				\bigl\|
				\mathcal M^l(\overline{\mathbf A}_t^l)
				-\mathcal M^l(\mathbf A_i^l)
				\bigr\|_{\mathrm{op}} .
			\end{aligned}
			\label{eq:prop4_layer_difference}
		\end{equation}
		
		Suppose that the message-passing operator $\mathcal M^l(\cdot)$ is
		$K_{\mathcal M,i}^l$-Lipschitz continuous with respect to the adjacency
		matrix, and its maximum response magnitude is bounded by $\rho_i^l$, i.e.,
		$\|\mathcal M^l(\overline{\mathbf A}_t^l)\|_{\mathrm{op}}\leq\rho_i^l$.
		Accordingly, the structural perturbation satisfies
		\begin{equation}
			\begin{aligned}
				\bigl\|
				\mathcal M^l(\overline{\mathbf A}_t^l)
				-\mathcal M^l(\mathbf A_i^l)
				\bigr\|_{\mathrm{op}}
				&\leq
				K_{\mathcal M,i}^l
				\bigl\|
				\overline{\mathbf A}_t^l-\mathbf A_i^l
				\bigr\|_{\mathrm{op}}\\
				&\leq
				K_{\mathcal M,i}^l
				\bigl\|
				\overline{\mathbf A}_t^l-\mathbf A_i^l
				\bigr\|_F\\
				&\leq
				K_{\mathcal M,i}^l\Delta\mathbf A_i.
			\end{aligned}
			\label{eq:prop4_filter_bound}
		\end{equation}
	
	Substituting this bound and
	$\|\mathcal M^l(\overline{\mathbf A}_t^l)\|_{\mathrm{op}}\leq\rho_i^l$
	into Eq.~\ref{eq:prop4_layer_difference}, we can obtain:
	\begin{equation}
		\begin{aligned}
			\Gamma_i^l\leq
			K_l\rho_i^l
			\bigl\|
			\tilde{\mathbf H}_t^{l+1}
			-\tilde{\mathbf H}_i^{l+1}
			\bigr\|_F
			+
			K_lK_{\mathcal M,i}^l
			\Delta\mathbf A_i.
		\end{aligned}
	\end{equation}
	
	\noindent\textbf{Step 2: Unrolling the cross-level recurrence.}
	Let
	$T_{1,i}^l=K_lK_{\mathcal M,i}^l$
	and
	$T_{2,i}^l=K_l\rho_i^l$.
	By the definition of $\Gamma_i^{l+1}$, we have
	\begin{equation}
		\Gamma_i^l
		\leq
		T_{2,i}^l\Gamma_i^{l+1}
		+
		T_{1,i}^l\Delta\mathbf A_i.
		\label{eq:prop4_recurrence}
	\end{equation}
	
	More precisely, we prove by mathematical induction that, for every
	$s\in\{1,\ldots,L\}$,
	\begin{equation}
		\begin{aligned}
			\Gamma_i^0
			\leq{}&
			T_{1,i}^0\Delta\mathbf A_i
			+
			\sum_{j=1}^{s-1}
			\bigl(
			\prod_{r=0}^{j-1}T_{2,i}^r
			\bigr)
			T_{1,i}^j\Delta\mathbf A_i
			+
			\bigl(
			\prod_{r=0}^{s-1}T_{2,i}^r
			\bigr)\Gamma_i^s.
		\end{aligned}
		\label{eq:prop4_unrolled_recurrence}
	\end{equation}
	For $s=1$, the summation term is empty, and
	Eq.~\ref{eq:prop4_unrolled_recurrence} reduces to
	\begin{equation}
		\Gamma_i^0
		\leq
		T_{1,i}^0\Delta\mathbf A_i
		+
		T_{2,i}^0\Gamma_i^1,
	\end{equation}
	which is exactly Eq.~\ref{eq:prop4_recurrence} at level $0$.
	
	Suppose that Eq.~\ref{eq:prop4_unrolled_recurrence} holds for some
	$s<L$. Applying Eq.~\ref{eq:prop4_recurrence} at level $s$ gives
	\begin{equation}
		\Gamma_i^s
		\leq
		T_{2,i}^s\Gamma_i^{s+1}
		+
		T_{1,i}^s\Delta\mathbf A_i.
	\end{equation}
	Multiplying both sides by
	$\prod_{r=0}^{s-1}T_{2,i}^r$, we can obtain
	\begin{equation}
		\begin{aligned}
			\bigl(
			\prod_{r=0}^{s-1}T_{2,i}^r
			\bigr)\Gamma_i^s
			\leq{}&
			\bigl(
			\prod_{r=0}^{s-1}T_{2,i}^r
			\bigr)
			T_{1,i}^s\Delta\mathbf A_i
			+
			\bigl(
			\prod_{r=0}^{s}T_{2,i}^r
			\bigr)\Gamma_i^{s+1}.
		\end{aligned}
	\end{equation}
	Substituting this inequality into
	Eq.~\ref{eq:prop4_unrolled_recurrence} extends the summation from
	$j=1,\ldots,s-1$ to $j=1,\ldots,s$, thereby proving the same result for
	$s+1$. Hence, Eq.~\ref{eq:prop4_unrolled_recurrence} holds for every
	$s\in\{1,\ldots,L\}$ by mathematical induction.
	
	Taking $s=L$ in Eq.~\ref{eq:prop4_unrolled_recurrence} and defining the
	input feature perturbation as
	$\Delta\mathbf X_i:=\Gamma_i^L$, we obtain
	\begin{equation}
		\begin{aligned}
			\Gamma_i^0
			&\leq
			T_{1,i}^0\Delta\mathbf A_i
			+
			\sum_{j=1}^{L-1}
			\bigl(
			\prod_{r=0}^{j-1}T_{2,i}^r
			\bigr)
			T_{1,i}^j\Delta\mathbf A_i \\
			&\quad +
			\bigl(
			\prod_{j=0}^{L-1}T_{2,i}^j
			\bigr)\Delta\mathbf X_i.
		\end{aligned}
		\label{eq:prop4_final_unrolling}
	\end{equation}
	
	\noindent\textbf{Step 3: Deriving the encoder Lipschitz bound.}
	By definition, the encoder $f$ is $K_f$-Lipschitz continuous with respect to the graph matching distance $\eta$, where the Lipschitz norm satisfies $\|f\|_{\mathrm{Lip}}=\max_{G_i,G_t}\frac{\|f(G_t)-f(G_i)\|_F}{\eta(G_i,G_t)}=K_f$. Following the aligned matching distance in~\cite{graphda}, we define $\eta(G_i,G_t):=\Delta\mathbf A_i+\Delta\mathbf X_i$. Therefore, for every graph pair satisfying $\eta(G_i,G_t)>0$, substituting this matching distance into Eq.~\ref{eq:prop4_final_unrolling} gives
	\begin{equation}
		\begin{aligned}
			K_f
			&=
			\max_i
			\max_{G_i,G_t}
			\frac{
				\|f(G_t)-f(G_i)\|_F
			}{
				\eta(G_i,G_t)
			}\\
			&\leq
			\max_{\substack{i,\,G_i,G_t}}
			\begin{aligned}[t]
				&
				\Biggl(
				T_{1,i}^0
				+
				\sum_{j=1}^{L-1}
				\bigl(
				\prod_{r=0}^{j-1}T_{2,i}^r
				\bigr)T_{1,i}^j
				\Biggr)
				\frac{
					\Delta\mathbf A_i
				}{
					\Delta\mathbf A_i+\Delta\mathbf X_i
				}\\
				&+
				\Biggl(
				\prod_{j=0}^{L-1}T_{2,i}^j
				\Biggr)
				\frac{
					\Delta\mathbf X_i
				}{
					\Delta\mathbf A_i+\Delta\mathbf X_i
				}
			\end{aligned}\\
			&\leq
			\max_i
			\biggl\{
			T_{1,i}^0
			+
			\sum_{j=1}^{L-1}
			\bigl(
			\prod_{r=0}^{j-1}T_{2,i}^r
			\bigr)T_{1,i}^j,
			\,
			\prod_{j=0}^{L-1}T_{2,i}^j
			\biggr\}.
		\end{aligned}
	\end{equation}
	The first inequality follows from
	Eq.~\ref{eq:prop4_final_unrolling}, while the last inequality holds because
	the two nonnegative weights sum to one. This completes the proof.
\end{proof}

\subsection{Proof of Proposition~\ref{pro:tighter}}
\begin{proposition}
	At level $l$, let
	$\mathcal S_k(\mathbf A_i^l)
	=\frac{1}{k}\sum_{s=1}^{k}(\mathbf A_i^l)^s$
	be the $k$-step graph filter for $k\geq1$, and let
	$\mathcal S_0(\mathbf A_i^l)=\mathbf I$
	be the zero-step filter. Suppose that the compressed adjacency matrix is spectrally normalized such that
	$\|\mathbf A_i^l\|_{\mathrm{op}}\leq1$.
	Let
	$\rho_i^l(k)=\|\mathcal S_k(\mathbf A_i^l)\|_{\mathrm{op}}$
	and $\rho_i^l(0)=1$
	denote their maximum response magnitudes, respectively.
	Then,
	$T_{2,i}^l(k)
	\leq K_l\rho_i^l(0)=T_{2,i}^l(0)$.
	Consequently, for any
	$j\in\{0,\ldots,L-1\}$,
	\begin{equation}
		\prod\nolimits_{l=0}^{j}T_{2,i}^l(k)
		\leq
		\prod\nolimits_{l=0}^{j}T_{2,i}^l(0).
	\end{equation}
\end{proposition}

\begin{proof}
	Fix a source domain $i$, a hierarchy level $l$, and an integer
	$k\geq1$.
	
	\noindent\textbf{Step 1: The $k$-step filter has a no-larger maximum
		response than the zero-step filter.}
	By the submultiplicativity of the operator norm and the assumption
	$\|\mathbf A_i^l\|_{\mathrm{op}}\leq1$, for every
	$s\in\{1,\ldots,k\}$, we have
	\begin{equation}
		\|(\mathbf A_i^l)^s\|_{\mathrm{op}}
		\leq
		\|\mathbf A_i^l\|_{\mathrm{op}}^s
		\leq 1.
	\end{equation}
	Therefore, the triangle inequality and the absolute homogeneity of
	the operator norm give
	\begin{equation}
		\begin{aligned}
			\rho_i^l(k)
			=
			\biggl\|
			\frac{1}{k}\sum_{s=1}^{k}(\mathbf A_i^l)^s
			\biggr\|_{\mathrm{op}}
			\leq
			\frac{1}{k}\sum_{s=1}^{k}
			\|(\mathbf A_i^l)^s\|_{\mathrm{op}}
			\leq 1.
		\end{aligned}
	\end{equation}
	Since $\mathcal S_0(\mathbf A_i^l)=\mathbf I$, its maximum response
	is $\rho_i^l(0)=\|\mathbf I\|_{\mathrm{op}}=1$. Hence,
	$\rho_i^l(k)\leq\rho_i^l(0)$.
	
	\noindent\textbf{Step 2: The single-level ordering propagates across
		hierarchy levels.}
	Because a Lipschitz constant is nonnegative, $K_l\geq0$. Multiplying
	the preceding inequality by $K_l$ yields
	\begin{equation}
		T_{2,i}^l(k)
		=
		K_l\rho_i^l(k)
		\leq
		K_l\rho_i^l(0)
		=
		T_{2,i}^l(0).
	\end{equation}
	This inequality holds at every level, and all its terms are
	nonnegative. Thus, for any $j\in\{0,\ldots,L-1\}$, multiplying the
	level-wise inequalities from $l=0$ to $l=j$ gives
	\begin{equation}
		\prod\nolimits_{l=0}^{j}T_{2,i}^l(k)
		\leq
		\prod\nolimits_{l=0}^{j}T_{2,i}^l(0).
	\end{equation}
	
	This proves the stated inequalities.
	
	\noindent\textbf{Step 3: Comparing the structural sensitivity.}
	Following the optimal structural alignment analysis in graph domain adaptation, we assume that after alignment via $\mathbf M_i^{l,*}$ (where $\overline{\mathbf A}_t^l =\mathbf M_i^{l,*}\mathbf A_t^l(\mathbf M_i^{l,*})^{\mathrm T}$), the distance between the propagated source structure and the propagated target structure does not exceed the source-side zero-step baseline~\cite{graphda}:
	\begin{equation}\label{eq:asymmetric_alignment}
		\left\|
		\mathcal S_k(\mathbf A_i^l)
		-
		\mathcal S_k(\overline{\mathbf A}_t^l)
		\right\|_F
		\leq
		\left\|
		\mathbf I
		-
		\mathcal S_k(\overline{\mathbf A}_t^l)
		\right\|_F.
	\end{equation}
	
	The zero-step setting considered here is asymmetric: the zero-step
	filter is applied only to the source branch, while the target branch
	retains the $k$-step filter. Since
	$\mathcal S_k(\mathbf I)=\mathbf I
	=\mathcal S_0(\mathbf A_i^l)$, the source-side zero-step output can be
	written as the output of the same $k$-step filter evaluated at
	$\mathbf I$. Therefore, the standard comparison
	$(\mathbf A_i^l,\overline{\mathbf A}_t^l)$ and the asymmetric
	comparison $(\mathbf I,\overline{\mathbf A}_t^l)$ are controlled by
	the same valid operator Lipschitz constant $K_{\mathcal M,i}^l$ of
	$\mathcal S_k$. Accordingly, if $K_{\mathcal M,i}^l(k)$ and
	$K_{\mathcal M,i}^l(0)$ denote the constants used in these two
	settings, respectively, we take
	$K_{\mathcal M,i}^l(k)=K_{\mathcal M,i}^l(0)=K_{\mathcal M,i}^l$.
	Equation~\ref{eq:asymmetric_alignment} additionally ensures that the
	realized propagated structural discrepancy is no larger in the
	standard $k$-step setting. Hence, we have:
	
	\begin{equation}
		\begin{aligned}
			T_{1,i}^l(k)
			=
			K_lK_{\mathcal M,i}^l(k)
			\leq
			K_lK_{\mathcal M,i}^l(0)
			=
			T_{1,i}^l(0).
		\end{aligned}
	\end{equation}
	
	Together with
	$T_{2,i}^l(k)\leq T_{2,i}^l(0)$ established in Step 2, and the
	nonnegativity of all $T_{1,i}^l$ and $T_{2,i}^l$, both terms in
	Proposition~\ref{pro:kf} are no larger for the standard $k$-step
	setting than for the asymmetric source-side zero-step baseline.
	
	This completes the proof.

\end{proof}

\section{Algorithms and Complexity Analysis}

\subsection{Encoding Tree Construction}

Due to the computational complexity of directly constructing an encoding
tree on a large-scale graph, we adopt a divide-and-conquer subgraph partitioning
strategy. Specifically, we employ
METIS to divide the original graph into a set of disjoint subgraphs, upon
which local encoding trees are constructed following~\cite{se-fsnc}.
Subsequently, these local structures are integrated to yield the global
hierarchical encoding tree. Given a graph $G=(V,E)$, let
$\mathcal{P}=\{P_1,\ldots,P_c\}$ be a partition of $V$, in which each $P_i$
is a subset of nodes in $V$, called a module or community. Four basic
operators for constructing the encoding tree are defined as follows.

\begin{definition}\label{def:graph-partitioning}
	(Graph partitioning operator)
	Given a graph $G=(V,E)$ and the number of subgraphs $N$, the graph
	partitioning operator $op_p(G,N)$ divides $G$ into a set of disjoint
	subgraphs $\mathcal{G}_P=\{G_i\}_{i=1}^{N}$. Each node belongs to exactly one
	subgraph, while the edges between different subgraphs are retained for
	the subsequent global merging process.
\end{definition}

\begin{figure}[t]
	\centering
	\includegraphics[width=\columnwidth]{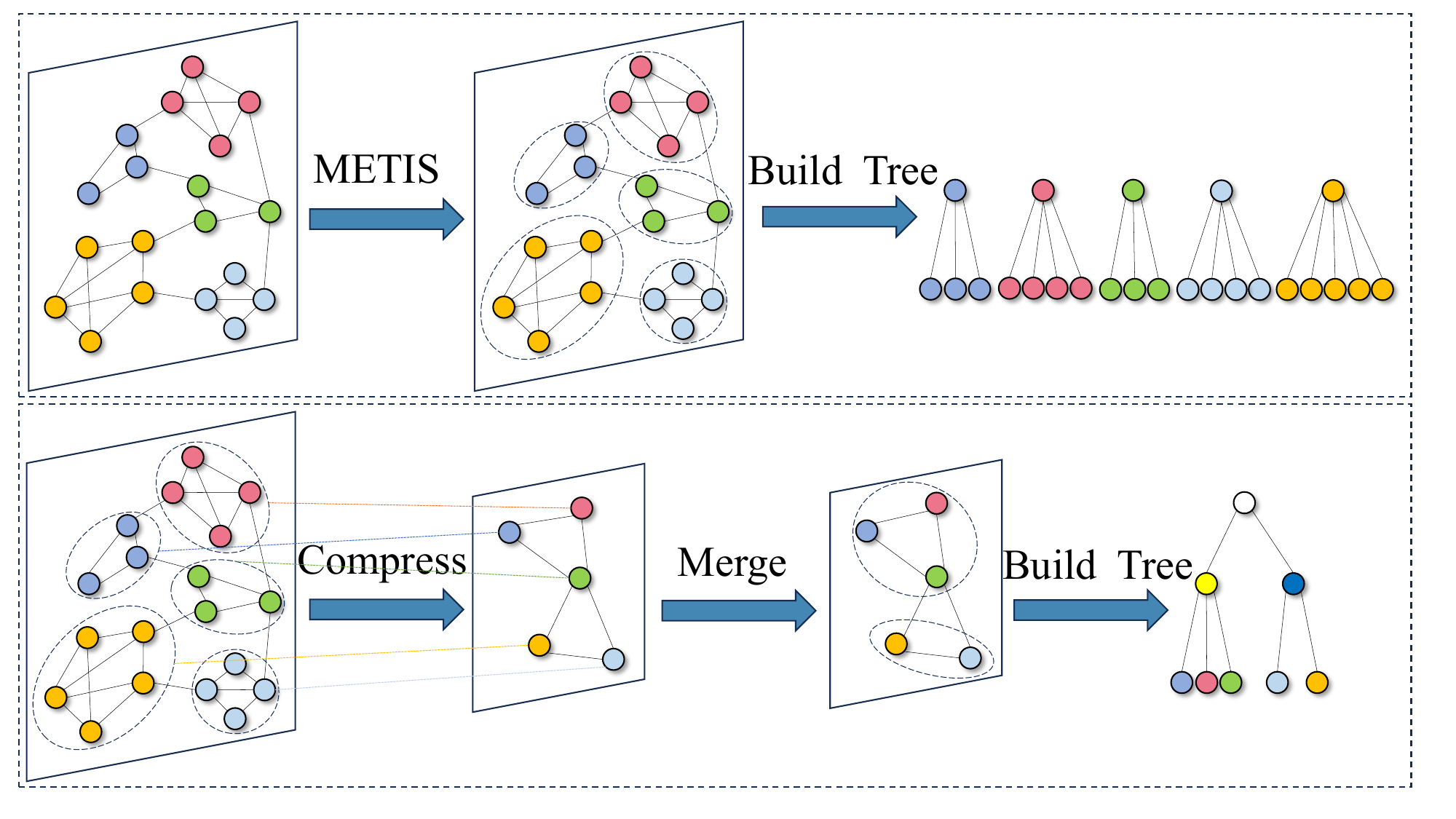}
	\caption{Bottom-up parallel construction of local encoding trees via
		graph partitioning and compression.}
	\label{fig:tree-partition-compression}
\end{figure}

\begin{figure}[t]
	\centering
	\includegraphics[width=\columnwidth]{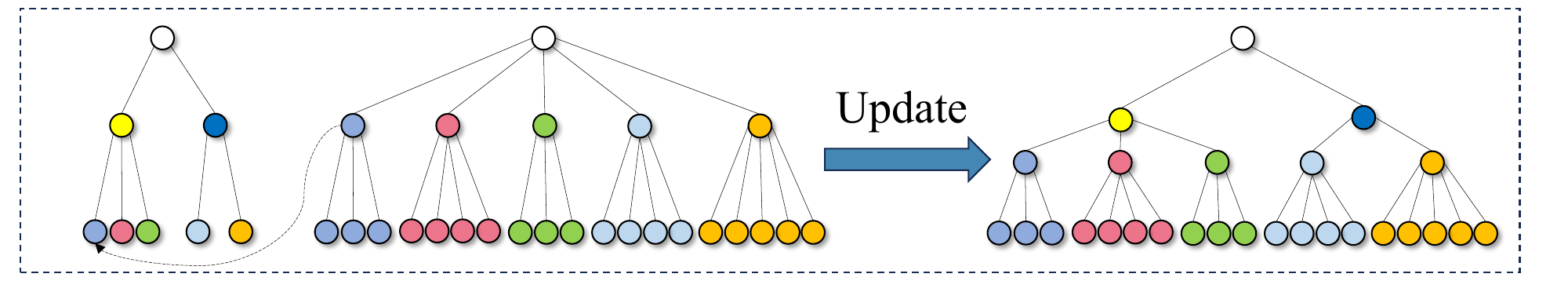}
	\caption{Top-down integration of local encoding trees into the global
		higher-dimensional encoding tree.}
	\label{fig:tree-global-integration}
\end{figure}

\begin{algorithm}[t]
	\caption{Encoding Tree Construction}
	\label{alg:encoding-tree}
	\textbf{Input:} A graph $G$, height $L>1$, and partition number $N$\\
	\textbf{Output:} An encoding tree $T$\\
	\textbf{Steps:}
	\begin{algorithmic}[1]
		\STATE // Stage 1: Graph partitioning
		\STATE $\mathcal{G}_P=\{G_i\}_{i=1}^{N}\leftarrow$ partition $G$
		by $op_p(G,N)$
		\STATE // Stage 2: Parallel bottom-up construction
		\FOR{each $G_i\in\mathcal{G}_P$ \textbf{in parallel}}
		\STATE $G_i^1\leftarrow G_i$
		\FOR{$h=1$ to $L-1$}
		\STATE $\mathcal{P}_{i,h}\leftarrow$ initialize each node
		in $G_i^h$ as a community
		\WHILE{\textbf{true}}
		\STATE $(P_a',P_b')\leftarrow
		\arg\max\Delta SE_{a,b}^{\mathcal{P}_{i,h}}(G_i^h)$
		by Eq.~\ref{eq:delta_se}
		\IF{$\Delta SE_{a,b}^{\mathcal{P}_{i,h}}(G_i^h)>0$}
		\STATE $\mathcal{P}_{i,h}\leftarrow$ merge
		$P_a'$ and $P_b'$ by $op_m(P_a',P_b')$
		\STATE \textbf{continue}
		\ELSE
		\STATE $G_i^{h+1}\leftarrow$ compress
		$\mathcal{P}_{i,h}$ by $op_c(\mathcal{P}_{i,h})$
		\STATE \textbf{break}
		\ENDIF
		\ENDWHILE
		\ENDFOR
		\ENDFOR
		\STATE // Stage 3: Top-down updating and global integration
		\FOR{each $G_i\in\mathcal{G}_P$ \textbf{in parallel}}
		\STATE $T_i\leftarrow$ an encoding tree with height $1$
		\FOR{$h=L-1$ down to $1$}
		\STATE $T_i\leftarrow$ update $T_i$ with
		$\mathcal{P}_{i,h}$ by
		$op_u(\mathcal{P}_{i,h},T_i)$
		\ENDFOR
		\ENDFOR
		\STATE $G_C\leftarrow$ connect $\{G_i^L\}_{i=1}^{N}$ using the
		retained cross-subgraph edges
		\STATE $T\leftarrow$ integrate $\{T_i\}_{i=1}^{N}$ on $G_C$ by
		$op_m$ and $op_u$
		\STATE \textbf{return} $T$
	\end{algorithmic}
\end{algorithm}

\begin{algorithm}[ht]
	\caption{Model Training and Adaptation Procedure}
	\label{alg:train}
	\textbf{Input:} Source graphs
	$\mathcal{G}_S=\{G_i\}_{i=1}^{N}$, target graph $G_t$, encoding tree
	height $L$, and unified dimension $d$\\
	\textbf{Output:} Pre-trained encoder $f(\cdot)$, domain prompts
	$\{\mathbf{t}_{D_i}\}_{i=1}^{N}$, hierarchical prompts
	$\{\mathbf{t}^{l}\}_{l=0}^{L-1}$, coefficients $\{w_i\}_{i=1}^{N}$,
	and conditional network $\mathrm{CondNet}(\cdot)$\\
	\textbf{Steps:}
	\begin{algorithmic}[1]
		\STATE Initialize $f(\cdot)$, $\{\mathbf{t}_{D_i}\}_{i=1}^{N}$,
		and $\{\mathbf{t}^{l}\}_{l=0}^{L-1}$
		\STATE // Stage 1: Multi-domain pre-training
		\STATE $\{\mathcal{T}_i^*\}_{i=1}^{N}\leftarrow$ build an encoding
		tree for each $G_i\in\mathcal{G}_S$ by
		Algorithm~\ref{alg:encoding-tree}
		\STATE $\{\mathbf{H}_i^0\}_{i=1}^{N}\leftarrow$ align the feature
		dimensions of all source graphs to $d$
		\STATE $\{\mathbf{H}_i^l\}\leftarrow$ initialize hierarchical
		features by Eq.~(5)
		\REPEAT
		\STATE $\{\tilde{\mathbf{H}}_i^l\}\leftarrow$ align source
		semantics by Eq.~(6)
		\STATE $\mathcal{L}_{\mathrm{pre}}\leftarrow$ calculate the
		pre-training loss by Eq.~(7)
		\STATE Update $f(\cdot)$, $\{\mathbf{t}_{D_i}\}_{i=1}^{N}$,
		and $\{\mathbf{t}^{l}\}_{l=0}^{L-1}$ with
		$\mathcal{L}_{\mathrm{pre}}$
		\UNTIL{convergence}
		\STATE // Stage 2: Downstream adaptation
		\STATE Initialize $\{w_i\}_{i=1}^{N}$ and
		$\mathrm{CondNet}(\cdot)$
		\STATE $\mathcal{T}_t^*\leftarrow$ build the encoding tree of
		$G_t$ by Algorithm~\ref{alg:encoding-tree}
		\STATE $\mathbf{H}_t^0\leftarrow$ align the target feature
		dimension to $d$
		\STATE $\{\mathbf{H}_t^l\}\leftarrow$ initialize target
		hierarchical features by Eq.~(5)
		\REPEAT
		\STATE $\{\hat{\mathbf{H}}_t^l\}\leftarrow$ align target
		semantics by Eq.~(8)
		\STATE $\{\tilde{\mathbf{H}}_t^l\}\leftarrow$ construct
		hierarchical representations by Eq.~(9)
		\STATE $\{\mathbf{P}^{l}\}\leftarrow$ generate node-specific
		prompts by Eq.~(10)
		\STATE $\mathcal{L}_{\mathrm{dst}}\leftarrow$ calculate the
		downstream loss by Eq.~(11)
		\STATE Update $\{w_i\}_{i=1}^{N}$ and
		$\mathrm{CondNet}(\cdot)$ with $\mathcal{L}_{\mathrm{dst}}$
		\UNTIL{convergence}
		\STATE \textbf{return} $f(\cdot)$,
		$\{\mathbf{t}_{D_i}\}_{i=1}^{N}$,
		$\{\mathbf{t}^{l}\}_{l=0}^{L-1}$, and $\{w_i\}_{i=1}^{N}$
	\end{algorithmic}
\end{algorithm}

\begin{definition}\label{def:community-merging}
	(Community merging operator)
	Given two communities $P_i$ and $P_j$ ($1\leq i<j\leq c$) that
	maximize $\Delta SE_{i,j}^{\mathcal{P}}(G)$, the community merging
	operator $op_m(P_i,P_j)$ merges $P_i$ and $P_j$ into a new community
	$P_x$, where $P_x=P_i\cup P_j$, and then removes $P_i$ and $P_j$ from
	$\mathcal{P}$.
\end{definition}

In this process, we greedily select the two communities $P_i$ and $P_j$ that
maximize $\Delta SE_{i,j}^{\mathcal{P}}(G)$ to form a new community $P_x$,
which aims to minimize structural entropy~\cite{ais}. When no community pair
satisfies $\Delta SE_{i,j}^{\mathcal{P}}(G)>0$, a two-dimensional encoding
tree is naturally constructed. The change in structural entropy before and
after merging is calculated as follows:
\begin{equation} \label{eq:delta_se}
	\begin{aligned}
		\Delta SE^{\mathcal{P}}_{i, j}(G) &= \frac{1}{vol(G)}\bigl[(\mathcal{V}_i - g_i)\log_{2}{\mathcal{V}_i} \\
		&\quad + (\mathcal{V}_j - g_j)\log_{2}{\mathcal{V}_j} - (\mathcal{V}_x - g_x)\log_{2}{\mathcal{V}_x} \\
		&\quad + (g_i + g_j - g_x)\log_{2}{vol(G)} \bigr],
	\end{aligned}
\end{equation}
where $\mathcal{V}_i=vol(P_i)$ is the volume of $P_i$, and $g_i$ is the
number of edges between $P_i$ and $V\setminus P_i$.

\begin{definition}\label{def:node-compressing}
	(Node compressing operator)
	Let $\mathcal{P}=\{P_1,\ldots,P_c\}$ be the partition of $V$ found by
	the merging process. For every $i=1,2,\ldots,c$, the node compressing
	operator $op_c(P_i)$ compresses $P_i$ into a single node $v_i'$.
	If there is an edge between two communities before compression, there
	will be an edge between the corresponding nodes after compression, thus
	reducing $\mathcal{P}$ into a smaller graph.
\end{definition}

\begin{definition}\label{def:tree-updating}
	(Tree updating operator)
	Given an encoding tree $T$ and a partition $\mathcal{P}$, the tree
	updating operator $op_u(\mathcal{P},T)$ updates the encoding tree by
	treating the communities in $\mathcal{P}$ as the current leaf nodes of
	$T$, i.e., inserting $\mathcal{P}$ into $T$ and increasing the height of
	$T$.
\end{definition}

Initially, we apply $op_p(G,N)$ to obtain the subgraph set
$\mathcal{G}_P=\{G_i\}_{i=1}^{N}$. The construction then proceeds in three
stages. The first stage performs graph partitioning. The second stage
constructs local encoding trees for all $G_i\in\mathcal{G}_P$ in parallel by
applying the merging and compressing operators in a bottom-up manner. The
third stage applies the tree updating operator in a top-down manner and
integrates the local trees on the compressed graph to generate an
$L$-dimensional global encoding tree. The parallel construction and
compression process is illustrated in Figure~\ref{fig:tree-partition-compression},
and the global tree integration is illustrated in
Figure~\ref{fig:tree-global-integration}. The complete procedure is given in
Algorithm~\ref{alg:encoding-tree}.

\subsection{Model Training}
The procedural workflow of SEGPrompt is decoupled into two primary stages:
multi-domain graph pre-training and downstream adaptation. During
pre-training, the graph encoder and prompt vectors are jointly optimized
across the source graphs. During adaptation, the pre-trained parameters are
frozen, while the source-prompt coefficients and conditional network are
optimized on the target graph. The complete procedure is given in
Algorithm~\ref{alg:train}.

\begin{figure*}[ht!]
	\centering
	\includegraphics[width=\textwidth]{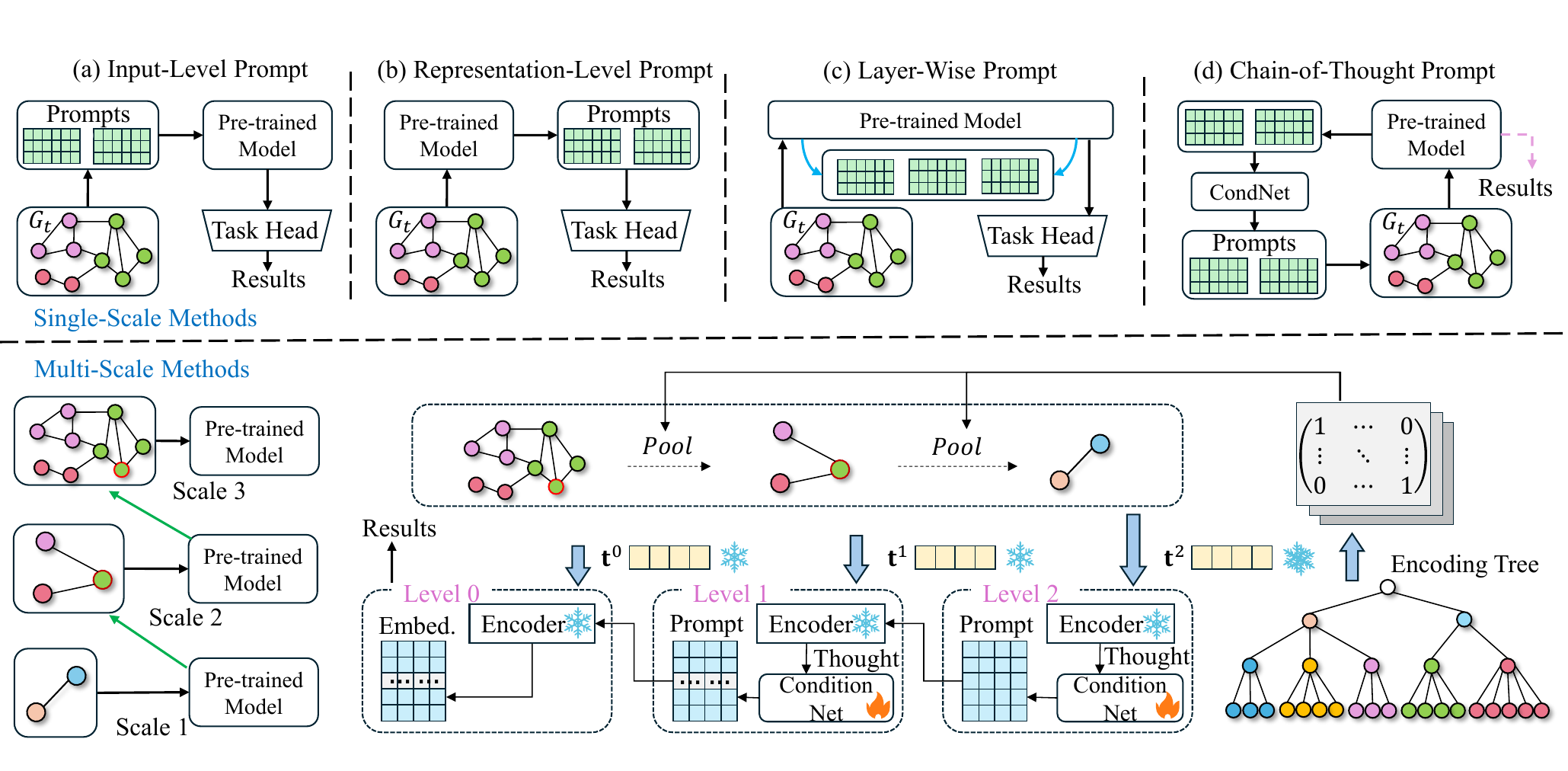}
	\caption{Comparison between representative single-scale graph prompting paradigms and SEGPrompt. The compared methods perform input-level, representation-level, layer-wise, or chain-of-thought prompting on a single structural scale, whereas SEGPrompt exploits an encoding tree for multi-scale coarse-to-fine prompt generation.}
	\label{fig:prompt-comparison}
\end{figure*}

\subsection{Complexity Analysis}

\textbf{Complexity.} Given a graph $G$ with $n$ nodes and $e$ edges, the
complexity of our method mainly stems from the construction of the encoding
tree and the calculation of the graph--tree contrastive loss. 

(i) For the construction of the encoding tree, METIS first partitions $G$ into
$\mathcal{G}_P=\{G_i\}_{i=1}^{N}$ in $O(e)$ time, where $G_i$ contains
$n_i$ nodes and $e_i$ internal edges. At each level, the community merging
operator on $G_i$ takes $O(n_i\log^2 n_i)$ per iteration and requires at
most $O(n_i)$ iterations, resulting in $O(n_i^2\log^2 n_i)$ time in the
worst case. The node compressing operator takes $O(n_i+e_i)$ time, while
the tree updating operator takes $O(Q_i)$ time, where $Q_i$ is the number
of communities inserted into the local tree. The local encoding trees are
constructed independently in parallel and are subsequently integrated on
a compressed graph with $r$ supernodes. Constructing the compressed graph
and integrating the global tree take
$O(e+r+r^2\log^2r+Q_g)$ time, where $Q_g$ is the number of communities
inserted into the global tree. When the subgraphs are
approximately balanced, $n_i\simeq n/N$, and $r\ll n$, this strategy
substantially reduces the dominant merging cost.

 (ii) For the graph--tree
contrastive loss, let $n_S$ and $q_S$ denote the total numbers of nodes and
hierarchical communities in all source encoding trees, respectively. Each
node is compared with communities at different hierarchical levels,
resulting in $O(n_Sq_Sd)$ time, where $d$ is the embedding dimension.
Since $q_S\ll n_S$ and $d$ is typically small, the loss computation scales
almost linearly with the number of source nodes. The cost of the key steps
is summarized in Table~\ref{tab:complexity}.

\begin{table}[h]
	\centering
	\small
	\begin{tabular}{@{}lc@{}}
		\toprule
		Key step & Computational complexity \\
		\midrule
		Graph partitioning
		& $O(e)$ \\
		Community merging on $G_i$
		& $O(n_i^2\log^2n_i)$ \\
		Node compressing on $G_i$
		& $O(n_i+e_i)$ \\
		Local tree updating
		& $O(Q_i)$ \\
		Global tree integration
		& $O\!\left(e+r+r^2\log^2 r+Q_g\right)$ \\
		\midrule
		Graph--tree contrastive objective
		& $O(n_Sq_Sd)$ \\
		\bottomrule
	\end{tabular}
	\normalsize
	\caption{Complexity of the key steps in SEGPrompt.}
	\label{tab:complexity}
\end{table}

\section{Comparison with Related Methods}

\subsection{Comparison with Prompting Methods}

As illustrated in Figure~\ref{fig:prompt-comparison}, existing graph prompt learning methods can be broadly divided into single-step and multi-step prompting methods. Single-step methods generate and apply prompts within a single forward pass. Input-level methods modify the input graph before encoding, as shown in Figure~\ref{fig:prompt-comparison}(a)~\cite{gpf,pronog,uniprompt}, whereas representation-level methods modulate the representations produced by the pre-trained model, as shown in Figure~\ref{fig:prompt-comparison}(b)~\cite{gppt}. Multi-step methods repeatedly interact with the pre-trained model. Layer-wise methods insert prompts into different encoder layers, as shown in Figure~\ref{fig:prompt-comparison}(c)~\cite{graphprompt+}, while chain-of-thought methods iteratively generate prompts from intermediate reasoning states through a conditional network, as shown in Figure~\ref{fig:prompt-comparison}(d)~\cite{gcot}. Nevertheless, these prompts are generated from the original graph or its node-level representations, overlooking the hierarchical structural information widely present in graphs. In contrast, as shown in the lower part of Figure~\ref{fig:prompt-comparison}, our method employs a structural-entropy-minimized encoding tree as the prompt carrier, extracts level-specific structural contexts from progressively coarsened graphs, and propagates them from coarse-grained communities to fine-grained nodes for conditional prompt generation. 

From the perspective of framework design, the above methods follow a single-scale prompting paradigm, whereas SEGPrompt constitutes a multi-scale prompting framework that explicitly exploits hierarchical graph structures.

\subsection{Comparison with MSGCoT}

Both MSGCoT~\cite{msgcot} and SEGPrompt exploit multi-scale graph structures and follow a coarse-to-fine prompting scheme. Nevertheless, they are designed for different knowledge transfer settings and differ in four key aspects.

\textit{(i) Learning Setting.}
MSGCoT is primarily designed for single-domain graph prompt tuning, where an encoder is pre-trained and prompted independently on each graph dataset for few-shot node or graph classification. Its multi-scale prompting mechanism aims to improve downstream adaptation within a given graph domain. In contrast, SEGPrompt targets multi-domain graph pre-training and transfer, jointly acquiring knowledge from multiple heterogeneous source graphs and adapting the learned knowledge to previously unseen target graphs. Therefore, SEGPrompt must simultaneously address discrepancies across source domains and the distribution shift between source and target graphs.

\textit{(ii) Hierarchy Construction.}
MSGCoT employs a lightweight, learnable low-rank coarsening network to progressively aggregate nodes and construct multi-scale representations during downstream prompt tuning. These representations form a hierarchical thought pool that provides basis vectors at different granularities. In contrast, SEGPrompt constructs an encoding tree by minimizing structural entropy and uses it as an explicit hierarchical prompt carrier. Each tree level induces a compressed graph at a specific structural resolution, allowing SEGPrompt to preserve informative hierarchical structures while suppressing structural redundancy.

\textit{(iii) Role of Hierarchical Information.}
MSGCoT mainly introduces hierarchical information during downstream adaptation, where its multi-scale thought pool is constructed from embeddings produced by a frozen pre-trained encoder. In contrast, SEGPrompt incorporates encoding trees into both multi-domain pre-training and downstream adaptation. During pre-training, domain-specific and level-specific prompts align representations across source domains and hierarchical levels, while a graph--tree contrastive objective captures transferable knowledge across different structural scales. The same hierarchical carrier is subsequently used to transfer this knowledge to unseen target graphs.

\textit{(iv) Prompt Refinement.}
MSGCoT progressively integrates basis vectors from its hierarchical thought pool into node representations through a coarse-to-fine backtracking mechanism. SEGPrompt instead extracts structural contexts from explicitly coarsened graphs and propagates them along the encoding tree from coarse-grained communities to their fine-grained descendants. At each level, the propagated context conditions the generation of prompts for the next finer level, thereby preserving the structural correspondence between adjacent hierarchical resolutions.

Overall, MSGCoT is a single-domain, prompt-centric framework that employs multi-scale representations to enrich downstream reasoning, whereas SEGPrompt is a multi-domain, hierarchy-centric framework that uses structural-entropy-minimized encoding trees to connect multi-domain pre-training with hierarchical adaptation to unseen graphs.

\subsection{Comparison with SA$^2$GFM}

Both SA$^2$GFM~\cite{sa2gfm} and SEGPrompt leverage structural-entropy-based encoding trees to enhance robust knowledge transfer across multiple graph domains. Since no official implementation of SA$^2$GFM was publicly available by the submission deadline, we could not include it in the quantitative comparison. We therefore provide a qualitative comparison below, focusing on three key aspects.

\textit{(i) Use of Encoding Trees.}
SA$^2$GFM converts the community information derived from an encoding tree into structure-aware textual prompts. These prompts are encoded by a pre-trained language model and fused with the aligned node features, such that the encoding tree serves as a source of semantic augmentation. In contrast, SEGPrompt directly retains the encoding tree as a hierarchical prompt carrier without converting its structural information into text. It constructs representations at different tree levels and integrates learnable domain-specific and level-specific prompts with these representations, thereby explicitly preserving multi-scale structural information throughout the model.

\textit{(ii) Multi-Domain Knowledge Organization.}
SA$^2$GFM trains source-domain expert encoders using a self-supervised Information Bottleneck objective and subsequently employs a gated routing network with a null expert to select useful source knowledge and reject irrelevant experts. SEGPrompt instead organizes multi-domain knowledge within a unified prompt-aware hierarchy. Domain-specific prompts capture the characteristics of individual source graphs, while shared hierarchical prompts align their representations across different structural levels. A graph--tree contrastive objective further transfers knowledge between nodes and their corresponding communities at multiple scales.

\textit{(iii) Downstream Adaptation.}
SA$^2$GFM reuses the target encoding tree to partition the graph and explicitly refines its topology through intra-community attention and inter-community structure optimization before applying a learnable feature prompt. This design primarily improves robustness against feature noise, structural perturbations, and adversarial attacks on the target graph. In contrast, SEGPrompt does not directly optimize the target adjacency during adaptation. It extracts level-specific contexts from the hierarchy of compressed target graphs and propagates them from coarse-grained communities to fine-grained nodes, conditionally generating prompts for the next finer level. This process progressively transfers the multi-domain hierarchical knowledge acquired during pre-training to the unseen target graph.

Overall, SA$^2$GFM treats encoding trees as a source of textual semantic augmentation and a structural partition for robust topology optimization, whereas SEGPrompt treats them as multi-scale prompt carriers that consistently connect hierarchical multi-domain pre-training with coarse-to-fine downstream adaptation.

\section{Additional Experiments}
\subsection{Dataset Statistics}

We evaluate SEGPrompt on eight graph datasets spanning three distinct domains. These datasets differ substantially in scale, topology, feature distribution, and label space, thereby providing a diverse testbed for evaluating cross-dataset and cross-domain transfer. Detailed statistics of these datasets are summarized in Table~\ref{tab:dataset-statistics}.

\begin{table*}[t]
	\centering
	\begingroup
	\renewcommand{\thetable}{D.1}
	\small
	\setlength{\tabcolsep}{6pt}
	\renewcommand{\arraystretch}{1.08}
	\resizebox{0.82\textwidth}{!}{
		\begin{tabular}{llrrrrr}
			\toprule
			\textbf{Dataset} & \textbf{Domain} & \textbf{\# Nodes} & \textbf{\# Edges} & \textbf{\shortstack{\# Feature\\Dimensions}} & \textbf{\# Classes} & \textbf{Avg. \# Deg.} \\
			\midrule
			Cora          & Academic       & 2,708     & 10,556      & 1,433 & 7  & 3.90   \\
			CiteSeer      & Academic       & 3,327     & 9,104       & 3,703 & 6  & 2.74   \\
			PubMed        & Academic       & 19,717    & 88,648      & 500   & 3  & 4.50   \\
			Ogbn-Arxiv    & Academic       & 169,343   & 1,166,243   & 128   & 40 & 6.89   \\
			\midrule
			Photo         & E-Commerce     & 7,650     & 238,162     & 745   & 8  & 31.13  \\
			Computers     & E-Commerce     & 13,752    & 491,722     & 767   & 10 & 35.76  \\
			Ogbn-Products & E-Commerce     & 2,449,029 & 61,859,140  & 100   & 47 & 25.26  \\
			\midrule
			Reddit        & Social Network & 232,965   & 114,615,892 & 602   & 41 & 491.99 \\
			\bottomrule
		\end{tabular}
	}
	\normalsize
	\caption{Statistics of the benchmark graph datasets.}
	\label{tab:dataset-statistics}
	\endgroup
\end{table*}

\begin{table}[ht]
	\centering
	\small
	\setlength{\tabcolsep}{4pt}
	\renewcommand{\arraystretch}{1.05}
	\resizebox{\columnwidth}{!}{
		\begin{tabular}{lcc|cc}
			\toprule
			\multirow{2}{*}{\textbf{Dataset}} &
			\multicolumn{2}{c|}{\textbf{Node Classification}} &
			\multicolumn{2}{c}{\textbf{Graph Classification}} \\
			\cmidrule(lr){2-3}\cmidrule(lr){4-5}
			& LR & WD & LR & WD \\
			\midrule
			Cora          & 0.05  & $1\times10^{-7}$ & 0.05 & $1\times10^{-7}$ \\
			CiteSeer      & 0.005 & $5\times10^{-5}$ & 0.05 & $5\times10^{-4}$ \\
			PubMed        & 0.05  & $5\times10^{-7}$ & 0.01 & $5\times10^{-4}$ \\
			Photo         & 0.05  & $5\times10^{-5}$ & 0.05 & 0 \\
			Computers     & 0.05  & $1\times10^{-7}$ & 0.05 & $1\times10^{-7}$ \\
			Ogbn-Arxiv    & 0.005 & 0                 & 0.01 & $5\times10^{-7}$ \\
			Ogbn-Products & 0.005 & 0                 & 0.01 & $5\times10^{-7}$ \\
			Reddit        & 0.005 & 0                 & 0.01 & $5\times10^{-7}$ \\
			\bottomrule
		\end{tabular}
	}
	\normalsize
	\caption{Selected downstream hyperparameters. LR and WD denote the learning rate and weight decay, respectively.}
	\label{tab:downstream-hyperparameters}
\end{table}

\noindent\textit{(i) Academic Domain.}
This domain contains four citation networks, in which nodes denote academic papers, edges denote citation relationships, and node labels indicate research topics.
\begin{itemize}
	\item \textbf{Cora}, \textbf{CiteSeer}, and \textbf{PubMed} are three widely used citation network datasets. Their node features encode paper content using sparse bag-of-words or TF--IDF representations, while their labels correspond to the research topics of the papers~\cite{cora-data}.
	\item \textbf{Ogbn-Arxiv} is a large-scale citation network of computer science papers from arXiv. Its node features are derived from the titles and abstracts of papers, and its labels indicate their primary subject areas~\cite{ogbn-data}.
\end{itemize}

\noindent\textit{(ii) E-Commerce Domain.}
This domain contains three Amazon co-purchase networks, in which nodes denote products, edges connect products that are frequently purchased together, and node labels indicate product categories.
\begin{itemize}
	\item \textbf{Photo} and \textbf{Computers} are two co-purchase networks drawn from the corresponding Amazon product categories. Their node features are bag-of-words representations of product reviews, and their labels indicate fine-grained product categories~\cite{amazon-co-data}.
	\item \textbf{Ogbn-Products} is a large-scale Amazon co-purchase network. Its node features are derived from product descriptions, and its labels correspond to the top-level categories of the products~\cite{ogbn-data}.
\end{itemize}

\noindent\textit{(iii) Social Network Domain.}
This domain contains the Reddit post-to-post interaction network.
\begin{itemize}
	\item \textbf{Reddit} is constructed from Reddit posts made in September 2014, where nodes represent posts and two posts are connected if the same user commented on both. Node features combine GloVe embeddings of post titles and comments with auxiliary information such as post scores and numbers of comments, while labels indicate the communities (i.e., subreddits) to which the posts belong~\cite{reddit}.
\end{itemize}

\subsection{Baseline Details}

We compare SEGPrompt with 19 baselines from four primary categories: single-domain supervised learning, single-domain self-supervised learning, single-domain pre-training with prompt fine-tuning, and multi-domain pre-training. These baselines provide a comprehensive benchmark for evaluating the effectiveness and transferability of our approach.

\textit{({\romannumeral 1}) Single-Domain Supervised Methods.}
These methods train graph encoders directly on labeled target data, without transferring representations learned from external source graphs.
\begin{itemize}
	\item \textbf{GCN} uses normalized neighborhood aggregation derived from localized spectral convolutions to learn node representations for semi-supervised classification over graph-structured data~\cite{gcn}.
	\item \textbf{GAT} applies masked self-attention to assign learnable importance weights to neighboring nodes during message passing, enabling adaptive feature aggregation~\cite{gat}.
	\item \textbf{SEP-N/SEP-G} derives globally optimized hierarchical pooling assignments by minimizing structural entropy, supporting node- and graph-level classification while preserving local topology~\cite{sep-n}.
\end{itemize}

\textit{({\romannumeral 2}) Single-Domain Self-Supervised Methods.}
These methods pre-train encoders on each graph using label-free objectives before adapting the learned representations to downstream tasks.
\begin{itemize}
	\item \textbf{DGI} maximizes mutual information between node-level patch representations and a global graph summary, learning informative embeddings without task-specific labels~\cite{dgi}.
	\item \textbf{InfoGraph} maximizes mutual information between graph representations and multi-scale substructures, capturing shared semantics for unsupervised and semi-supervised graph classification~\cite{infograph}.
	\item \textbf{gCooL} jointly discovers communities and learns node embeddings through dense community aggregation and reweighted cross-contrastive learning across augmented graph views~\cite{gcool}.
	\item \textbf{StructComp} compresses diffusion structure into representative nodes, replacing message passing during contrastive training to improve scalability while retaining robust representations~\cite{structcomp}.
	\item \textbf{DKGCCL} integrates node- and community-level kernels in a linear-complexity contrastive objective, then distills structural knowledge for efficient inference~\cite{dkgccl}.
\end{itemize}

\textit{({\romannumeral 3}) Single-Domain Pre-training and Prompt Fine-tuning Methods.}
These methods pre-train on individual graphs and adapt frozen encoders using lightweight learnable prompts rather than full fine-tuning.
\begin{itemize}
	\item \textbf{GraphPrompt+} places distinct prompt vectors within every encoder layer, leveraging hierarchical representations while unifying diverse pre-training and downstream tasks~\cite{graphprompt+}.
	\item \textbf{GPF} adds a universal learnable vector to input node features, prompting GNNs consistently across different pre-training objectives and downstream tasks~\cite{gpf}.
	\item \textbf{ProNoG} uses a conditional network to generate node-specific prompts that capture varying homophilic and heterophilic patterns in non-homophilic graphs~\cite{pronog}.
	\item \textbf{GCoT} alternates prompt-based inference, hidden-state thought generation, and thought-conditioned node prompts across multiple reasoning steps for progressive adaptation~\cite{gcot}.
	\item \textbf{MSGCOT} learns hierarchical prompt bases with low-rank graph coarsening and dynamically integrates multi-scale structure into coarse-to-fine reasoning chains~\cite{msgcot}.
\end{itemize}

\textit{({\romannumeral 4}) Multi-Domain Pre-training Methods.}
These methods jointly pre-train graph encoders across heterogeneous source domains and adapt the resulting shared knowledge to unseen target graphs.
\begin{itemize}
	\item \textbf{GCOPE} connects domain-specific dataset coordinators to ordinary nodes, forming a unified graph for contrastive and reconstructive cross-domain pre-training~\cite{gcope}.
	\item \textbf{MDGPT} uses domain tokens to align source feature spaces, then employs unifying and mixing prompts to transfer shared and domain-specific knowledge~\cite{mdgpt}.
	\item \textbf{SAMGPT} injects structure tokens to harmonize cross-domain aggregation, then transfers holistic and domain-specific structural knowledge through dual prompts~\cite{samgpt}.
	\item \textbf{MDGFM} adaptively balances features and topology, refines noisy graph structures for cross-domain alignment, and transfers knowledge through efficient prompts~\cite{mdgfm}.
	\item \textbf{BRIDGE} learns domain-invariant feature aligners and uses a lightweight mixture-of-experts initializer to selectively assemble source knowledge under generalization guarantees~\cite{bridge}.
	\item \textbf{MDGMIX} samples boundary-centered mixed-domain subgraphs and applies hierarchical discrimination to separate shared and domain-specific patterns before prompt-based adaptation~\cite{mdgmix}.
\end{itemize}

\subsection{Experimental Setting Details}

\noindent\textbf{Transfer Settings.}
We consider the following three settings.

\textit{({\romannumeral 1}) Cross-Dataset:} We evaluate transfer when pre-training and prompt fine-tuning involve the same domains but different datasets. Specifically, we use the \textit{Academic} and \textit{E-Commerce} domains as the shared domains. Each dataset is designated as the target graph in turn, while all remaining graphs from these two domains are used for pre-training.

\textit{({\romannumeral 2}) Cross-Domain:} We consider a more challenging setting in which the target graph belongs to a domain that is entirely unseen during pre-training. Specifically, all graphs from the \textit{Academic} and \textit{E-Commerce} domains are used for pre-training, while the social network Reddit is used as the target graph.

\textit{({\romannumeral 3}) Large-Scale Graphs:} We further evaluate scalability on Ogbn-Arxiv, Ogbn-Products, and Reddit. For each evaluation, one graph is designated as the target graph, while the other two large-scale graphs are used for pre-training. We rotate the target graph among all three datasets and report one-shot node classification performance on each of them.

\noindent\textbf{Downstream Evaluation Protocol.}
We evaluate both node classification and graph classification under the $m$-shot setting. For each task, the support set contains $m$ randomly sampled labeled instances per class, and the query set contains 1,000 instances from the remaining target instances. Because each benchmark dataset consists of a single graph, direct graph classification is infeasible. Following~\cite{samgpt,bridge}, we therefore construct a 2-hop ego-graph centered at each target node and treat it as one graph-level instance, with its label inherited from the central node. For reproducibility, we fix the random seed to 123 when sampling downstream tasks. We independently generate 100 tasks for each target graph and report the mean performance and standard deviation across these tasks.

\providecommand{\std}[1]{{\scriptsize$\pm$#1}}
\begin{table*}[h!]
	\centering
	\resizebox{\textwidth}{!}{
		\begin{tabular}{l|ccccc|ccccc}
			\toprule
			Methods & \multicolumn{5}{c}{Node Classification}
			& \multicolumn{5}{c}{Graph Classification} \\
			\cmidrule[0.5pt](lr){2-11}
			& Cora & CiteSeer & PubMed & Photo & Computers
			& Cora & CiteSeer & PubMed & Photo & Computers \\
			\midrule
			GCN
			&44.3\std{5.6} &42.1\std{5.9} &51.1\std{4.5} &62.7\std{9.1} &46.8\std{8.2}
			&53.2\std{3.6} &44.5\std{4.0} &57.2\std{5.1} &62.3\std{3.7} &49.2\std{5.9} \\
			GAT
			&49.2\std{5.3} &44.7\std{5.5} &53.9\std{6.7} &60.7\std{5.8} &49.2\std{7.6}
			&49.7\std{6.1} &45.2\std{4.9} &55.4\std{5.3} &59.2\std{4.9} &52.1\std{7.3} \\
			\midrule
			DGI/InfoGraph
			&52.4\std{6.2} &46.5\std{4.3} &55.7\std{4.5} &64.3\std{6.2} &54.3\std{6.7}
			&55.3\std{5.1} &47.6\std{4.4} &59.3\std{4.9} &63.7\std{5.5} &53.6\std{6.5} \\
			gCooL
			&57.3\std{3.9} &48.8\std{4.5} &54.5\std{4.4} &69.6\std{4.0} &61.0\std{4.3}
			&61.9\std{3.0} &59.2\std{4.5} &57.6\std{4.9} &66.0\std{3.5} &62.1\std{5.1} \\
			StructComp
			&55.3\std{4.2} &51.6\std{4.9} &53.3\std{6.6} &70.4\std{3.0} &59.2\std{4.1}
			&60.1\std{2.7} &60.5\std{4.4} &60.7\std{6.7} &69.5\std{3.0} &62.4\std{5.0} \\
			DKGCCL
			&52.6\std{3.8} &50.3\std{4.7} &55.4\std{5.7} &70.6\std{3.7} &61.0\std{4.6}
			&61.3\std{3.1} &54.9\std{4.7} &56.6\std{5.2} &70.4\std{4.3} &63.2\std{6.3} \\
			\midrule
			GPF
			&56.2\std{5.3} &54.0\std{7.5} &55.9\std{5.8} &67.7\std{6.6} &55.7\std{6.1}
			&56.2\std{5.3} &53.5\std{5.3} &61.4\std{5.9} &64.1\std{5.2} &57.5\std{6.0} \\
			GraphPrompt+
			&52.2\std{7.8} &52.8\std{7.1} &55.8\std{6.2} &66.3\std{5.9} &61.1\std{5.4}
			&59.5\std{5.1} &51.2\std{5.9} &62.8\std{5.8} &65.7\std{4.6} &58.6\std{6.2} \\
			ProNoG
			&58.1\std{5.0} &55.5\std{7.6} &56.5\std{7.3} &74.2\std{5.9} &63.5\std{6.1}
			&61.1\std{5.3} &51.3\std{6.0} &\underline{64.5\std{6.1}} &66.1\std{5.1} &60.6\std{5.2} \\
			GCoT
			&\underline{64.6\std{4.2}} &59.7\std{4.3} &62.4\std{5.7} &81.6\std{3.5} &67.5\std{4.4}
			&\textbf{67.14\std{3.4}} &60.2\std{3.6} &63.3\std{7.7} &\underline{79.8\std{5.2}} &\underline{64.0\std{4.3}} \\
			MSGCoT
			&\textbf{65.2\std{2.7}} &\underline{60.4\std{7.6}} &62.3\std{9.2} &73.4\std{9.7} &65.1\std{10.8}
			&\underline{66.8\std{10.1}} &\underline{61.4\std{10.0}} &63.2\std{8.8} &70.6\std{7.4} &62.8\std{12.5} \\
			\midrule
			GCOPE
			&52.9\std{7.2} &55.9\std{6.3} &53.1\std{7.9} &68.8\std{6.6} &60.5\std{5.6}
			&57.3\std{4.8} &54.0\std{6.1} &62.6\std{4.9} &65.8\std{5.4} &58.2\std{4.7} \\
			MDGPT
			&59.5\std{4.5} &55.3\std{4.5} &56.3\std{6.8} &75.7\std{4.5} &64.4\std{4.1}
			&61.8\std{4.1} &55.4\std{6.3} &62.7\std{6.2} &67.1\std{3.7} &59.8\std{8.6} \\
			SAMGPT
			&59.1\std{6.9} &57.3\std{5.2} &55.3\std{6.8} &77.6\std{4.7} &\underline{67.6\std{7.6}}
			&64.0\std{2.9} &58.1\std{3.8} &61.5\std{6.3} &76.3\std{2.5} &63.0\std{6.4} \\
			MDGFM
			&61.5\std{3.5} &\underline{60.4\std{4.4}} &63.0\std{8.1} &81.1\std{2.3} &66.3\std{5.1}
			&64.8\std{2.8} &61.2\std{3.1} &63.6\std{4.5} &77.4\std{3.3} &63.8\std{6.7} \\
			BRIDGE
			&59.5\std{4.3} &60.0\std{4.8} &\underline{63.2\std{6.1}} &\underline{81.7\std{3.5}} &67.1\std{7.5}
			&62.7\std{3.5} &60.9\std{4.9} &64.2\std{5.0} &76.0\std{4.7} &62.2\std{8.3} \\
			MDGMIX
			&55.5\std{4.5} &55.6\std{5.5} &59.2\std{7.9} &70.9\std{12.2} &66.0\std{6.9}
			&61.5\std{5.9} &59.1\std{5.4} &60.1\std{7.5} &71.9\std{5.8} &61.2\std{8.4} \\
			\midrule
			\textbf{SEGPrompt}
			&63.4\std{4.5} &\textbf{61.6\std{4.0}} &\textbf{66.4\std{6.9}} &\textbf{83.9\std{4.5}} &\textbf{69.9\std{6.6}}
			&65.1\std{4.3} &\textbf{61.6\std{4.2}} &\textbf{65.7\std{6.1}} &\textbf{80.4\std{4.1}} &\textbf{64.5\std{9.1}} \\
			\bottomrule
		\end{tabular}
	}
	\caption{Cross-dataset transfer performance (mean accuracy $\pm$ standard deviation) under the five-shot setting. The best and runner-up available results are shown in \textbf{bold} and \underline{underline}, respectively.}
	\label{tab:five-shot-results}
\end{table*}

\noindent\textbf{Experimental Environment.}
We conduct all experiments using the following hardware and software configurations:
\begin{itemize}
	\item \textbf{Operating System:} Microsoft Windows 10.
	\item \textbf{CPU:} Intel Core i9-14900K CPU at 3.20 GHz with 192 GB of memory.
	\item \textbf{GPU:} NVIDIA RTX 6000 Ada Generation with 48 GB of memory.
	\item \textbf{Software:} CUDA 11.8, Python 3.11.5, PyTorch 2.0.1, and PyTorch Geometric 2.4.0.
\end{itemize}

\noindent\textbf{Hyperparameter Settings.}
For all baselines, we set the unified feature dimension to 50 and otherwise adopt the hyperparameter settings recommended in the original papers or official implementations to ensure their best performance. For SEGPrompt, the encoder at each level of the encoding tree is instantiated as a single linear layer, while the conditional network is implemented as a two-layer multilayer perceptron (MLP). We set the unified feature dimension $d$ to 50, the encoding-tree height $L$ to 3, the encoder hidden dimension to 256, the prompt coefficient $\lambda$ to 0.1, and the polynomial order $K$ to 10. For the large-scale Reddit, Ogbn-Arxiv, and Ogbn-Products graphs, we use METIS to partition each graph into 500 subgraphs. During pre-training, the learning rate and weight decay are fixed at 0.05 and $1\times10^{-7}$, respectively, and the model is trained for 150 epochs. During downstream adaptation, we tune the learning rate over $\{0.001, 0.005, 0.01, 0.05\}$ and the weight decay over $\{0, 5\times10^{-4}, 1\times10^{-5}, 5\times10^{-5}, 1\times10^{-6}, 5\times10^{-6}, 5\times10^{-7}, 1\times10^{-7}\}$, and train for 50 epochs. The selected dataset- and task-specific hyperparameters are reported in Table~\ref{tab:downstream-hyperparameters}.

\subsection{Additional Experimental Results}

\noindent\textbf{Additional Few-Shot Generalization Results.}
We complement the main one-shot evaluation with three views of few-shot generalization. Table~\ref{tab:five-shot-results} evaluates whether the advantage of SEGPrompt persists when five labeled instances per class are available for both node and graph classification. Table~\ref{tab:macro-results} further measures class-balanced transfer quality using Macro-F1 under the one- and five-shot settings. Finally, Figure~\ref{fig:shot-accuracy-analysis} traces the complete accuracy trajectory from 1 to 10 shots on Computers and Photo, allowing us to examine how different methods benefit from increasing supervision. The results demonstrate that:

\begin{figure*}[!t]
	\centering
	\subfigure[Computers]{
		\includegraphics[width=0.485\textwidth]{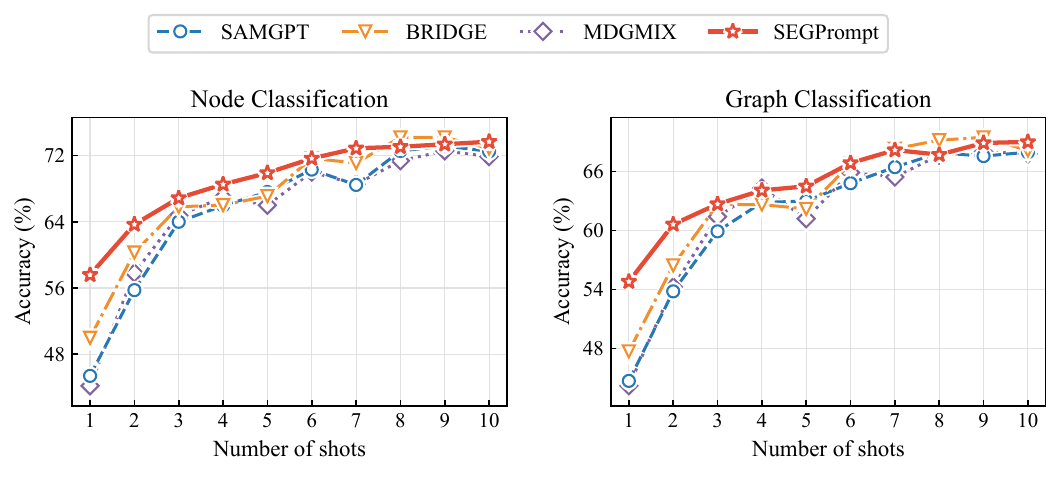}
		\label{fig:computers-shot-analysis}
	}
	\hfill
	\subfigure[Photo]{
		\includegraphics[width=0.485\textwidth]{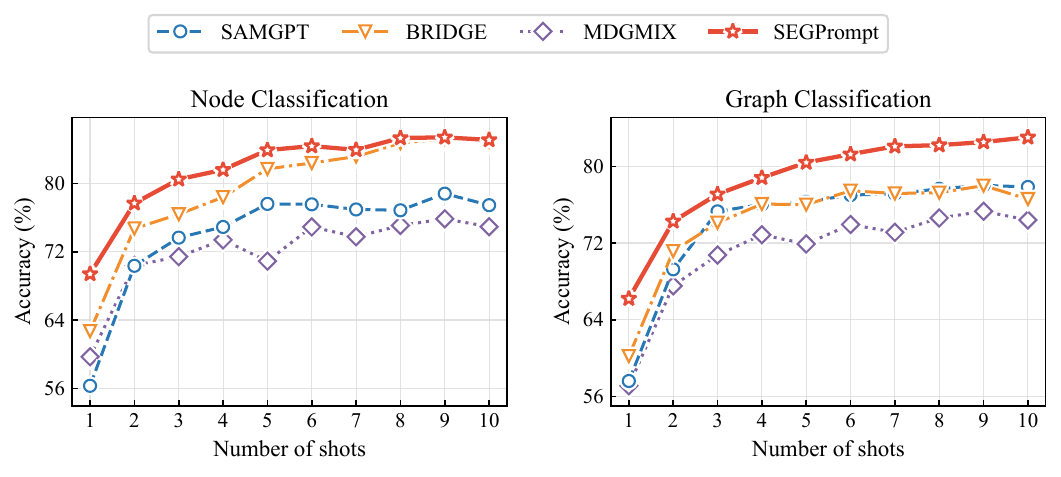}
		\label{fig:photo-shot-analysis}
	}
	\caption{Node and graph classification accuracy under the 1--10-shot settings on Computers and Photo.}
	\label{fig:shot-accuracy-analysis}
\end{figure*}

\begin{figure*}[!t]
	\centering
	\subfigure[Cora]{
		\includegraphics[width=0.48\textwidth]{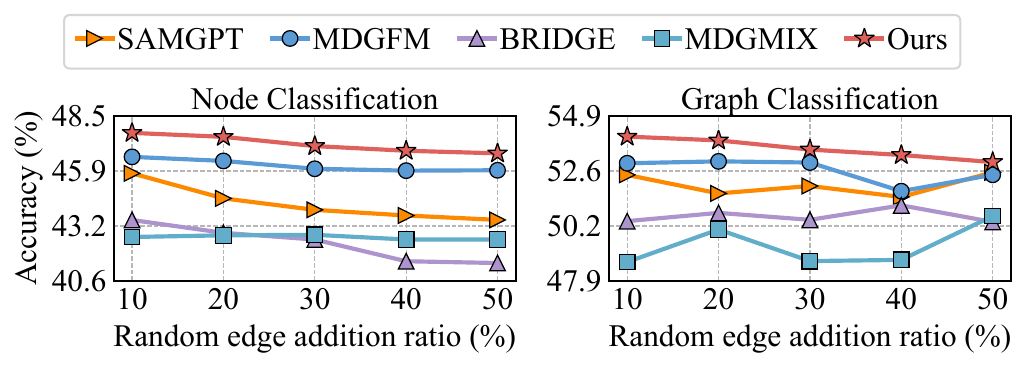}
		\label{fig:cora-edge-addition-robustness}
	}
	\hfill
	\subfigure[CiteSeer]{
		\includegraphics[width=0.48\textwidth]{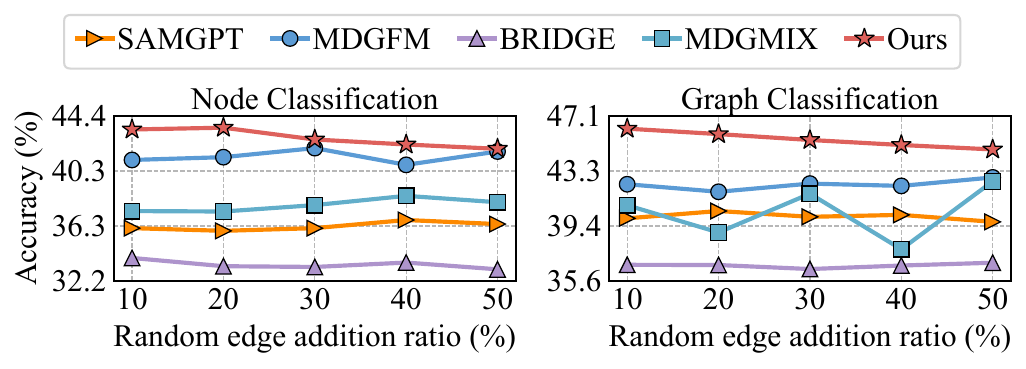}
		\label{fig:citeseer-edge-addition-robustness}
	}
	\\[0.5em]
	\subfigure[PubMed]{
		\includegraphics[width=0.48\textwidth]{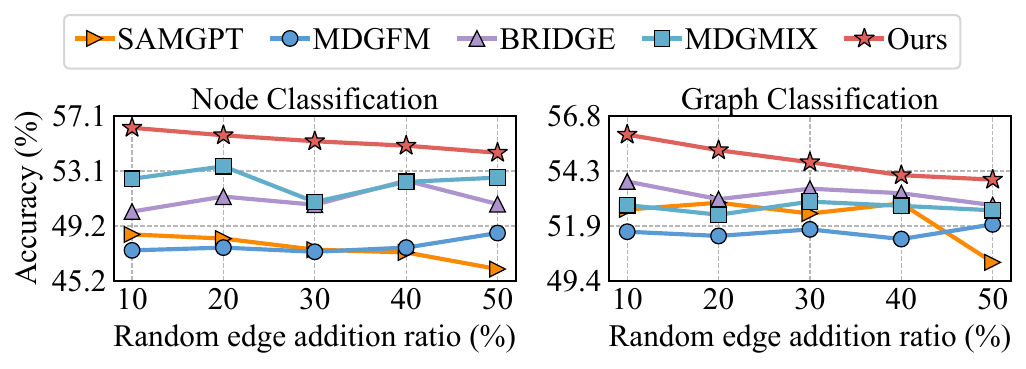}
		\label{fig:pubmed-edge-addition-robustness}
	}
	\hfill
	\subfigure[Computers]{
		\includegraphics[width=0.48\textwidth]{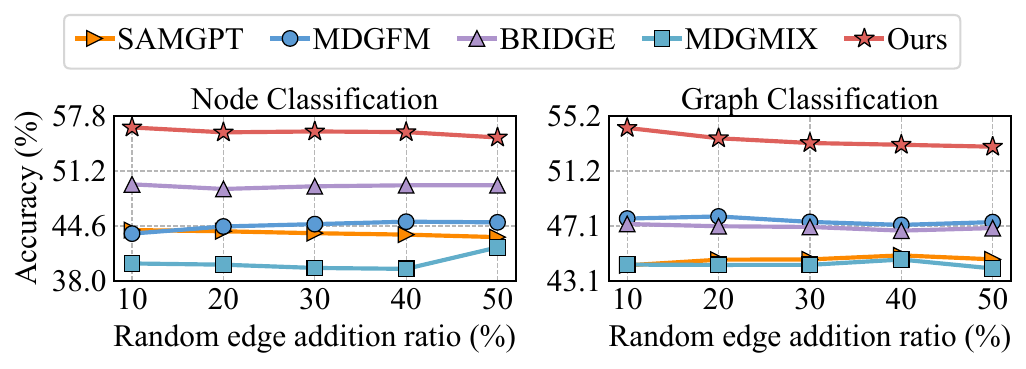}
		\label{fig:computers-edge-addition-robustness}
	}
	\caption{Robustness under random edge additions on four datasets. The perturbation ratio varies from 10\% to 50\%.}
	\label{fig:edge-addition-robustness}
\end{figure*}

({\romannumeral 1})~SEGPrompt achieves the best accuracy on four of the five target graphs for both node and graph classification in Table~\ref{tab:five-shot-results}. In particular, it surpasses the strongest competing result by up to 3.2 percentage points on node classification and remains competitive on Cora, showing that its generalization advantage persists when more labeled instances are available for downstream adaptation.

({\romannumeral 2})~As shown in Table~\ref{tab:macro-results}, SEGPrompt ranks first on all five datasets under both shot settings. Averaged across datasets, it improves Macro-F1 over the strongest baseline, MDGFM, by 5.72 and 2.22 percentage points in the one- and five-shot settings, respectively. The consistent gains in Macro-F1 indicate that the improvement is not concentrated in a small subset of classes.

({\romannumeral 3})~Figure~\ref{fig:shot-accuracy-analysis} shows that all methods improve rapidly as the number of labeled instances increases and gradually saturate after approximately 6--8 shots. SEGPrompt consistently performs best on Photo for both tasks and remains best or competitive across the full range on Computers. Its advantage is most pronounced in the extremely low-label regime: at one shot, it exceeds the strongest baseline by 5.9--7.6 percentage points across the four dataset--task combinations. This demonstrates that the transferred hierarchical knowledge provides effective task guidance when supervision is scarce, while remaining useful as more labels become available.

({\romannumeral 4})~The agreement among accuracy, Macro-F1, and the full shot trajectories confirms that SEGPrompt provides stable cross-dataset transfer rather than overfitting to a particular metric or label budget. This benefit arises from using entropy-minimized encoding trees to suppress redundant source structures and transferring the retained multi-scale knowledge through coarse-to-fine prompt refinement on the target graph.

\begin{table*}[t]
	\centering
	\resizebox{\textwidth}{!}{
		\begin{tabular}{l|cc|cc|cc|cc|cc|cc|cc|cc}
			\toprule
			Target
			& \multicolumn{4}{c|}{PubMed}
			& \multicolumn{4}{c|}{Photo}
			& \multicolumn{4}{c|}{Computers}
			& \multicolumn{4}{c}{Reddit} \\
			\midrule
			Shot
			& \multicolumn{2}{c|}{$m=1$} & \multicolumn{2}{c|}{$m=5$}
			& \multicolumn{2}{c|}{$m=1$} & \multicolumn{2}{c|}{$m=5$}
			& \multicolumn{2}{c|}{$m=1$} & \multicolumn{2}{c|}{$m=5$}
			& \multicolumn{2}{c|}{$m=1$} & \multicolumn{2}{c}{$m=5$} \\
			\midrule
			\textbf{SEGPrompt}
			& \textbf{56.5\std{12.5}} & $\Delta$ & \textbf{65.7\std{6.1}} & $\Delta$
			& \textbf{66.2\std{10.3}} & $\Delta$ & \textbf{80.4\std{4.1}} & $\Delta$
			& \textbf{54.8\std{11.4}} & $\Delta$ & \textbf{64.5\std{9.1}} & $\Delta$
			& \textbf{77.4\std{4.3}} & $\Delta$ & \textbf{85.2\std{1.1}} & $\Delta$ \\
			- (w/o $\mathbf{t}_{D}$)
			& 53.1\std{8.2} & \underline{6.0} & 64.2\std{7.3} & 2.3
			& 65.6\std{10.3} & \underline{0.9} & 79.4\std{5.9} & \underline{1.2}
			& 53.2\std{11.0} & \underline{2.9} & 63.8\std{6.7} & 1.1
			& 76.5\std{4.0} & \underline{1.2} & 84.8\std{0.5} & \underline{0.5} \\
			- (w/o $\mathbf{t}^{l}$)
			& 54.0\std{12.5} & 4.4 & 62.7\std{6.1} & \underline{4.6}
			& 66.2\std{10.3} & 0.0 & 80.4\std{4.7} & 0.0
			& 54.5\std{11.4} & 0.5 & 63.7\std{8.9} & \underline{1.2}
			& 76.7\std{4.2} & 0.9 & 84.5\std{1.3} & \textbf{0.8} \\
			- (w/o $\mathbf{P}^{l}$)
			& 52.7\std{8.8} & \textbf{6.7} & 60.3\std{6.9} & \textbf{8.2}
			& 64.0\std{9.1} & \textbf{3.3} & 73.8\std{5.6} & \textbf{8.2}
			& 51.5\std{11.4} & \textbf{6.0} & 63.0\std{8.6} & \textbf{2.3}
			& 75.7\std{4.6} & \textbf{2.2} & 84.8\std{0.7} & \underline{0.5} \\
			\bottomrule
	\end{tabular}}
	\caption{Accuracy (\%) with relative decrease ($\Delta\%$) of ablation on few-shot graph classification. The complete-model accuracies and the largest relative decrease in each setting are shown in \textbf{bold}, while the second-largest decrease is \underline{underlined}.}
	\label{tab:ablation-graph}
\end{table*}

\begin{table}[t]
	\centering
	\resizebox{\columnwidth}{!}{
		\begin{tabular}{l|ccccc}
			\toprule
			Methods & \multicolumn{5}{c}{Node Classification} \\
			\cmidrule(lr){2-6}
			& Cora & CiteSeer & PubMed & Photo & Computers \\
			\midrule
			\multicolumn{6}{c}{\textbf{1-shot}} \\
			\midrule
			SAMGPT
			&43.7\std{8.5} &31.8\std{7.0} &40.1\std{12.9} &55.7\std{10.2} &43.7\std{8.9} \\
			MDGFM
			&\underline{46.0\std{7.5}} &\underline{37.3\std{7.8}} &46.1\std{9.9} &\underline{64.3\std{8.8}} &44.4\std{6.6} \\
			BRIDGE
			&40.3\std{6.8} &33.2\std{7.7} &46.9\std{8.9} &61.4\std{10.7} &\underline{49.2\std{8.2}} \\
			MDGMIX
			&38.8\std{8.2} &34.3\std{8.0} &\underline{50.8\std{9.0}} &57.8\std{9.5} &41.1\std{11.7} \\
			\textbf{SEGPrompt}
			&\textbf{46.2\std{7.8}} &\textbf{40.7\std{9.0}} &\textbf{55.4\std{12.6}} &\textbf{68.1\std{9.7}} &\textbf{56.3\std{7.6}} \\
			\midrule
			\multicolumn{6}{c}{\textbf{5-shot}} \\
			\midrule
			SAMGPT
			&58.7\std{7.2} &55.0\std{5.0} &54.3\std{7.7} &75.8\std{4.9} &\underline{67.0\std{7.8}} \\
			MDGFM
			&\underline{60.5\std{3.3}} &\underline{58.1\std{4.1}} &62.1\std{7.5} &\underline{80.6\std{2.2}} &64.2\std{3.0} \\
			BRIDGE
			&58.2\std{3.7} &56.8\std{4.7} &\underline{62.2\std{6.2}} &79.4\std{3.0} &65.6\std{3.2} \\
			MDGMIX
			&53.4\std{5.2} &52.1\std{5.0} &58.8\std{8.5} &69.0\std{12.7} &65.4\std{4.6} \\
			\textbf{SEGPrompt}
			&\textbf{62.2\std{4.1}} &\textbf{59.0\std{3.9}} &\textbf{64.5\std{6.6}} &\textbf{82.1\std{3.7}} &\textbf{68.8\std{3.5}} \\
			\bottomrule
		\end{tabular}
	}
	\caption{Cross-dataset node classification transfer performance (mean Macro-F1 $\pm$ standard deviation) under the 1- and 5-shot settings. The best and runner-up results for each shot are shown in \textbf{bold} and \underline{underline}, respectively.}
	\label{tab:macro-results}
\end{table}

\noindent\textbf{Robustness under Random Edge Additions.}
We further evaluate robustness by randomly injecting false edges at ratios ranging from 10\% to 50\% of the original edge count. Figure~\ref{fig:edge-addition-robustness} reports the results on Cora, CiteSeer, PubMed, and Computers. The results demonstrate that:

({\romannumeral 1})~SEGPrompt consistently achieves the highest node classification accuracy across all four datasets and every perturbation ratio. Even when the number of injected edges reaches 50\% of the original graph, SEGPrompt retains its advantage over all baselines, confirming reliable transfer under severe structural corruption.

({\romannumeral 2})~The performance of SEGPrompt degrades only gradually as the perturbation becomes stronger. Its accuracy remains nearly unchanged on Cora and decreases moderately on CiteSeer and PubMed; although the decline is more visible on Computers, SEGPrompt still preserves a clear margin over the competing methods. This indicates that the robustness benefit generalizes across graphs with different structural characteristics.

({\romannumeral 3})~In contrast, the baselines either remain at substantially lower accuracy or exhibit irregular fluctuations, particularly in the graph classification panels, suggesting greater sensitivity to corrupted topology. Methods that directly aggregate or align graph structures may treat false edges as transferable patterns. SEGPrompt mitigates this issue by constructing entropy-minimized encoding trees that suppress redundant connections and by transferring structural knowledge through hierarchy-preserving prompts, thereby limiting the propagation of perturbation-induced noise.

\noindent\textbf{Prompt Ablation on Graph Classification.}
We extend the prompt-component evaluation to few-shot graph classification by separately removing the domain prompts $\mathbf{t}_{D}$, hierarchical prompts $\mathbf{t}^{l}$, and coarse-to-fine node-specific prompts $\mathbf{P}^{l}$. Table~\ref{tab:ablation-graph} reports the accuracy under the one- and five-shot settings, together with the relative decrease $\Delta=(\mathrm{Acc}_{\mathrm{full}}-\mathrm{Acc}_{\mathrm{ablated}})/\mathrm{Acc}_{\mathrm{full}}\times100\%$.

\begin{table}[!t]
	\centering
	\resizebox{\columnwidth}{!}{
		\begin{tabular}{l|ccccc}
			\toprule
			Methods & \multicolumn{5}{c}{Node Classification} \\
			\cmidrule(lr){2-6}
			& Cora & CiteSeer & PubMed & Photo & Computers \\
			\midrule
			METIS &45.8\std{8.9} &42.2\std{11.4} &56.4\std{12.1} &67.9\std{10.4} & 55.8\std{10.9} \\
			Louvain &46.5\std{9.5} &43.0\std{10.7} &56.9\std{11.8} &67.2\std{11.0} & 56.3\std{11.7} \\
			\textbf{SEGPrompt}
			&\textbf{48.1\std{9.2}} &\textbf{44.3\std{10.5}} &\textbf{57.4\std{11.1}} &\textbf{69.4\std{10.2}} &\textbf{57.6\std{11.5}} \\
			\bottomrule
		\end{tabular}
	}
	\caption{Comparison of one-shot node classification accuracy using different graph partitioning strategies.}
	\label{tab:partitioning-strategy-results}
\end{table}

The results demonstrate that:
({\romannumeral 1})~The complete SEGPrompt model achieves the highest or tied-highest accuracy across all eight settings. Removing $\mathbf{t}_{D}$ or $\mathbf{P}^{l}$ reduces performance in every setting, while removing $\mathbf{t}^{l}$ causes degradation in six settings and matches the complete model on Photo at the displayed precision, supporting the contribution of all three prompting components to graph-level transfer.
({\romannumeral 2})~Removing the coarse-to-fine node-specific prompts $\mathbf{P}^{l}$ causes the largest average relative decrease of 4.69\% and produces the greatest degradation in seven out of eight settings. In particular, the relative decrease reaches 8.2\% on both PubMed and Photo under the five-shot setting, highlighting the importance of progressively refining target representations with structural context inherited from coarser levels.
({\romannumeral 3})~Removing the domain prompts $\mathbf{t}_{D}$ yields an average decrease of 2.01\%, with the largest reduction of 6.0\% on PubMed under the one-shot setting, indicating that domain-specific knowledge is particularly helpful when downstream supervision is scarce. Removing the hierarchical prompts $\mathbf{t}^{l}$ produces a smaller average decrease of 1.56\% and has no visible effect on Photo, suggesting that their contribution to graph classification is more dataset dependent.

\noindent\textbf{Ablation on Encoding-Tree Construction.}
We investigate whether the effectiveness of SEGPrompt stems specifically from its structural-entropy-based encoding tree or can be reproduced using conventional graph partitions. We replace the original partitioning strategy with METIS and Louvain while keeping the remaining prompt-learning and downstream adaptation pipeline unchanged. The one-shot node classification results are reported in Table~\ref{tab:partitioning-strategy-results}. The results demonstrate that:

({\romannumeral 1})~The original SEGPrompt achieves the highest mean accuracy on all five datasets. Compared with the stronger alternative partition in each dataset, it yields improvements of 0.5--1.6 percentage points, with an average margin of 1.24 percentage points. When compared with each strategy separately, SEGPrompt improves over Louvain and METIS by 1.38 and 1.74 percentage points on average, respectively. Although the one-shot results exhibit relatively large variance, the consistent direction of the mean gains across all datasets supports the effectiveness of the proposed construction.

({\romannumeral 2})~Neither METIS nor Louvain is uniformly superior: Louvain performs better on four datasets, whereas METIS is more effective on Photo. This suggests that a fixed flat-partitioning objective may not reliably preserve transferable structures across graphs with heterogeneous topology.

({\romannumeral 3})~Since the remaining prompt-learning and adaptation pipeline is unchanged, the consistent advantage isolates the benefit of the encoding-tree construction. Unlike the flat partitions obtained by optimizing cut quality or modularity, structural-entropy minimization organizes communities into a hierarchy that reduces structural uncertainty at multiple resolutions. This hierarchy supplies explicit coarse-to-fine correspondences for prompt transfer, and the results support its advantage over using a conventional graph partition merely as a coarsening operator.

\begin{figure*}[!t]
	\centering
	\includegraphics[width=0.8\textwidth]{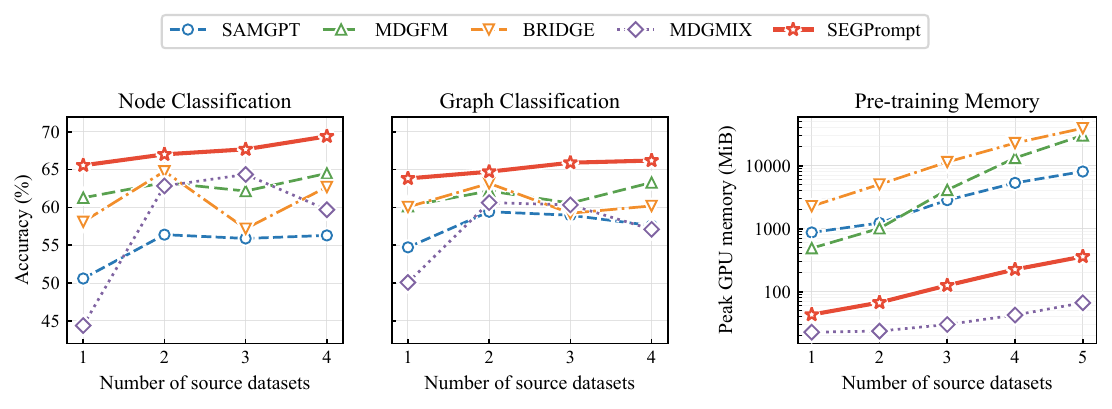}
	\caption{Scalability with respect to the number of source datasets. The left and middle panels report one-shot node and graph classification accuracy on Photo, respectively. The right panel reports peak GPU memory during pre-training on Reddit using a logarithmic vertical axis.}
	\label{fig:source-dataset-scalability-analysis}
\end{figure*}

\noindent\textbf{Impacts of the Number of Source Datasets.}
We examine how the amount of source-domain supervision affects cross-dataset transfer by varying the number of source datasets used for pre-training from one to four, with Photo fixed as the unseen target graph. Figure~\ref{fig:source-dataset-scalability-analysis} reports one-shot node and graph classification accuracy. The results demonstrate that:

({\romannumeral 1})~SEGPrompt consistently achieves the highest accuracy for both tasks under every source-dataset count. More importantly, its performance improves steadily as additional source datasets are introduced, yielding gains of approximately four percentage points for node classification and two percentage points for graph classification from one to four sources. This shows that SEGPrompt can effectively convert increased source diversity into transferable knowledge.

({\romannumeral 2})~The baselines do not exhibit the same monotonic trend. BRIDGE and MDGMIX fluctuate substantially as the source set grows, while SAMGPT and MDGFM obtain only limited or inconsistent improvements. In particular, adding a source dataset can even reduce their accuracy, revealing the risk of negative transfer when heterogeneous source structures are directly aligned or aggregated.

({\romannumeral 3})~SEGPrompt alleviates this issue by representing each source graph with an entropy-minimized encoding tree and retaining domain-specific prompts during pre-training. The encoding trees suppress redundant topology before cross-domain aggregation, while the learned source-prompt coefficients allow downstream adaptation to emphasize source knowledge relevant to the target graph. Consequently, additional sources provide complementary multi-scale patterns rather than accumulating incompatible structural noise.

\noindent\textbf{Pre-training Memory Scalability.}
We further evaluate the memory scalability of multi-domain pre-training by increasing the number of source datasets from one to five and measuring the peak GPU memory on Reddit. Figure~\ref{fig:source-dataset-scalability-analysis} presents the results on a logarithmic scale. The results demonstrate that:

({\romannumeral 1})~The memory consumption of all methods increases as more source datasets are incorporated, but their growth rates differ substantially. SAMGPT, MDGFM, and BRIDGE rise rapidly from hundreds or thousands of MiB to approximately 8, 27, and 39~GiB, respectively, when all five sources are used. Such growth may become a practical bottleneck as the number of source domains continues to increase.

({\romannumeral 2})~In contrast, SEGPrompt requires only about 0.4~GiB with five source datasets, which is more than one order of magnitude lower than SAMGPT and nearly two orders of magnitude lower than MDGFM and BRIDGE. This advantage arises because SEGPrompt organizes each source graph into a compact entropy-minimized encoding tree and learns lightweight domain- and level-specific prompts, avoiding the need to retain or jointly process large amounts of redundant source structure during pre-training.

({\romannumeral 3})~MDGMIX achieves the lowest memory consumption, but the preceding accuracy results show that its aggressive source compression does not yield the same transfer performance as SEGPrompt. Taken together with Figure~\ref{fig:source-dataset-scalability-analysis}, SEGPrompt provides a more favorable effectiveness--memory trade-off: it steadily benefits from additional source datasets while keeping the peak memory below 0.5~GiB. These results support its scalability to multi-source pre-training under limited GPU memory.

\begin{figure*}[!t]
	\centering
	\includegraphics[width=0.7\textwidth]{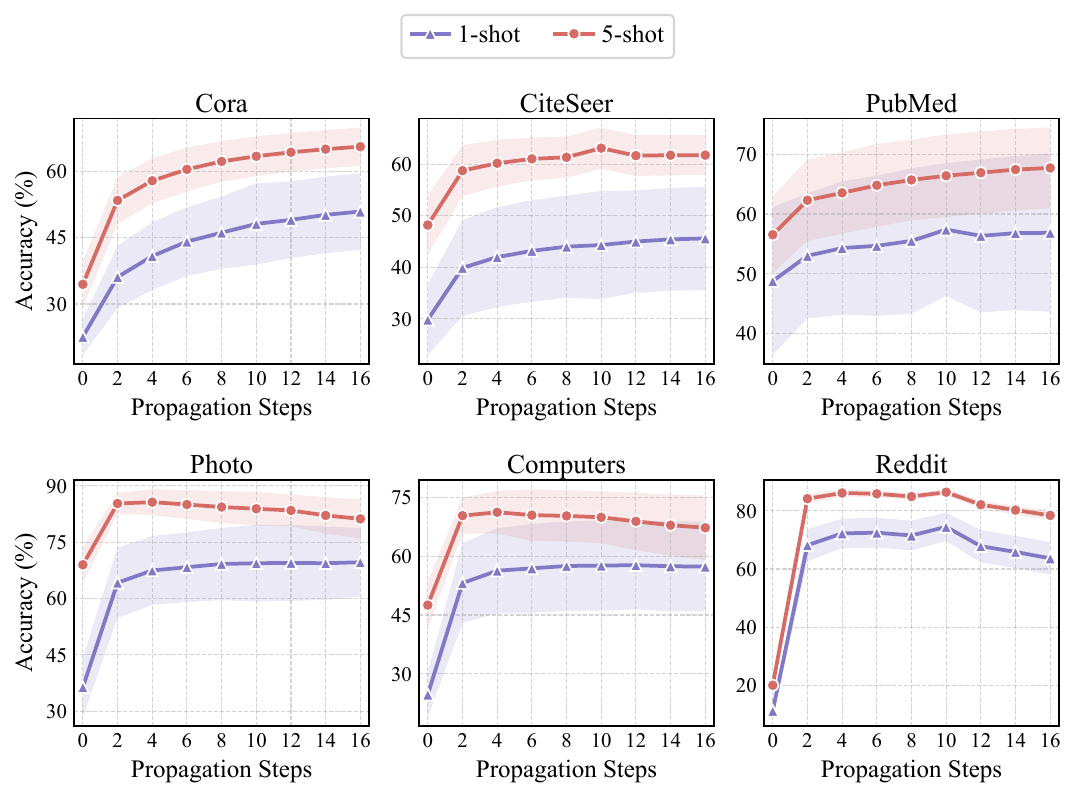}
	\caption{Sensitivity of node classification accuracy to the number of propagation steps under the 1-shot and 5-shot settings. Solid lines report mean accuracy, and shaded regions indicate the corresponding standard deviation.}
	\label{fig:propagation-num-analysis}
\end{figure*}

\begin{figure*}[!t]
	\centering
	\includegraphics[width=0.75\textwidth]{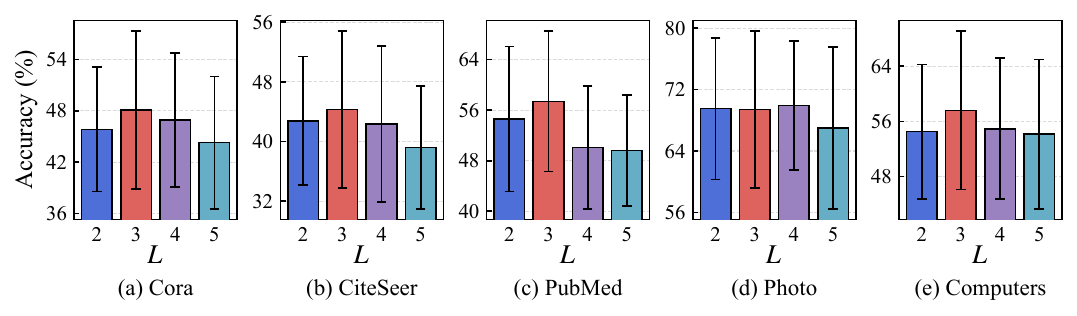}
	\caption{Sensitivity of one-shot node classification accuracy to the encoding-tree height $L$. Bars report mean accuracy, and error bars indicate the corresponding standard deviation.}
	\label{fig:tree-height-analysis}
\end{figure*}

\noindent\textbf{Impacts of Propagation Steps.}
We investigate the sensitivity of SEGPrompt to the number of propagation steps $K$ by varying it from 0 to 16. Figure~\ref{fig:propagation-num-analysis} reports the node classification accuracy under both one- and five-shot settings. The results demonstrate that:

({\romannumeral 1})~Introducing neighborhood propagation consistently improves performance across all six datasets and both shot settings, with $K=0$ yielding the lowest accuracy in every case. The particularly large gains obtained within the first few steps confirm that incorporating multi-hop target context is essential for refining the transferred prompts.

({\romannumeral 2})~The performance generally improves rapidly with a small $K$ and then either saturates or declines mildly. Cora, CiteSeer, and PubMed benefit from broader propagation ranges, whereas Photo and Computers reach their best performance with fewer steps; Reddit also favors a moderate propagation depth. These different trends reflect the varying effective structural scales of the target graphs.

({\romannumeral 3})~Excessive propagation provides diminishing or negative returns because distant, task-irrelevant information may be mixed into the node representations and weaken local class distinctions. Nevertheless, the trends remain highly consistent between the one- and five-shot settings, indicating that the effect is primarily governed by graph structure rather than the label budget. Overall, $K=10$ lies near the peak or within the stable region on most datasets, providing a robust shared choice without dataset-specific tuning.

\noindent\textbf{Impacts of Encoding-Tree Height.}
We analyze the influence of the encoding-tree height $L$ by varying it from 2 to 5. Figure~\ref{fig:tree-height-analysis} reports the one-shot node classification results on five target datasets. The results demonstrate that:

({\romannumeral 1})~Setting $L=3$ achieves the highest mean accuracy on Cora, CiteSeer, PubMed, and Computers, while remaining close to the best result on Photo. This consistent performance indicates that a three-level encoding tree provides a suitable hierarchy for transferring structural knowledge across graphs with different topologies.

({\romannumeral 2})~A shallow tree with $L=2$ cannot fully expose coarse community context, whereas further increasing the height generally fails to provide additional benefits and causes clear degradation on CiteSeer and PubMed. Excessively deep hierarchies may over-compress fine-grained structural patterns into high-level communities, introducing overly global information that is less relevant to node-level prediction.

({\romannumeral 3})~Photo attains a slightly higher mean accuracy at $L=4$, suggesting that the optimal hierarchy can vary with the structural scale of the target graph. Nevertheless, $L=3$ offers the most reliable overall performance and avoids the additional construction and prompt-propagation cost of deeper trees. We therefore adopt $L=3$ as a robust shared setting in all experiments.

\begin{figure*}[!t]
	\centering
	\includegraphics[width=0.82\textwidth]{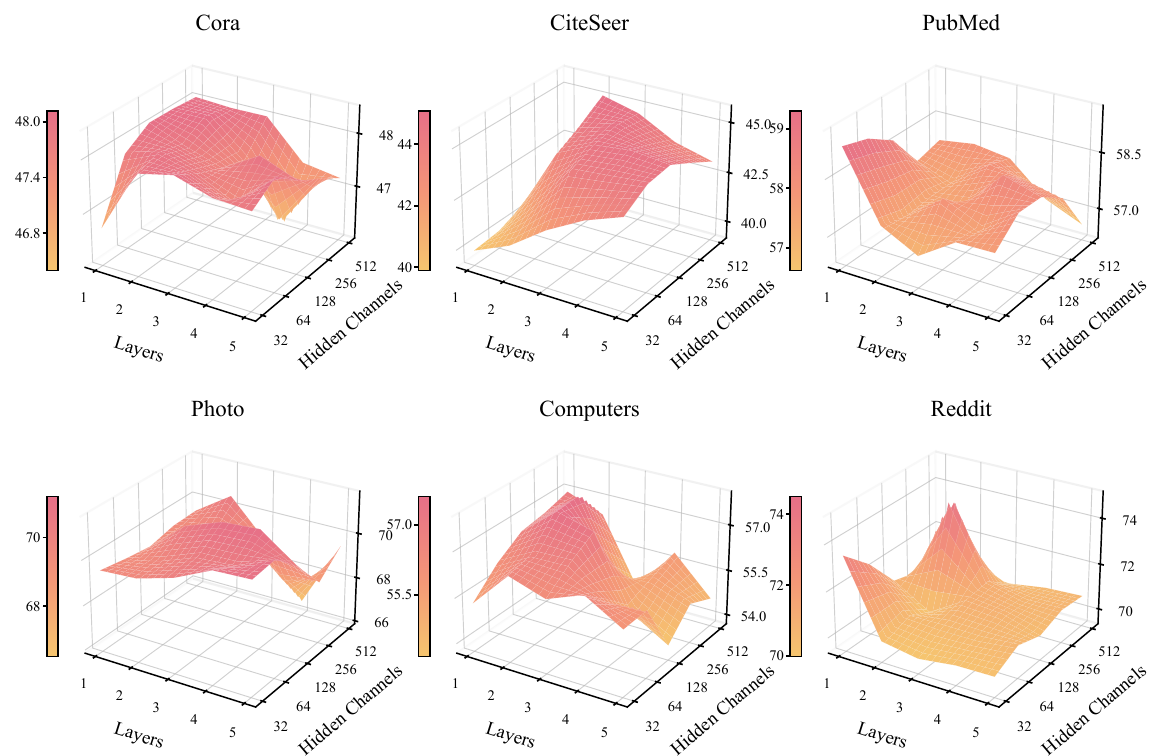}
	\caption{Joint sensitivity of one-shot node classification accuracy to the number of layers and hidden-channel dimension. Surface height and color both indicate mean accuracy.}
	\label{fig:condition-surface-analysis}
\end{figure*}

\noindent\textbf{Joint Sensitivity to Conditional-Network Depth and Width.}
We jointly vary the number of layers in $\mathrm{CondNet}(\cdot)$ from 1 to 5 and its hidden-channel dimension over $\{32,64,128,256,512\}$. Figure~\ref{fig:condition-surface-analysis} reports one-shot node classification accuracy for all 25 configurations on six datasets. The results demonstrate that:

({\romannumeral 1})~There is no single dataset-wise optimal architecture. The best configurations range from a shallow and narrow network on PubMed and Reddit (1 layer and 32 channels) to a deeper network on Photo (4 layers and 128 channels), while CiteSeer favors 2 layers and 512 channels. This variation indicates that the required conditioning capacity depends on the structural complexity of the target graph.

({\romannumeral 2})~Performance remains stable over a broad region of moderate model capacity. Across all 25 configurations, the maximum accuracy variation is only 1.72 percentage points on Cora and remains below 3.50 points on PubMed, Computers, and Reddit. Moreover, when one shared configuration is used for all datasets, the adopted 2-layer, 256-channel network is within 0.19 percentage points on average of the best shared configuration, demonstrating that SEGPrompt does not rely on precise architecture tuning.

({\romannumeral 3})~Increasing depth or width does not monotonically improve performance. Very wide or deep networks degrade on several datasets, most visibly on PubMed and Photo, whereas an under-parameterized network performs poorly on CiteSeer. Since $\mathrm{CondNet}(\cdot)$ generates node-specific prompts from limited downstream labels, insufficient capacity may fail to capture structural dependencies, while excessive capacity may overfit target-specific variations. A moderate architecture therefore provides a favorable balance between expressiveness, generalization, and adaptation cost.

\begin{figure}[!t]
	\centering
	\subfigure[PCA]{
		\includegraphics[width=0.45\columnwidth]{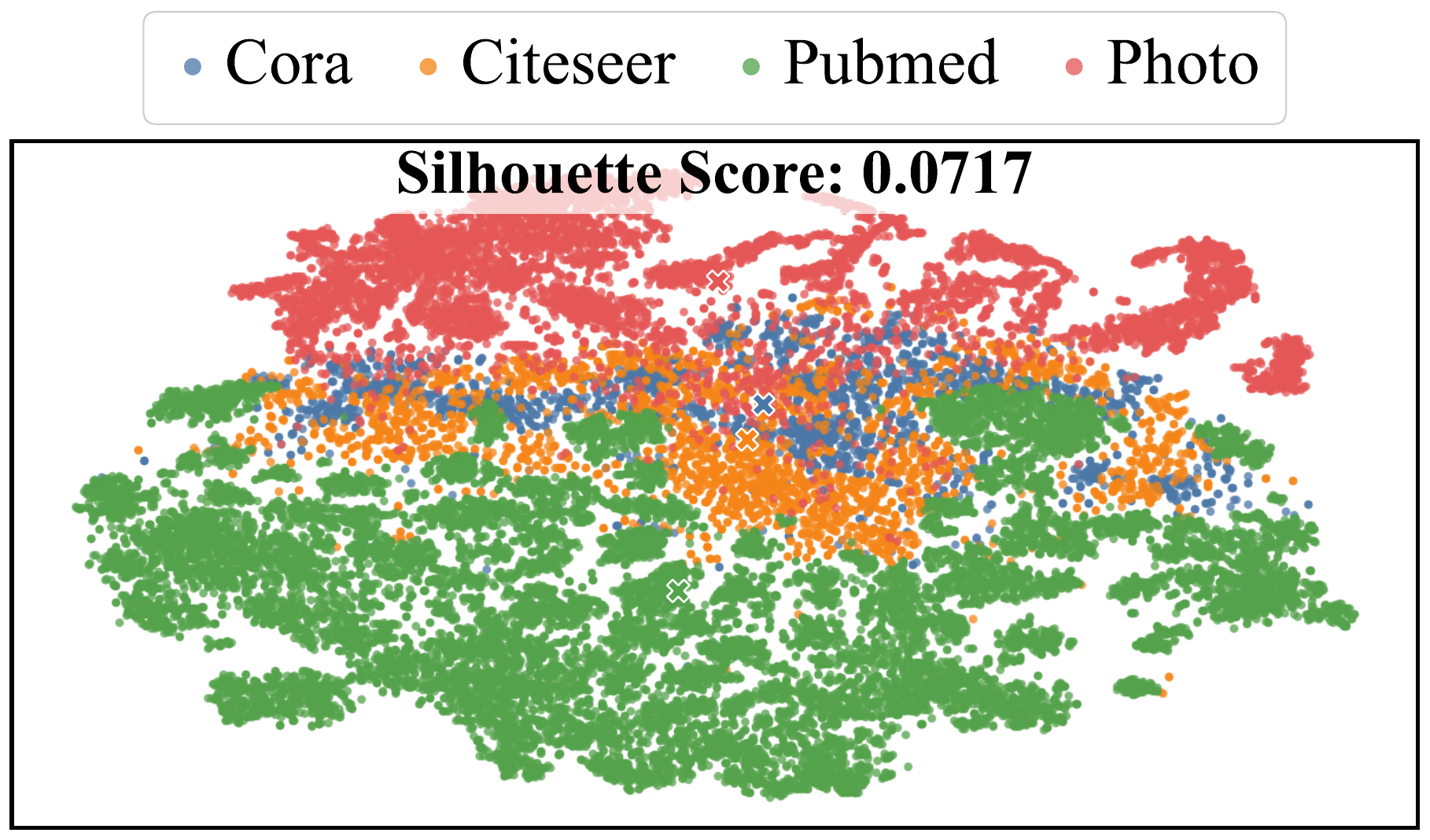}
	}
	\hfill
	\subfigure[SAMGPT]{
		\includegraphics[width=0.45\columnwidth]{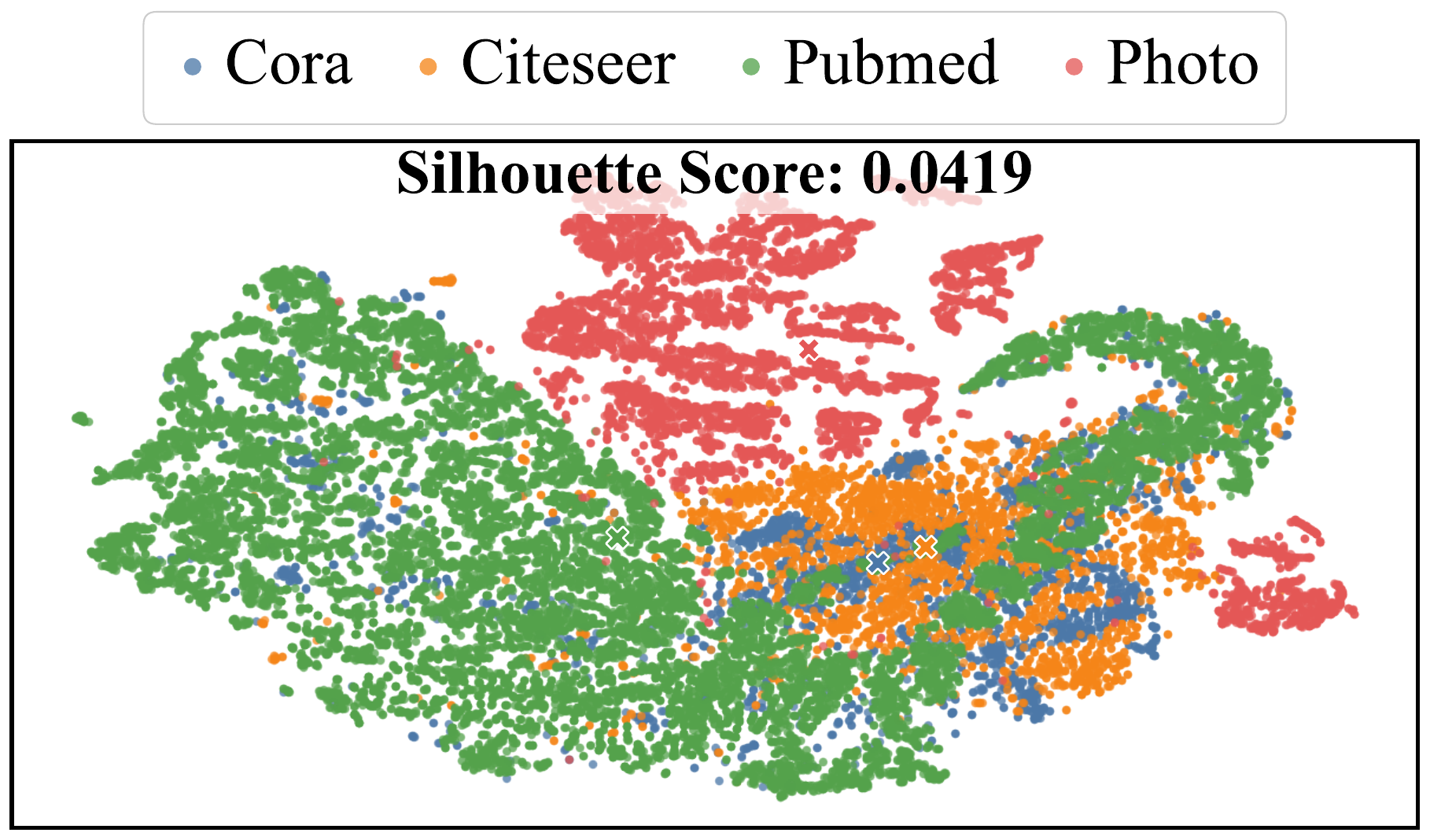}
	}
	\par\medskip
	\subfigure[MDGMIX]{
		\includegraphics[width=0.45\columnwidth]{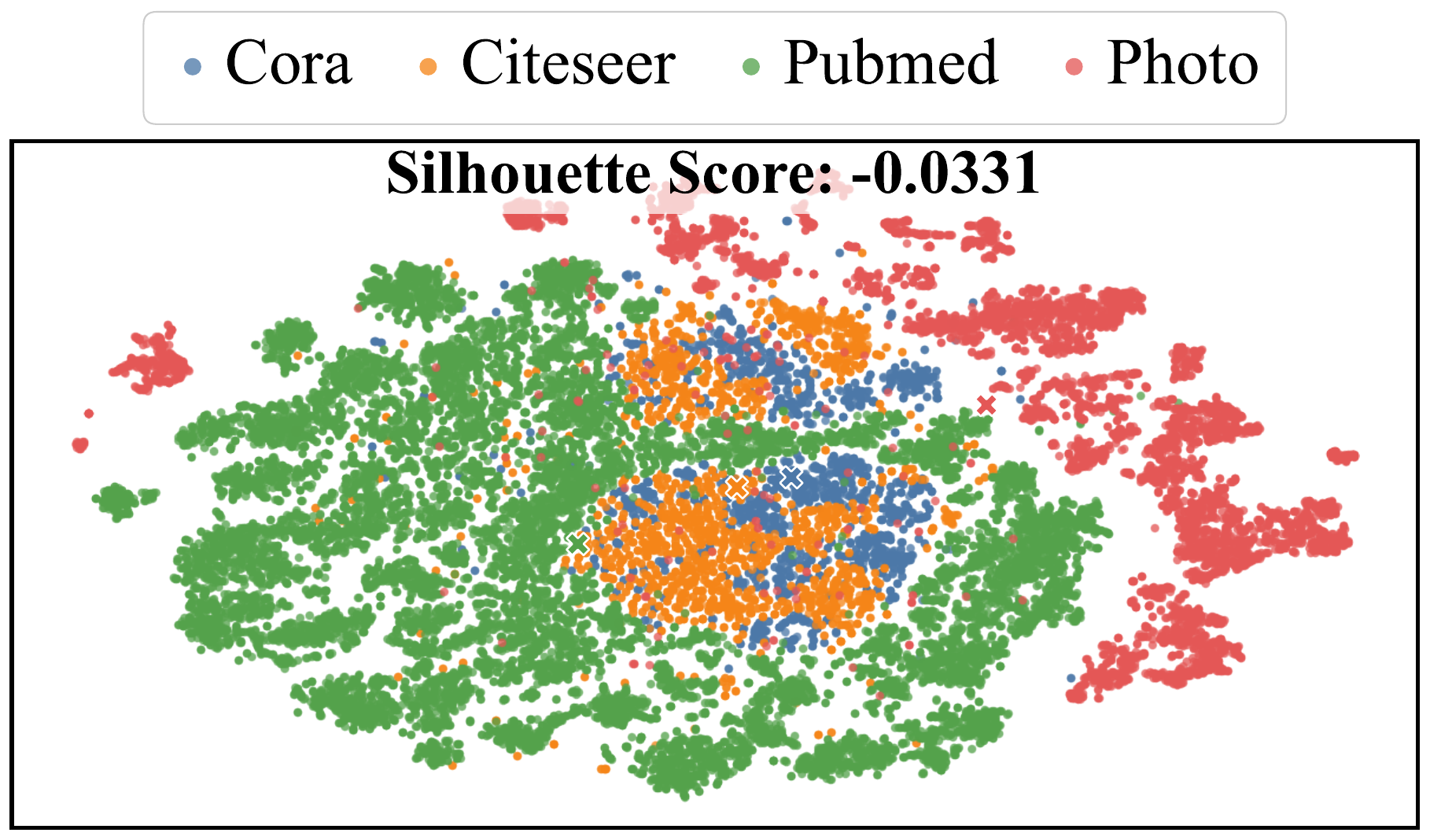}
	}
	\hfill
	\subfigure[SEGPrompt]{
		\includegraphics[width=0.45\columnwidth]{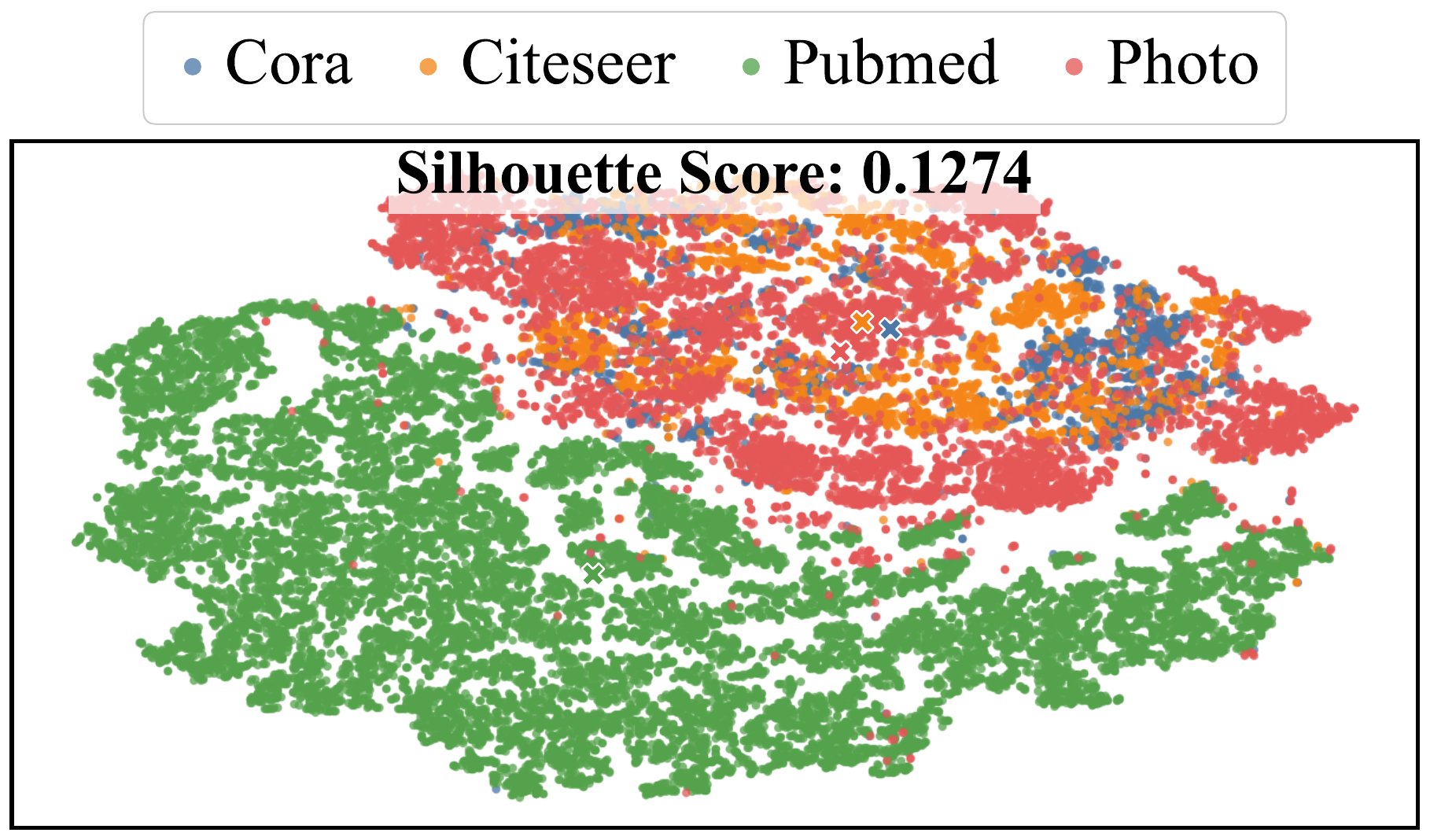}
	}
	\caption{t-SNE visualization of source-domain representations with Computers as the target dataset. Colors denote the four source datasets, and the Silhouette Score in each panel is computed using source-dataset labels.}
	\label{fig:computers-tsne}
\end{figure}

\noindent\textbf{Visualization of Source-Domain Representations.}
We use t-SNE to visualize 33,402 source-domain representations learned from Cora, CiteSeer, PubMed, and Photo when Computers is held out as the target dataset. We further compute the Silhouette Score using source-dataset labels to quantify domain-wise organization, where a higher value indicates greater within-domain compactness relative to cross-domain separation. Figure~\ref{fig:computers-tsne} compares the PCA-aligned features with the representations learned by SAMGPT, MDGMIX, and SEGPrompt. The results demonstrate that:

({\romannumeral 1})~SEGPrompt achieves the highest Silhouette Score of 0.1274, exceeding PCA, SAMGPT, and MDGMIX by 0.0557, 0.0855, and 0.1605, respectively. In contrast, MDGMIX obtains a negative score of $-0.0331$, indicating that many representations are closer to samples from other source datasets than to those from their own dataset.

({\romannumeral 2})~The PCA, SAMGPT, and MDGMIX spaces exhibit substantial overlap between Cora and CiteSeer, together with varying degrees of entanglement with PubMed. SEGPrompt produces a more clearly organized representation space: PubMed and Photo form visually coherent domain-wise regions, while Cora and CiteSeer retain partial overlap rather than being forced into completely isolated clusters.

({\romannumeral 3})~This combination of clearer domain-wise organization and remaining cross-domain overlap is consistent with the design of SEGPrompt. The domain prompts preserve source-specific structural variations, whereas the shared hierarchical prompts allow reusable multi-scale patterns to occupy neighboring regions of the representation space. The visualization therefore provides qualitative evidence that SEGPrompt organizes heterogeneous source knowledge without indiscriminately mixing domain-specific structures before transfer to the unseen target graph.

\section{Related Work}

\subsection{Graph Prompt Learning}
Graph Prompt Learning (GPL) leverages lightweight prompts to adapt pre-trained graph encoders. Existing methods can be categorized based on whether prompts interact with the encoder in a single pass or across multiple layers and reasoning states.

\textit{({\romannumeral 1}) Single-step methods.}
GPPT reformulates node classification as edge prediction by pairing each node with candidate label tokens, thereby reusing the representations learned by edge-prediction encoders~\cite{gppt}.
GPF injects a universal learnable vector into input node features, allowing GNNs trained under diverse pre-training objectives to be prompted uniformly~\cite{gpf}.
ProNoG generates node-specific prompts by modeling complex homophilic and heterophilic patterns through a conditional network, facilitating adaptation to non-homophilic downstream graphs~\cite{pronog}.

\textit{({\romannumeral 2}) Multi-step methods.}
GraphPrompt+ inserts distinct prompt vectors into each layer of the encoder, leveraging layer-wise representations while maintaining a unified task template across pre-training and downstream adaptation~\cite{graphprompt+}.
GCoT performs iterative prompt-based reasoning, aggregating hidden states into intermediate thoughts and generating node-specific prompts conditioned on the current reasoning states~\cite{gcot}.
MSGCOT constructs a hierarchical prompt basis via a low-rank graph coarsener, dynamically integrating multi-scale structural information into a progressive coarse-to-fine reasoning chain~\cite{msgcot}.

While these strategies enhance task alignment and iterative reasoning, their prompt states remain conditioned on structural carriers, lacking a unified principle to suppress topology redundancy prior to transfer.

\subsection{Multi-Domain Graph Pre-Training}

Graph Foundation Models (GFMs) establish multi-domain graph pre-training by integrating source graphs with heterogeneous features and topological structures. Existing methods can be categorized based on the underlying mechanism for constructing transferable cross-domain spaces.

\textit{({\romannumeral 1}) Alignment-based methods.}
ALL-IN maps heterogeneous features into a shared random space and derives covariance-based node representations invariant to feature permutations and orthogonal transformations~\cite{all-in}.
MDGPT aligns feature dimensions via Singular Value Decomposition (SVD), incorporates domain tokens during multi-domain pre-training, and combines unifying and source-mixing prompts for target domain adaptation~\cite{mdgpt}.
BRIDGE learns domain-invariant feature aligners and employs a lightweight Mixture-of-Experts (MoE) prompt initializer to select transferable source knowledge under optimizable generalization bound constraints~\cite{bridge}.
SAMGPT injects structural tokens into GNN layers to harmonize cross-domain aggregation, subsequently transferring shared and domain-specific structural knowledge through holistic and specific prompts~\cite{samgpt}.
MDGFM jointly aligns semantic features and topology by balancing feature propagation, refining noisy edges, and transferring shared and domain-specific knowledge via dual-stream prompts~\cite{mdgfm}.

\textit{({\romannumeral 2}) Augmentation- and composition-based methods.}
GCOPE attaches interconnected dataset coordinators to nodes in each domain to construct a unified graph for contrastive and reconstructive pre-training prior to downstream fine-tuning or prompting~\cite{gcope}.
SA$^2$GFM converts entropy-minimized encoding trees into structure-aware text prompts, compresses augmented representations via an information bottleneck, and rejects harmful source knowledge using a null expert~\cite{sa2gfm}.
GRAVER extracts transferable class-specific ego-graph patterns, generates a graph vocabulary through graphon experts, and routes selected vocabulary knowledge to support samples for robust prompt tuning~\cite{graver}.
MDGMIX constructs boundary-aware mixed-domain subgraphs and applies hierarchical discrimination to disentangle shared and domain-specific patterns, followed by lightweight prompt weighting in the adaptation phase~\cite{mdgmix}.

\textit{({\romannumeral 3}) Geometry-based methods.}
GraphGlue represents datasets as local Riemannian manifolds and connects them via adaptive frames and exponential moving average (EMA) prototypes, yielding a smooth space for batch pre-training and transfer~\cite{graphglue}.

Overall, these methods address representation incompatibility, topological noise, and source redundancy. While SA$^2$GFM derives textual augmentations from entropy-based encoding trees and MDGMIX explicitly reduces source data redundancy, SEGPrompt instead retains each entropy-minimized tree as a hierarchy-preserving prompt carrier, thereby filtering redundant topology before cross-domain aggregation and providing a consistent hierarchy for transferring coarse community context to fine-grained target nodes.

\subsection{Structural Entropy Based Graph Analysis}

Structural entropy extends Shannon entropy by quantifying residual uncertainty under hierarchical graph encoding, where its minimization yields an encoding tree that unveils compact organizational structures~\cite{se-survey}. Existing graph applications can be categorized based on how they exploit entropy-minimized structures.

\textit{({\romannumeral 1}) Representation learning.}
SEGA constructs encoding-tree anchor views by minimizing structural entropy, contrasting this essential view against augmented graphs for unsupervised, semi-supervised, and transfer classification~\cite{sega}.

\textit{({\romannumeral 2}) Robust generalization.}
OOD-SEIB defines a structural entropy compression index to distill invariant subgraphs across augmented environments, jointly optimizing topological compression and label informativeness for graph out-of-distribution (OOD) generalization~\cite{se-igl}.

\textit{({\romannumeral 3}) Structure discovery.}
CoDeSEG models community formation as a potential game in which node strategies minimize two-dimensional structural entropy, enabling efficient non-overlapping and overlapping community detection~\cite{se-cd1}.
DeSE renders structural entropy differentiable via soft assignments, learning augmented graphs from node attributes and achieving stable, interpretable graph clustering through stacked assignment layers~\cite{se-cluster}.

While these studies employ structural entropy as an anchor-view generator, a compression regularizer, or a partitioning criterion, SEGPrompt reuses the complete entropy-minimized encoding tree as a prompt carrier, allowing the same compact hierarchy to suppress redundant structure during pre-training and guide stable, progressively refined prompts during target adaptation, thereby facilitating cross-domain knowledge transfer.

			
			
		\end{document}